\documentclass{article}
\usepackage{ttt_preprint,times}

\usepackage[T1]{fontenc}
\usepackage{microtype}
\usepackage{amsmath,amssymb,mathtools}
\usepackage{amsthm}
\usepackage{bm}
\usepackage{booktabs}
\usepackage{multirow}
\usepackage{array}
\usepackage{graphicx}
\usepackage{placeins}
\usepackage{xcolor}
\usepackage{enumitem}
\usepackage{tabularx}
\usepackage{tikz}
\usetikzlibrary{arrows.meta,positioning,fit,calc,decorations.pathreplacing,patterns}
\usepackage{hyperref}
\usepackage[capitalize,noabbrev]{cleveref}

\definecolor{staticblue}{RGB}{0,114,178}
\definecolor{dynamicred}{RGB}{213,94,0}
\definecolor{functionalgreen}{RGB}{0,158,115}
\definecolor{softgray}{RGB}{245,246,248}
\definecolor{deepgray}{RGB}{75,78,85}

\hypersetup{colorlinks=true,linkcolor=staticblue,citecolor=functionalgreen,
  urlcolor=dynamicred,pdfauthor={Haoran Xu},
  pdftitle={When Earlier Updates Change Later Ones: Interactions Among Stored Targets in Test-Time Training}}
\setlist{leftmargin=*,topsep=2pt,itemsep=2pt}
\allowdisplaybreaks

\newtheorem{theorem}{Theorem}[section]
\newtheorem{proposition}[theorem]{Proposition}
\newtheorem{corollary}[theorem]{Corollary}

\theoremstyle{definition}

\theoremstyle{remark}

\newcommand{\R}{\mathbb{R}}
\newcommand{\E}{\mathbb{E}}

\newcommand{\supp}{\operatorname{supp}}
\newcommand{\ordeta}{\operatorname{ord}_{\eta}}

\newcommand{\norm}[1]{\left\lVert #1\right\rVert}
\newcommand{\ip}[2]{\left\langle #1,#2\right\rangle}
\newcommand{\coef}[2]{\left[#1\right]#2}
\newcommand{\Ms}[2]{\mathcal{M}_{#1,#2}}

\newcommand{\Lie}{\operatorname{Lie}}
\newcommand{\Cr}{\mathcal{C}}
\newcommand{\Id}{\operatorname{Id}}

\title{\raggedright When Earlier Updates Change Later Ones:\\
Interactions Among Stored Targets in Test-Time Training}
\author{Haoran Xu}

\begin{document}
\maketitle

\begin{abstract}
Test-Time Training (TTT) updates a small fast model while a sequence is read: each token supplies a key and a target, and the fast parameters take a gradient step toward that target. We ask whether the stored state is additive in the targets, or whether earlier targets can change how later targets are written. With keys, step sizes, and query held fixed, the state is additive at every step size when the fast model's output is linear in its parameters. Otherwise an earlier update can move the parameters to where the later write differs: the leading effect contracts the later output's parameter Hessian with the earlier write and the gradient of the queried output, so a nonzero Hessian permits an interaction without guaranteeing one. A nonlinear readout mixes targets even when every update is computed independently; mixed-target coefficients of the fast state exclude this readout mixing at every step size, and the forward-minus-reversed difference of the two-write mixed-target output coefficient cancels the readout term at leading order. An interaction among $r$ targets cannot appear before order $\eta^r$, although its leading coefficient may vanish; we give that coefficient for every ordering of $r$ near-identity writes. A two-factor fast model is solved exactly: interactions generically reach its function at every order, and their strength and visibility follow closed-form laws. Even-order coefficients depend on the initial factors only through the initial predictor; odd-order coefficients depend on them only through the initial tangent kernel, which the initial predictor does not determine. In the official pretrained 125M and 350M TTT-MLP checkpoints, controlled layer-level probes find mixed-target fast-state coefficients with small-step slopes close to the earliest orders the theory permits, absent under independent updates, and order sensitivity that reaches the layer output. Fast-state reset and transplant show that a fine-tuned checkpoint's two-step behavior depends on the state written during reading.
\end{abstract}

\section{Introduction}
\label{sec:intro}

Test-Time Training (TTT) gives each layer of a sequence model a small \emph{fast model}
whose parameters change during reading \citep{sun2025ttt}.  At each step, the current
token supplies a \emph{key} $k$, an input to the fast model, and a \emph{target} $y$,
the output the fast model should produce for that key.  The fast parameters take a
gradient step toward the target, and later tokens query the updated parameters.
Related designs include fast weights and linear attention
\citep{schmidhuber1992fast,ba2016fast,schlag2021linear}.  Because what was written stays in the parameters until a later query reads it, the fast state is naturally described as memory.

What kind of memory is it? In an \emph{additive} memory, each target leaves its own mark and the marks add up. In an \emph{interacting} memory, the contribution associated with a target can depend on the targets already written. We therefore ask: \emph{is the fast state additive in its targets, or do targets interact during the writing process?} The question is posed with keys, step sizes, gates, other targets, and the query held fixed, so that only target values vary. Fixing them matters because order dependence is a different property. Each step of an additive memory can partly overwrite what overlapping keys wrote before it, so reordering the keys can change the result even though no target's contribution depends on another target.

Both are memory, but they hold different things. An additive state holds one separate mark per target, which can be combined only when it is read; an interacting state already contains combinations of targets when writing ends, and these cannot be assigned to any one target.

\begin{figure}[t]
  \centering
  \includegraphics[width=\linewidth]{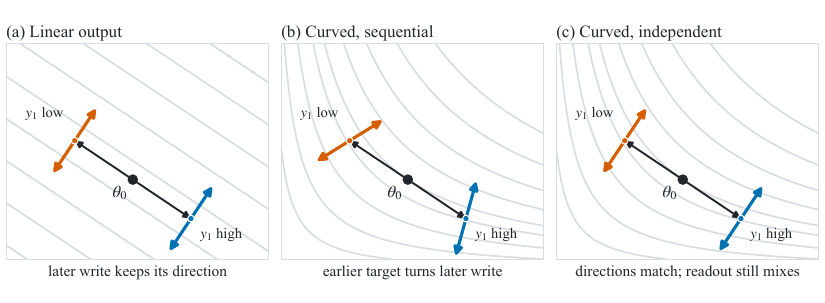}
  \caption{\textbf{How the geometry of the fast model's output affects later writes.} Gray curves are level sets of the later key's output over two fast parameters. From $\theta_0$, a high or low earlier target moves the parameters (black arrows); colored double arrows show the direction in which the later target would be written. (a)~An output linear in the parameters has a constant gradient: the later write is the same in both cases. (b)~Curved level sets with sequential updates: the earlier target turns the later write, an update interaction. (c)~The same curved level sets with independently computed updates: directions match, but the curved output still combines the two moves non-additively, a readout interaction. Schematic: (a)~uses $a+1.5w$; (b,~c)~use $aw$.}
  \label{fig:level-sets}
\end{figure}

Whether the state is additive is decided by how the fast model's output depends on its parameters (Figure~\ref{fig:level-sets}). A gradient step writes a target along the gradient of the output, and the gradient sets both the direction and the size of that write. If the output is linear in the parameters and the keys are fixed, the gradient is the same everywhere. An earlier target then changes only the prediction error that multiplies a later step, and with squared loss the final parameters stay affine in the targets at every step size. If the output is nonlinear in the parameters, its Hessian is not identically zero, and an earlier update can move the parameters to where the later write differs. A nonzero Hessian permits this interaction without guaranteeing it. The leading effect is a contraction that applies the later output's Hessian to the earlier write and reads the result through the gradient of the fast model's output at a later query $q$, so it can vanish for particular writes and queries. The most visible case is curved level sets, where the later write turns (Figure~\ref{fig:level-sets}b). Curved level sets are not required: an output $g(c^\top\theta)$ with nonlinear $g$ has straight level sets, yet earlier targets can change how strongly later ones are written.

An interaction seen in an output does not by itself show that targets interacted during writing. Even if all updates are computed separately and simply added, so that the state is additive, a nonlinear readout of the final parameters can mix their targets (\cref{fig:level-sets}c). In the released TTT-MLP layer at its default initialization, the three-target coefficient at the layer output is larger under independent updates than under sequential ones (Section~\ref{sec:measuring}). Section~\ref{sec:generation} shows how to tell them apart: directly in the fast state and, for two writes, at an output only for the order-dependent part and only at leading order.

\paragraph{What we show.}
When can earlier targets change later writes? Section~\ref{sec:generation} establishes the additive baseline, derives the two-target update and readout terms, and gives the leading coefficient for every ordering of near-identity writes. Even when target-independent processing acts between writes, an interaction among $r$ targets cannot appear before order $\eta^r$, although its leading coefficient may vanish. Different parameter settings can represent the same function, so do these interactions reach the function, and how visible are they? Section~\ref{sec:visibility} solves a two-factor model exactly: its leading coefficients form an ordered chain; even-order coefficients depend on the initial factors only through the initial predictor, whereas odd-order coefficients depend on them only through the initial tangent kernel, which the initial predictor does not determine; and lower-order responses hide the interactions by a factor growing like $\eta^{-2(r-1)}$. Do the predicted terms appear in nonlinear and trained layers? Section~\ref{sec:measuring} tests them in a nonlinear fast model, in the released TTT-MLP layer, and in two official pretrained checkpoints. Does a trained model use the fast state written during reading? Section~\ref{sec:behavioral} intervenes on whole fast states in a two-step task. The theory fixes keys, step sizes, and queries and expands in small steps, a regime we have not established for native inference; the checkpoint probes use a controlled layer interface; and the behavioral interventions act on whole fast states. These are complementary lines of controlled evidence for a mechanism, not one causal chain and not a complete account of native TTT dynamics.

\section{When Do Earlier Targets Change Later Writes?}
\label{sec:generation}

\subsection{The additive baseline}
\label{sec:setup}

Let $\theta$ be the fast parameters and $f_k(\theta)$ the fast model's output for key $k$.
With squared loss, reading the pair $(k_i,y_i)$ gives
\begin{equation}
\theta_i=\theta_{i-1}+\eta\,\bigl(y_i-f_{k_i}(\theta_{i-1})\bigr)\,\nabla f_{k_i}(\theta_{i-1}).
\label{eq:update}
\end{equation}
This is a \emph{sequential} update: each gradient is evaluated where the previous update left the parameters.

Throughout the theory, \emph{only the selected targets vary}: keys, step sizes, gates, other targets,
and the query are fixed, and nothing else depends on the selected targets.  In native TTT a
token sets its key, target, and learned step size together, so deleting a token is a
different operation from varying one target.  We write $h(\theta_T)$ for any quantity read from
the final parameters, such as a query output.  An \emph{interaction among $r$ targets} in $h$ is its
mixed derivative in those targets, or the corresponding finite difference over $\pm$ target values.
It is zero whenever $h$ is a sum of parts that each omit a selected target. Taking $h$ to be a coordinate of $\theta_T$ gives the mixed-target coefficients of the state, which vanish when the state is additive.

Two references have additive states. The first is a construction: \emph{independent} updates evaluate every gradient at the
initial $\theta_0$ and add the resulting changes.  They store the same pairs but cannot
change one another's gradients, and the sum does not depend on order. The second is a class of models, those linear in their parameters.

\begin{proposition}[Models linear in their parameters]
\label[proposition]{prop:linear-additive}
Let $f_{k_t}(\theta)=\phi_t^\top\theta$ with target-independent features $\phi_t$, let the updates follow \eqref{eq:update}, and put $M_t=I-\eta\phi_t\phi_t^\top$. Then
\[
\theta_T=M_T\cdots M_1\theta_0+\eta\sum_{i=1}^TM_T\cdots M_{i+1}\phi_i\,y_i,
\]
which is affine in $(y_1,\ldots,y_T)$ at every step size.
\end{proposition}

Sequential writes in such a model are not independent of one another: $y_1$ changes the error $y_2-\phi_2^\top\theta_1$ that multiplies the second write. Yet the $M_t$ do not depend on the targets, so that change is itself affine and the marks still add (proof and extensions to target-independent gates, vector outputs, and linear attention in Section~\ref{app:static}). Additive does not mean order-invariant: the coefficient of $y_i$ contains the later $M_t$, which do not commute unless the features are orthogonal or parallel, so key order still matters. Table~\ref{tab:additivity-map} places the fast models of this paper. Linearity in the key plays no part in the result; linearity in the parameters does.

\begin{table}[!ht]
\centering
\footnotesize
\caption{\textbf{Key linearity and parameter linearity.} Keys are fixed in the theory, and $\phi$ is a fixed feature map.}
\label{tab:additivity-map}
\setlength{\tabcolsep}{7pt}
\begin{tabular}{@{}lcc@{}}
\toprule
 & Linear in parameters & Nonlinear in parameters\\
\midrule
Linear in key & Linear attention, Delta rule: $Ak$ & Two-factor: $w^\top Ak$\\
Nonlinear in key & Feature-map attention: $A\phi(k)$ & $w^\top\operatorname{GELU}(Ak)$; TTT-MLP\\
\midrule
State in the targets & Additive (\cref{prop:linear-additive}) & Interaction permitted, not guaranteed\\
\bottomrule
\end{tabular}
\end{table}

\subsection{How an earlier target changes a later write}
\label{sec:two-target-writes}

Two targets are the simplest non-additive case. We assume that update $i$ maps $\theta$ to $\theta+\eta(D_i(\theta)+y_iL_i(\theta))$ plus higher-order terms, so that at first order the target enters linearly, as for squared and canonical losses (Section~\ref{app:target-affine-recovery}). The \emph{write field} $L_i$ gives the direction and size with which target $i$ is written; for squared loss, $L_i=\nabla f_{k_i}$ and $D_i=-f_{k_i}\nabla f_{k_i}$.

The earlier write moves the parameters by about $\eta y_1L_1$, which changes the later write field by about $\eta y_1\,DL_2\,L_1$, where $DL_2\,L_1$ is the rate at which $L_2$ changes, in direction or size, as the parameters move along $L_1$. The later write multiplies this change by $\eta y_2$. The first possible joint contribution is therefore at order $\eta^2$, and an output adds to it a second term from its own curvature.

\begin{proposition}[Update and readout interactions]
\label[proposition]{prop:two-target}
For two sequential updates, with $D_i,L_i,h$ smooth and all terms evaluated at $\theta_0$,
\begin{equation}
\frac{\partial^2 h(\theta_2)}{\partial y_1\,\partial y_2}
=\eta^2\Bigl[\underbrace{\nabla h^\top DL_2\,L_1}_{\text{update interaction}}
+\underbrace{L_1^\top\nabla^2 h\,L_2}_{\text{readout interaction}}\Bigr]+O(\eta^3).
\label{eq:two-target}
\end{equation}
Under independent updates, the update term is absent.  Let $[L_1,L_2]=DL_2\,L_1-DL_1\,L_2$, so that $DL_2\,L_1$ is a part
symmetric in the two updates plus $\tfrac12[L_1,L_2]$.  Subtracting the reversed order leaves
$\eta^2\nabla h^\top[L_1,L_2]+O(\eta^3)$.  Under independent updates this difference is exactly zero for every readout $h$.
\end{proposition}

With squared loss $DL_2=\nabla^2 f_{k_2}$, so the update term is the contraction $\nabla h^\top\nabla^2 f_{k_2}\nabla f_{k_1}$: the later output's Hessian applied to the earlier write and read through $\nabla h$. A nonzero Hessian makes this term possible but does not guarantee it; it vanishes when the Hessian annihilates the earlier write or maps it orthogonally to $\nabla h$. Figure~\ref{fig:level-sets}b shows a case in which the later write turns. Straight level sets do not prevent the term: for outputs $f_k=g_k(c^\top\theta)$ with nonlinear $g_k$, every write keeps direction $c$, but $\nabla^2 f_k=g_k''cc^\top$ changes its size, so the update term is generally nonzero and the parameters are not affine in the targets (Section~\ref{app:two-target}).

Reading a coordinate of the state removes the readout term, leaving $\partial_{y_1}\partial_{y_2}\theta_2=\eta^2DL_2\,L_1+O(\eta^3)$. The baseline is exact: mixed-target coefficients of the fast state are zero for independent updates and for models linear in their parameters, at every step size. A nonzero state coefficient therefore cannot be a readout effect. This is the identification used in Section~\ref{sec:measuring}.

\subsection{Reading the state}
\label{sec:reading-state}

An output is rarely a coordinate of the state. Its curvature contributes the readout interaction $L_1^\top\nabla^2h\,L_2$ even when the state is additive: under independent updates the mixed state coefficient is zero, while the mixed output coefficient is $\eta^2L_1^\top\nabla^2h\,L_2+O(\eta^3)$, as in Figure~\ref{fig:level-sets}c (Section~\ref{app:two-target}). An output interaction alone therefore cannot show that updates interacted.

Reversing the two writes separates the terms at leading order. For any number of selected targets, we call the difference between a coefficient computed under the forward processing order and the same coefficient under the reversed order, at a specified step size, the \emph{order-swapped difference}. For two targets, at leading order it cancels the readout term and the symmetric part of the update term and keeps the Lie-bracket term; we call that leading term, $\eta^2\nabla h^\top[L_1,L_2]$, the \emph{order-swapped interaction} (Table~\ref{tab:two-target-split}).

\begin{table}[!ht]
\centering
\footnotesize
\caption{\textbf{Leading-order two-target decomposition.} Coefficient of $\eta^2$ in the mixed-target coefficient, and in forward minus reversed; $S=\tfrac12\nabla h^\top(DL_2L_1+DL_1L_2)$ and $Q=\nabla h^\top[L_1,L_2]$. This concerns leading coefficients at two targets; it is not an exact finite-step decomposition and does not carry over unchanged to $r\ge3$.}
\label{tab:two-target-split}
\setlength{\tabcolsep}{7pt}
\begin{tabular}{@{}lccc@{}}
\toprule
Contribution & Sequential & Independent & Order swap\\
\midrule
Readout, $L_1^\top\nabla^2h\,L_2$ & yes & yes & cancels\\
Symmetric update, $S$ & yes & no & cancels\\
Order-dependent update, $Q$ & $\tfrac12Q$ & no & $Q$\\
\bottomrule
\end{tabular}
\end{table}

This identification has limits. A zero order-swapped interaction does not rule out an update interaction, because commuting fields can still have a symmetric part: writing twice to one key with output $g(c^\top\theta)$ gives $L_1=L_2$, so $Q=0$, while the update term $g''g'\|c\|^2\nabla h^\top c$ is generally nonzero. The identification is also a leading-order statement, so a finite-step order-swapped difference alone does not identify an update interaction: even a model linear in its parameters, read through a quadratic readout, has an order-swapped difference of exactly order $\eta^3$ that is generally nonzero, produced by key order with no update interaction (Section~\ref{app:two-target}).

\subsection{More than two targets}
\label{sec:more-targets}

With three targets, the third write can respond to both earlier writes and to the change the first made in the second. Does the two-target structure extend? We write the update of Section~\ref{sec:two-target-writes} as a near-identity map $\Phi^\eta_i=\Id+\eta(D_i+y_iL_i)+\eta^2R^\eta_i$, where $R^\eta_i$ collects the higher-order terms; for the squared-loss update~\eqref{eq:update}, $R^\eta_i=0$. Here, near-identity means that each update is a small perturbation of the current state, not a reset to a fresh state. To extract the part of $h$ that involves every selected target, fix centers $c_i$ and an amplitude $a$, set $y_i=c_i+as_i$ with signs $s_i=\pm1$, and let $\mathsf M_a$ average over all sign patterns with weight $\prod_i s_i$. This removes every part that omits a selected target. Terms in which a selected target appears more than once can survive, but only at higher order in $\eta$; Proposition~\ref{prop:order-word} gives the leading term, which carries the factor $(a\eta)^r$. Let $\mathcal L_Xh=\nabla h^\top X$ denote the derivative of $h$ along a field $X$.

\begin{proposition}[Mixed-target coefficient of an ordering]
\label[proposition]{prop:order-word}
Consider exactly $r$ near-identity updates, one per selected target:
$\Phi_i^\eta=\Id+\eta(D_i+y_iL_i)+\eta^2R_i^\eta$, where each selected target enters explicitly only in update $i$, and the initialization, $h$, and all other inputs do not
depend on the selected targets.  Let $D_i,L_i\in C^r$ and $h\in C^{r+1}$, with $R_i^\eta$ uniformly bounded in $C^r$ on a common trajectory neighborhood, for small $\eta$ and a fixed bounded target cube.
For processing order $\pi$,
\begin{equation}
\mathsf M_a\bigl[h\circ\Phi_{\pi(r)}^\eta\circ\cdots\circ\Phi_{\pi(1)}^\eta\bigr](\theta_0)
=(a\eta)^r\bigl(\mathcal L_{L_{\pi(1)}}\cdots\mathcal L_{L_{\pi(r)}}h\bigr)(\theta_0)+O(\eta^{r+1}).
\label{eq:order-word}
\end{equation}
\end{proposition}

For $r=2$ and order $1\to2$, the coefficient is $\mathcal L_{L_1}\mathcal L_{L_2}h=\nabla h^\top DL_2L_1+L_1^\top\nabla^2h\,L_2$: the update and readout terms of Proposition~\ref{prop:two-target} in one expression. Reversing the order exchanges the indices, and the two coefficients differ by $\nabla h^\top[L_1,L_2]$, the bracket term of Section~\ref{sec:reading-state}. In general the earliest write is the outermost derivative: for temporal order $1\to2\to3$ the coefficient is $\mathcal L_{L_1}\mathcal L_{L_2}\mathcal L_{L_3}h$. The last write differentiates $h$ first, and each earlier write then differentiates everything to its right, including the later write fields. This is how an earlier target can change a later one.

\begin{corollary}[Independent updates and order]
\label[corollary]{cor:order-consequences}
Under the assumptions of \cref{prop:order-word}, under independent updates, the coefficient is $(a\eta)^rD^rh(\theta_0)[L_1,\ldots,L_r]+O(\eta^{r+1})$ at $\theta_0$, and every order difference is exactly zero.
\end{corollary}

This is the general readout mechanism: a higher-order output coefficient can exist with no update interaction at all.

\paragraph{Processing between writes.}
\Cref{prop:order-word} concerns $r$ consecutive near-identity writes, but real sequences contain other tokens, gates, and normalization between them, not all close to the identity. Allow any update $\theta_i=\Phi^\eta_i(\theta_{i-1};y_i)$ with $\Phi^\eta_i(\theta;y_i)=F^\eta_i(\theta)+\eta G^\eta_i(\theta;y_i)$, where $F^\eta_i$ is any target-independent map and $G^\eta_i$ may depend nonlinearly on the target. Each selected target still enters only through its own step, which carries a factor of $\eta$. Here $D_{y_i}:=\partial/\partial y_i$ denotes differentiation with respect to target $y_i$, as distinct from the target-independent field $D_i$ introduced in Section~\ref{sec:two-target-writes}.

\begin{theorem}[Earliest order of an interaction]
\label{thm:smooth-support-v3}
Consider a fixed finite sequence with distinct target sources and updates of the above form.
Suppose the required derivatives are uniformly bounded on a common compact neighborhood of the
trajectory, and that no other update, the initialization, or the readout depends on $y_i$.  For
a target-independent $C^r$ quantity $h$ and distinct $i_1,\ldots,i_r$,
\begin{equation}
D_{y_{i_1}}\cdots D_{y_{i_r}}h(\theta_T)=O(\eta^r).
\end{equation}
\end{theorem}

The order hierarchy therefore survives such processing; the coefficient of \cref{prop:order-word} is guaranteed to survive only when the intervening updates are near the identity (Section~\ref{app:two-target}). \Cref{thm:smooth-support-v3} bounds the order only: it does not promise a nonzero $\eta^r$ coefficient, and its constants may grow with sequence length, so it concerns a fixed sequence at small steps.

\section{An Exactly Solvable Case}
\label{sec:visibility}\label{sec:exposure}\label{sec:survival-strength}

\Cref{thm:smooth-support-v3} bounds the order at which an interaction can appear, but it does not guarantee that the leading coefficient is nonzero. Nor does Section~\ref{sec:generation} tell us whether interactions in the parameters change the function that the fast model computes. To settle both, we study a model simple enough to solve at every order. The smallest useful one, the top-right cell of Table~\ref{tab:additivity-map}, multiplies two trainable factors: $f_k(A,w)=w^\top Ak$, with matrix $A$ and vector $w$ (a \emph{two-factor}
model).  As a function of the key it is linear, with predictor $\beta=A^\top w$; as a function of
its parameters it is not, so its level sets are curved, as in \cref{fig:level-sets}b.  Both factors
take the same squared-loss step: $A^+=A+\eta e\,wk^\top$ and $w^+=w+\eta e\,Ak$, with error $e=y-f_k(A,w)$. Solving this model exactly also shows how the parametrization enters the interactions, how strong they are at higher orders, and how visible they are beside responses that involve fewer targets.

\paragraph{The first interaction is an ordered chain.}
For selected targets $i_1<\cdots<i_r$, the leading coefficient applies one simple operation per
target, in processing order, with nothing else entering at that order.

\begin{proposition}[Exact chain]
\label[proposition]{thm:filtration-v2}
Every coefficient of the target monomial $y^\alpha$ has order at least $|\supp(\alpha)|$ in $\eta$, where $\supp(\alpha)$ is the set of targets that appear.  If
each selected target appears once, then
$[\eta^r y_{i_1}\cdots y_{i_r}]\theta_T=L_{k_{i_r}}\cdots L_{k_{i_1}}\theta_0$, where
$L_k(A,w)=(wk^\top,Ak)$.
\end{proposition}

Here $L_k$ is the write field $\nabla f_k$ of Section~\ref{sec:generation}. It is linear in the parameters, so $DL_k=L_k$ and the chain is the update term of Proposition~\ref{prop:two-target} continued through $r$ writes; in general models each earlier write also differentiates the derivatives of later write fields, so the expansion branches by the product rule; because $L_k$ is linear, every branch except this chain vanishes (Section~\ref{app:simple-chain}). Independent updates of the two factors can reach two targets in $\beta$, a readout interaction in the sense of Section~\ref{sec:reading-state}, because the predictor multiplies two affine factors; they never reach three (Section~\ref{app:controls}). Only sequential updates continue the chain to any $r$.

\paragraph{Do the interactions change the function?}
Different pairs $(A,w)$ can represent the same $\beta$, so an interaction seen only in $A$ and $w$ might leave the function unchanged. We therefore study the predictor itself. Let $B_r$ be the coefficient of $\eta^r$ times the product of $r$ selected targets in $\beta$, with selected keys $k_1,\ldots,k_r$ in processing order, and let $H_0=A_0^\top A_0+\|w_0\|^2I$. This matrix encodes the initial tangent kernel, the inner product of parameter gradients: $\nabla f_q(\theta_0)^\top\nabla f_k(\theta_0)=q^\top H_0k$.

\begin{theorem}[Interactions reach the predictor at every order]
\label{thm:survival}
With independent unit-spherical keys, $B_r$ is almost surely nonzero when $\beta_0\ne0$ for even $r$, or $H_0\ne0$ for odd $r$.
\end{theorem}

So interactions among any number of targets reach the function. The conditions differ by parity, and the reason is structural. Two consecutive keys act on the coefficients through an explicit matrix, $M_{k,k'}=(k^\top k')I+kk'^\top+2k'k^\top$.

\begin{theorem}[Pair recurrence and parity]
\label{thm:parity}
For fixed keys, with $B_0=\beta_0$ and $B_1=H_0k_1$,
\begin{equation}
B_{r+2}=M_{k_{r+1},k_{r+2}}B_r .
\label{eq:pair-recurrence}
\end{equation}
Thus even-order coefficients depend on the initial factors only through $\beta_0$, while odd-order coefficients depend on them through $H_0$, which $\beta_0$ does not determine.  Factorizations with the same $\beta_0$
can therefore have different odd-order coefficients.
\end{theorem}

\paragraph{Why even and odd orders differ.}
At leading order each selected target contributes one write, and in this model a write is linear in the current parameters (Proposition~\ref{thm:filtration-v2}). Seen through the predictor $\beta$, two consecutive writes with keys $k,k'$ multiply the coefficient accumulated so far by $M_{k,k'}$, which depends only on the keys, whatever factorization produced it. An even number of writes therefore starts from $\beta_0$ and passes only through such matrices. An odd number leaves the first write unpaired, and a single write moves $\beta$ by $H_0k_1$, which depends on the initial tangent kernel and hence on how $\beta_0$ is factored. For scalar factors and unit keys, $(a_0,w_0)=(1,1)$ and $(2,\tfrac12)$ compute the same function and have the same second-order coefficient, $4$, but third-order coefficients $8$ and $17$ (Section~\ref{app:survival}). These statements concern the leading single-appearance coefficients of this model, not complete finite-step responses or other parametrizations (Section~\ref{app:beta-dynamics}).

\paragraph{How strong are higher orders?}
With random keys, the coefficients obey a strength law.

\begin{proposition}[Strength across orders]
\label[proposition]{prop:strength}
With independent unit-spherical keys,
\begin{equation}
\E\|B_{r+2}\|^2=\lambda_d\,\E\|B_r\|^2,
\qquad
\lambda_d=\frac6d+\frac{10}{d^2}.
\label{eq:strength-v4}
\end{equation}
An independent spherical query contributes a further mean-square factor of $1/d$.
\end{proposition}

Within one parity, $\lambda_d<1$ for $d\ge8$ means weakening, on top of the factor $\eta^r$ that the actual response carries; in a prospective test the law held within about $2\%$ (Section~\ref{app:prospective}).

\paragraph{Larger responses can hide what survives.}
An interaction can be real and still be swamped by responses that involve fewer targets.  To measure
this, take exactly $r$ targets with random $\pm1$ values.  The queried output then splits uniquely
into parts by how many targets each involves, with energies $E_s^\eta$, the degree-$s$ contributions to the mean-square energy under the uniform sign-cube distribution; they add without cross terms.

\begin{corollary}[How strongly lower-order responses dominate]
\label[corollary]{cor:visibility-hierarchy-v5}
With the keys of \cref{thm:survival}, an independent spherical query, an initialization fixed independently of $\eta$, and $H_0\ne0$ (and $\beta_0\ne0$ for even $r$), as $\eta\to0$,
\begin{equation}
\frac{\sum_{s=1}^{r-1}\E E_s^\eta}{\E E_r^\eta}=C_r\,\eta^{-2(r-1)}[1+O(\eta)],
\label{eq:visibility}
\end{equation}
where $C_r>0$ depends only on $r$, $d$, $H_0$, and $\beta_0$ and is given in closed form in \cref{eq:hiding-constants}; for odd $r=2m+1$, $C_r=(2m+1)/\lambda_d^m$.
\end{corollary}

For $r=3$ the ratio is $3/(\eta^4\lambda_d)$ at leading order; at $\eta=.1$ and $d=8$ this is about $3\times10^4$. Smaller steps make the expansion cleaner and the interaction relatively harder to see.

\begin{figure}[!ht]
\begin{minipage}[c]{.45\linewidth}
\centering
\includegraphics[width=\linewidth]{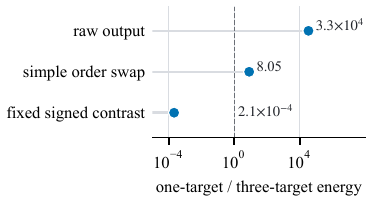}
\end{minipage}\hfill
\begin{minipage}[c]{.52\linewidth}
\caption{\textbf{Removing the larger response} (two-factor model, $r=3$). One-target to three-target energy in the raw output, after a simple two-order swap, and after a fixed nested-commutator contrast; the dashed line marks equal energy. Only the contrast falls below it, without enlarging the interaction. Finite-step values at $d=8$, $\eta=.1$, with an initialization tied to the step ($A_0=\sqrt{\alpha}\,I$, $w_0=0$, $\alpha=\eta^2=.01$), which lies outside the assumptions of Corollary~\ref{cor:visibility-hierarchy-v5} (Section~\ref{app:r3-complete}).}
\label{fig:hiding}
\end{minipage}
\end{figure}

\paragraph{Removing the larger response.}
Two measurements remove lower-order responses instead of trying to enlarge the interaction. A target-cube average (Proposition~\ref{prop:order-word}) removes every part that omits a selected target, at every order in $\eta$, but needs runs at all sign patterns. A nested-commutator contrast keeps the targets fixed and combines processing orders with the signs of a nested commutator of the updates; it cancels every term below order $\eta^r$ and needs only ordinary runs (\cref{thm:chronology-v2}, a classical result; \cref{thm:target-affine-v3}). In the two-factor model at $r=3$, the contrast $f_{213}+f_{312}-f_{132}-f_{231}$, where $f_{abc}$ is the output after processing in that order, cancels the leading one-target response, which a simple swap of two orders reduces but does not remove (Figure~\ref{fig:hiding}). A fixed analytic readout then recovers the three-target term on held-out episodes ($R^2=.9998$) with nothing fitted. Contrasts of this kind pass exact coefficient checks through $r=5$, with fitted slopes $1.99$, $2.97$, $3.93$, $4.90$ (Section~\ref{app:general-r-validation}). The complete analytic treatment of this hiding problem has been carried out only for $r=3$.

\section{Testing the Predictions in Nonlinear and Released TTT Layers}
\label{sec:measuring}

The theory makes predictions that can be checked layer by layer: in a nonlinear fast model whose derivatives are known, in the released TTT-MLP layer at its default initialization, and in two official pretrained checkpoints. Evidence that targets interact during writing comes primarily from mixed-target coefficients of the fast state, which are zero under independent updates at every step size. Order-swapped differences at an output show that order sensitivity reaches the output; for two writes, their leading term is the order-swapped interaction, the Lie-bracket component of the update interaction (Section~\ref{sec:reading-state}). Table~\ref{tab:predictions} in the appendix lists each prediction, its test, and what the test leaves open.

\paragraph{A nonlinear fast model with known derivatives.}
We first test $f_k(A,w)=w^\top\operatorname{GELU}(Ak)$, nonlinear like real fast models but with all derivatives known (Section~\ref{app:nonlinear-bridge}). Over ten seeds the mixed-target coefficient scales with slopes $2.00$ and $3.00$ for $r=2,3$. Under independent updates the state coefficient at $r=3$ is at the numerical floor while the output coefficient is not, the readout mechanism of Corollary~\ref{cor:order-consequences}; sequential output exceeds it by a median factor of $16.2$ ($29$ of $30$ condition--seed pairs), and order-swapped differences are present at $r=2,3$ (Section~\ref{app:nonlinear-bridge}). Because GELU mixes target degrees, fixed-target contrasts here require a correction computed from local derivatives (Section~\ref{app:gelu-geometry}). The three-target component correlates only about $.90$ with the two-factor prediction: the structure carries over, its exact coordinates do not.

\paragraph{The released layer at default initialization.}
The official TTT-MLP layer \citep{sun2025ttt}, instantiated at its default initialization without a checkpoint, shows that readout mixing is real in this architecture. We read coefficients at four points: the fast state; the post-GELU activation inside the fast model's response to a query $q$; the canonical response $q+R$, where $R$ is the fast model's output after its TTT LayerNorm, taken before the layer's post-normalization; and the layer output after post-normalization and output projection (Section~\ref{app:actual-ttt-default}). Under independent updates the three-target coefficient is at the floor in the fast state, first becomes detectable at the post-GELU activation, and at the canonical response and the layer output is larger than the sequential coefficient. Output interaction size is therefore not evidence of interacting updates. In this probe, the order-swapped difference is substantial under sequential updates, both in the fast state and at the layer output, but remains at the floor under independent updates (Section~\ref{app:actual-ttt-default}).

\paragraph{Official pretrained checkpoints.}
We probe the official 125M (12 layers) and 350M (24 layers) TTT-MLP checkpoints \citep{sun2025ttt} at the middle layer, $\lfloor n_{\mathrm{layers}}/2\rfloor$, chosen before any results were seen. The probe calls the official one-token update with fixed keys, targets $\pm a$ along a fixed direction $u$, and a scalar step size $\eta$, keeping the trained normalization, gating, and output projection. This places the layer in the setting of Section~\ref{sec:generation}: keys, step sizes, and query are fixed, only the selected targets vary, and each target is written by one sequential update. It bypasses the learned key and target projections and the learned step-size modulation. Each size uses one checkpoint and five random seeds for keys, targets, and queries. Table~\ref{tab:checkpoints} shows mixed-target fast-state coefficients with small-step slopes close to $2$ and $3$, consistent with the earliest orders permitted by \cref{thm:smooth-support-v3}, while independent updates stay at the floor: at this interface, targets interact during writing in the trained layers. At $\eta=.1$, which lies outside the small-step regime of this interface, order-swapped differences are also present in the fast state, the canonical response, and the controlled output, so order sensitivity reaches the output of the layer.

\begin{table}[t]
\centering
\footnotesize
\caption{\textbf{Controlled layer-interface probes of the official checkpoints} (one checkpoint per size; medians over five seeds of keys, targets, and queries; $r=3$ unless noted). Slopes are fitted on a fixed small-step grid and lie within $\pm.2$ of $2$ and $3$ in $5/5$ and $4/5$ seeds (125M) and $5/5$ and $5/5$ seeds (350M). Relative order difference: norm of the order-swapped difference over the larger of the two coefficient norms, at $\eta=.1$. Canonical response $q+R$: fast-model output $R$ after TTT LayerNorm, plus $q$, before post-normalization. Controlled output: after trained gating, post-normalization, and output projection. All sequential magnitudes are $3\times10^{10}$ to $3\times10^{11}$ times a conservative rounding bound; independent-update values are at most $.003$ of that bound (Sections~\ref{app:actual-ttt-pretrained} and~\ref{app:actual-ttt-350m}).}
\label{tab:checkpoints}
\begin{tabular}{@{}lcc@{}}
\toprule
Measurement ($r=3$ unless noted) & 125M, layer 6 & 350M, layer 12\\
\midrule
Small-step slope, mixed-target fast-state coefficient, $r=2/3$ & $1.99/2.87$ & $1.99/2.91$\\
Relative order difference, fast state & $.755$ & $.715$\\
Relative order difference, canonical response & $.648$ & $.545$\\
Relative order difference, controlled output & $.481$ & $.409$\\
\bottomrule
\end{tabular}
\end{table}

\paragraph{What the probes do not show.}
Reversed orders were saved only at $\eta=.1$; the original grid ($.0125$--$.1$) gives slopes of only $.49$ and $.40$ on the 125M checkpoint, so $\eta=.1$ lies outside the small-step regime of this interface and the exponent of the order-swapped difference was not measured. The native step size is a base rate modulated by learned, token-dependent gates, and no distribution of realized values is archived, so we make no claim that native inference is perturbative. Native TTT also computes gradients from a common anchor within each 16-token chunk, so sequential updating acts across chunks rather than tokens. The probes show that the predicted terms exist in trained parameters at a controlled interface. They do not measure the size of the readout term at the checkpoint outputs, and they do not show that ordinary language-model behavior uses the terms.

\section{Do Trained Models Rely on the Fast State?}
\label{sec:behavioral}

When a task requires combining several steps, does trained behavior depend on the fast state written during reading? If it did not, the interactions above would describe a pathway that trained models never use. We report two separate forms of evidence: interventions on the fast state of a fine-tuned pretrained model, and deletion of operations in a small model trained to compose. Both act on whole tokens, fast states, or operations rather than on single targets with keys fixed, so neither identifies the terms of Section~\ref{sec:generation}.

\paragraph{A two-step task in the pretrained model.}
A prompt gives an ordering of three words and asks for reorderings, for example: \emph{``The current order is village comb museum.
Reorder the current sequence using positions 3 2 1.\ [second reordering] The resulting order is''}.  With one reordering (D1) the
answer is a one-step result; with two (D2) the intermediate ordering $s_1$ is never printed.  After grounding on D1, the 125M checkpoint scores
$98.2\%$ on D1 but $22.2\%$ on D2 (six-way chance $16.7\%$).  We then fine-tune the slow weights on 8,192 D2 examples with final-answer
loss only, across eight runs (Sections~\ref{app:recruitment-alignment}--\ref{app:d2-finetuning}).

\paragraph{Fixed-budget interventions.}
At the final checkpoint of all eight runs, on a paired test set, we intervene between the two reorderings (\cref{app:fixed-budget}).
\emph{Reset} restores all layers' fast parameters and pending gradient accumulators to their anchor, keeping convolution caches, position offset,
and slow weights; accuracy falls from $96.25\%$ to $17.80\%$.  \emph{Transplant} replaces them with a donor's state from a prompt with the same
words but a different $s_1$; the answer implied by the donor rises from $0.85\%$ to $96.55\%$.  States from other prompts with the same $s_1$ preserve
accuracy ($95.1\%$), while those with a different $s_1$ do not ($0.83\%$).  The fast state thus carries content that controls later behavior.
It is a rich state, also holding the initial ordering and action, so these interventions do not isolate $s_1$.  Same-$s_1$ compatibility is functional; it does not show a shared representation.

\paragraph{Do sequential updates matter here?}
Replacing sequential with independent updates at evaluation costs $64.6\pm6.2$ points on D2 and $13.7\pm4.3$ on D1, at the earliest checkpoint per run that meets accuracy gates; those checkpoints were selected on the same test sets and are therefore optimistic (Section~\ref{app:d2-finetuning}). These are two evaluation modes of one model trained under sequential updates, not two equally optimized models, and D2 prompts are longer and usually span an extra 16-token chunk. On 20 same-length D2 prompts the gap is $61.4\pm14.9$ points, but no matched D1 control exists (Section~\ref{app:historical-alignment-results}).

\paragraph{Beyond two operations.}
Direct three-step training of the pretrained model failed (Section~\ref{app:fixed-budget}), so we study deeper composition in a small purpose-built ControlledTTT model that composes affine maps of $\mathbb Z_5^2$ at depths 1--4, on operation strings disjoint across splits. At read time only the fast parameters and query are available. A GRU reaches $100/100/98.6/94.3\%$, so the task is learnable. Over eight runs, sequential accuracy is $99.9/70.8/66.3/47.0\%$; macro accuracy is $71.0\%$ sequential, $52.6\%$ independent, and $20\%$ with updates disabled. With no positional embeddings, independent updates are order-blind by construction, so part of this gap is expected. In a three-seed replication we delete operations, decompose all five class logits, and recompute the argmax: removing the three- and four-operation contributions costs $7.88$ and $4.36$ points at depths three and four (positive in $3/3$ seeds), against $1.30$ and $.91$ under independent evaluation (Section~\ref{app:functional-support-analysis}).

\section{Related Work}
\label{sec:related}

\paragraph{Fast weights and test-time updates.}
Fast weights keep a rapidly changing state alongside slow parameters
\citep{schmidhuber1992fast,ba2016fast}, and linear attention can be read as a fast-weight program
\citep{schlag2021linear,katharopoulos2020rnn,irie2021recurrent}.  TTT makes this update an explicit gradient step on a small model
\citep{sun2025ttt}, and related work studies regression and memory views of inference-time updates
\citep{wang2025ttr,tang2026modular,behrouz2025titans}. \citet{liu2026kvbinding} show that TTT with a linear, bias-free final layer and one gradient step per token can be rewritten exactly as linear attention whose key and query features are computed by the current hidden layers. If only the final layer is updated, these features are fixed and the state is additive in the targets (\cref{prop:linear-additive}; Section~\ref{app:static}); if the hidden layers are also updated, the features change with earlier targets, which is where the interactions studied here arise. Their stated setting excludes the bias and normalization that follow the final layer in TTT-MLP (Section~\ref{app:actual-ttt-default}), and in their ablations updating only the final layer performed best; we make no claim that target interactions improve performance.  We keep the key fixed and ask how targets affect one another through such
updates.  Unlike prescribed higher-order attention \citep{zhang2025higher,chakrabarti2026poly}, the interactions here arise from sequential updating itself.

\paragraph{State tracking.}
State-space models and transformers have been shown to struggle with permutation composition at
fixed depth, while simple RNNs can learn it \citep{merrill2024illusion}.  Linear RNNs, including delta-rule models \citep{yang2024delta}, are limited by the eigenvalues of their
transition matrices \citep{grazzi2025unlocking}, and richer transition products improve state tracking \citep{siems2025deltaproduct}.  Those results chiefly concern transitions determined by keys: with keys and gates fixed, such models are additive in their targets (\cref{prop:linear-additive}), yet their key-dependent transitions need not commute and can still compute over a sequence. Ours concerns how stored targets reshape later writes when the write field varies with the parameters. Our composition tasks are also state-tracking tasks, but our experiments do not compare these architectures, and we do not claim that target interactions are necessary for state tracking.

\paragraph{Order effects and interpretation.}
Task-order effects and gradient noncommutativity have been studied in continual and multi-domain learning
\citep{li2025taskorder,rukhovich2025commute,sweeney2026geometry}, typically for pairs of training tasks rather than targets written within one sequence.  Commutators, word series, and
Volterra expansions are classical tools \citep{magnus1954exponential,reutenauer1993free,butcher1972algebraic,fliess1981causal,murua2017word}; what we add is their specialization to stored targets, the update/readout separation, an exact solution, and measurements on released models.  Online gradient descent is known to be computationally expressive \citep{chatziafratis2019ogd}.

\section{Conclusion and Limitations}
\label{sec:discussion}

We asked whether the state written by test-time gradient updates is additive in its targets. With keys, step sizes, and query fixed, it is additive at every step size when the fast model's output is linear in its parameters. Otherwise an earlier target can change how a later one is written, through the later output's Hessian applied to the earlier write. A nonlinear readout mixes even independent updates; mixed-target coefficients of the fast state identify update interactions directly, while a two-write output swap isolates the Lie-bracket component of the update interaction at leading order. An interaction among $r$ targets cannot appear before order $\eta^r$, although its leading coefficient may vanish; in that coefficient, the earliest write acts outermost. In an exactly solvable two-factor model with random keys, interactions almost surely reach the function at every order when the initial predictor (for even orders) or the initial tangent kernel (for odd orders) is nonzero. Two parametrizations that compute the same initial function can therefore have different odd-order coefficients because their initial tangent kernels can differ. In official pretrained TTT-MLP checkpoints probed at a controlled interface, targets interact during writing, and the two-step behavior of a fine-tuned checkpoint depends on the state written during reading. Whether trained models use the interaction terms themselves remains open.

\begin{itemize}
\item \textbf{Theory and native TTT.}  Native tokens change keys, targets, and step sizes together, and native step sizes are unmeasured, so we do not know whether the fixed-sequence, small-step expansion describes ordinary inference.  
\item \textbf{No same-term link.}  No experiment shows that a measured coefficient produces a behavioral gain.  Reset and transplant would not separate composition during updates from later composition of stored content.
\item \textbf{Controls and selection.}  Independent updates were never trained, and we have no trained comparison with an inner model linear in its parameters. The gate-selected checkpoints of Section~\ref{sec:behavioral} were selected on their reporting test sets; the fixed-budget results avoid that selection but share the training pool.
\item \textbf{Scope of the exact results.}  The strength law and parity split concern leading coefficients of the two-factor model, not finite-step responses or other parametrizations.

\end{itemize}

\subsection*{AI use statement}
Generative AI tools were used in a supporting capacity for research ideation and
execution, specifically for routine software assistance and symbolic and
numerical cross-checks; for literature retrieval and discovery; and for
drafting, structuring, and language editing of the manuscript. The research questions,
methodology, mathematical analysis, experimental design, and interpretation of
results were determined by the authors. All AI-assisted material was reviewed
by the authors, with mathematical and quantitative results independently
verified against the corresponding derivations, proofs, stored evidence, and
executable code, and cited primary sources manually inspected. The authors take
responsibility for the final content of this work.

\subsection*{Reproducibility statement}
Complete proofs and the experimental protocols underlying the main claims are
provided in the appendix. Fixed seeds, checkpoint provenance, intervention
definitions, and seed-level results are documented there. The
supplementary data contains result tables and
compact protocol summaries.

\begingroup
\footnotesize
\bibliographystyle{iclr2027_conference}
\bibliography{references}

\begin{thebibliography}{43}
\providecommand{\natexlab}[1]{#1}
\providecommand{\url}[1]{\texttt{#1}}
\expandafter\ifx\csname urlstyle\endcsname\relax
  \providecommand{\doi}[1]{doi: #1}\else
  \providecommand{\doi}{doi: \begingroup \urlstyle{rm}\Url}\fi

\bibitem[Ba et~al.(2016)Ba, Hinton, Mnih, Leibo, and Ionescu]{ba2016fast}
Jimmy Ba, Geoffrey~E. Hinton, Volodymyr Mnih, Joel~Z. Leibo, and Catalin
  Ionescu.
\newblock Using fast weights to attend to the recent past.
\newblock In \emph{Advances in Neural Information Processing Systems},
  volume~29, pp.\  4331--4339, 2016.
\newblock URL
  \url{https://proceedings.neurips.cc/paper/2016/hash/9f44e956e3a2b7b5598c625fcc802c36-Abstract.html}.

\bibitem[Behrouz et~al.(2025)Behrouz, Zhong, and Mirrokni]{behrouz2025titans}
Ali Behrouz, Peilin Zhong, and Vahab Mirrokni.
\newblock Titans: Learning to memorize at test time.
\newblock In \emph{Advances in Neural Information Processing Systems},
  volume~38, 2025.
\newblock \doi{10.52202/085713-3786}.
\newblock URL
  \url{https://proceedings.neurips.cc/paper_files/paper/2025/hash/a4ca07aa108036f80cbb5b82285fd4b1-Abstract-Conference.html}.

\bibitem[Butcher(1972)]{butcher1972algebraic}
John~C. Butcher.
\newblock An algebraic theory of integration methods.
\newblock \emph{Mathematics of Computation}, 26\penalty0 (117):\penalty0
  79--106, 1972.
\newblock \doi{10.2307/2004720}.

\bibitem[Chakrabarti et~al.(2026)Chakrabarti, Pitassi, and
  Alman]{chakrabarti2026poly}
Sayak Chakrabarti, Toniann Pitassi, and Josh Alman.
\newblock Poly-attention: A general scheme for higher-order self-attention.
\newblock In \emph{International Conference on Learning Representations}, 2026.
\newblock URL
  \url{https://proceedings.iclr.cc/paper_files/paper/2026/hash/140edeced4facf41b14ca4f71a2322b7-Abstract-Conference.html}.

\bibitem[Chatziafratis et~al.(2019)Chatziafratis, Roughgarden, and
  Wang]{chatziafratis2019ogd}
Vaggos Chatziafratis, Tim Roughgarden, and Joshua~R. Wang.
\newblock On the computational power of online gradient descent.
\newblock In \emph{Proceedings of the Thirty-Second Conference on Learning
  Theory}, volume~99 of \emph{Proceedings of Machine Learning Research}, pp.\
  624--662, 2019.
\newblock URL \url{https://proceedings.mlr.press/v99/chatziafratis19a.html}.

\bibitem[Cl{\'e}men{\c{c}}on et~al.(2014)Cl{\'e}men{\c{c}}on, Jakubowicz, and
  Sibony]{clemencon2014rankings}
St{\'e}phan Cl{\'e}men{\c{c}}on, J{\'e}r{\'e}mie Jakubowicz, and Eric Sibony.
\newblock Multiresolution analysis of incomplete rankings.
\newblock \emph{arXiv preprint arXiv:1403.1994}, 2014.
\newblock URL \url{https://arxiv.org/abs/1403.1994}.

\bibitem[Fliess(1981)]{fliess1981causal}
Michel Fliess.
\newblock Fonctionnelles causales non lin{\'e}aires et ind{\'e}termin{\'e}es
  non commutatives.
\newblock \emph{Bulletin de la Soci{\'e}t{\'e} Math{\'e}matique de France},
  109:\penalty0 3--40, 1981.
\newblock \doi{10.24033/bsmf.1931}.

\bibitem[Geiger et~al.(2021)Geiger, Lu, Icard, and Potts]{geiger2021causal}
Atticus Geiger, Hanson Lu, Thomas Icard, and Christopher Potts.
\newblock Causal abstractions of neural networks.
\newblock In \emph{Advances in Neural Information Processing Systems},
  volume~34, pp.\  9574--9586, 2021.
\newblock URL
  \url{https://proceedings.neurips.cc/paper/2021/hash/4f5c422f4d49a5a807eda27434231040-Abstract.html}.

\bibitem[Geiger et~al.(2022)Geiger, Wu, Lu, Rozner, Kreiss, Icard, Goodman, and
  Potts]{geiger2022causal}
Atticus Geiger, Zhengxuan Wu, Hanson Lu, Josh Rozner, Elisa Kreiss, Thomas
  Icard, Noah Goodman, and Christopher Potts.
\newblock Inducing causal structure for interpretable neural networks.
\newblock In \emph{Proceedings of the 39th International Conference on Machine
  Learning}, volume 162 of \emph{Proceedings of Machine Learning Research},
  pp.\  7324--7338, 2022.
\newblock URL \url{https://proceedings.mlr.press/v162/geiger22a.html}.

\bibitem[Grazzi et~al.(2025)Grazzi, Siems, Zela, Franke, Hutter, and
  Pontil]{grazzi2025unlocking}
Riccardo Grazzi, Julien Siems, Arber Zela, J{\"o}rg Franke, Frank Hutter, and
  Massimiliano Pontil.
\newblock Unlocking state-tracking in linear {RNN}s through negative
  eigenvalues.
\newblock In \emph{International Conference on Learning Representations}, 2025.
\newblock URL
  \url{https://proceedings.iclr.cc/paper_files/paper/2025/hash/5a0ce3abb720b740419e193c87afd080-Abstract-Conference.html}.

\bibitem[Hanlon \& Hersh(2004)Hanlon and Hersh]{hanlon2004hodge}
Phil Hanlon and Patricia Hersh.
\newblock A hodge decomposition for the complex of injective words.
\newblock \emph{Pacific Journal of Mathematics}, 214\penalty0 (1):\penalty0
  109--125, 2004.
\newblock \doi{10.2140/pjm.2004.214.109}.

\bibitem[Harsanyi(1963)]{harsanyi1963bargaining}
John~C. Harsanyi.
\newblock A simplified bargaining model for the $n$-person cooperative game.
\newblock \emph{International Economic Review}, 4\penalty0 (2):\penalty0
  194--220, 1963.
\newblock \doi{10.2307/2525487}.

\bibitem[Hupkes et~al.(2020)Hupkes, Dankers, Mul, and
  Bruni]{hupkes2020compositionality}
Dieuwke Hupkes, Verna Dankers, Mathijs Mul, and Elia Bruni.
\newblock Compositionality decomposed: How do neural networks generalise?
\newblock \emph{Journal of Artificial Intelligence Research}, 67:\penalty0
  757--795, 2020.
\newblock \doi{10.1613/jair.1.11674}.

\bibitem[Irie et~al.(2021)Irie, Schlag, Csord{\'a}s, and
  Schmidhuber]{irie2021recurrent}
Kazuki Irie, Imanol Schlag, R{\'o}bert Csord{\'a}s, and J{\"u}rgen Schmidhuber.
\newblock Going beyond linear transformers with recurrent fast weight
  programmers.
\newblock In \emph{Advances in Neural Information Processing Systems},
  volume~34, pp.\  7703--7717, 2021.
\newblock URL
  \url{https://proceedings.neurips.cc/paper/2021/hash/3f9e3767ef3b10a0de4c256d7ef9805d-Abstract.html}.

\bibitem[Irie et~al.(2022)Irie, Schlag, Csord{\'a}s, and
  Schmidhuber]{irie2022self}
Kazuki Irie, Imanol Schlag, R{\'o}bert Csord{\'a}s, and J{\"u}rgen Schmidhuber.
\newblock A modern self-referential weight matrix that learns to modify itself.
\newblock In \emph{Proceedings of the 39th International Conference on Machine
  Learning}, volume 162 of \emph{Proceedings of Machine Learning Research},
  pp.\  9660--9677, 2022.
\newblock URL \url{https://proceedings.mlr.press/v162/irie22b.html}.

\bibitem[Kang et~al.(2024)Kang, Erginbas, Butler, Pedarsani, and
  Ramchandran]{kang2024mobius}
Justin~Singh Kang, Yigit~Efe Erginbas, Landon Butler, Ramtin Pedarsani, and
  Kannan Ramchandran.
\newblock Learning to understand: Identifying interactions via the m{\"o}bius
  transform.
\newblock In \emph{Advances in Neural Information Processing Systems},
  volume~37, 2024.
\newblock \doi{10.52202/079017-1467}.
\newblock URL
  \url{https://proceedings.neurips.cc/paper_files/paper/2024/hash/520b379123d16e41f85472e766846486-Abstract-Conference.html}.

\bibitem[Katharopoulos et~al.(2020)Katharopoulos, Vyas, Pappas, and
  Fleuret]{katharopoulos2020rnn}
Angelos Katharopoulos, Apoorv Vyas, Nikolaos Pappas, and Fran{\c{c}}ois
  Fleuret.
\newblock Transformers are {RNN}s: Fast autoregressive transformers with linear
  attention.
\newblock In \emph{Proceedings of the 37th International Conference on Machine
  Learning}, volume 119 of \emph{Proceedings of Machine Learning Research},
  pp.\  5156--5165, 2020.
\newblock URL \url{https://proceedings.mlr.press/v119/katharopoulos20a.html}.

\bibitem[Keysers et~al.(2020)Keysers, Sch{\"a}rli, Scales, Buisman, Furrer,
  Kashubin, Momchev, Sinopalnikov, Stafiniak, Tihon, Tsarkov, Wang, van Zee,
  and Bousquet]{keysers2020measuring}
Daniel Keysers, Nathanael Sch{\"a}rli, Nathan Scales, Hylke Buisman, Daniel
  Furrer, Sergii Kashubin, Nikola Momchev, Danila Sinopalnikov, Lukasz
  Stafiniak, Tibor Tihon, Dmitry Tsarkov, Xiao Wang, Marc van Zee, and Olivier
  Bousquet.
\newblock Measuring compositional generalization: A comprehensive method on
  realistic data.
\newblock In \emph{International Conference on Learning Representations}, 2020.
\newblock URL \url{https://openreview.net/forum?id=SygcCnNKwr}.

\bibitem[Lake \& Baroni(2018)Lake and Baroni]{lake2018generalization}
Brenden Lake and Marco Baroni.
\newblock Generalization without systematicity: On the compositional skills of
  sequence-to-sequence recurrent networks.
\newblock In \emph{Proceedings of the 35th International Conference on Machine
  Learning}, volume~80 of \emph{Proceedings of Machine Learning Research}, pp.\
   2873--2882, 2018.
\newblock URL \url{https://proceedings.mlr.press/v80/lake18a.html}.

\bibitem[Li \& Hiratani(2025)Li and Hiratani]{li2025taskorder}
Ziyan Li and Naoki Hiratani.
\newblock Optimal task order for continual learning of multiple tasks.
\newblock In \emph{Proceedings of the 42nd International Conference on Machine
  Learning}, volume 267 of \emph{Proceedings of Machine Learning Research},
  pp.\  34578--34603, 2025.
\newblock URL \url{https://proceedings.mlr.press/v267/li25z.html}.

\bibitem[Liu et~al.(2026)Liu, Elflein, Litany, Gojcic, and
  Li]{liu2026kvbinding}
Junchen Liu, Sven Elflein, Or~Litany, Zan Gojcic, and Ruilong Li.
\newblock Test-time training with {KV} binding is secretly linear attention.
\newblock \emph{arXiv preprint arXiv:2602.21204}, 2026.
\newblock URL \url{https://arxiv.org/abs/2602.21204}.
\newblock ICML 2026; arXiv version 4.

\bibitem[Magnus(1954)]{magnus1954exponential}
Wilhelm Magnus.
\newblock On the exponential solution of differential equations for a linear
  operator.
\newblock \emph{Communications on Pure and Applied Mathematics}, 7\penalty0
  (4):\penalty0 649--673, 1954.
\newblock \doi{10.1002/cpa.3160070404}.

\bibitem[Meng et~al.(2022)Meng, Bau, Andonian, and Belinkov]{meng2022locating}
Kevin Meng, David Bau, Alex Andonian, and Yonatan Belinkov.
\newblock Locating and editing factual associations in {GPT}.
\newblock In \emph{Advances in Neural Information Processing Systems},
  volume~35, 2022.
\newblock \doi{10.52202/068431-1262}.
\newblock URL
  \url{https://proceedings.neurips.cc/paper_files/paper/2022/hash/6f1d43d5a82a37e89b0665b33bf3a182-Abstract-Conference.html}.

\bibitem[Merrill et~al.(2024)Merrill, Petty, and
  Sabharwal]{merrill2024illusion}
William Merrill, Jackson Petty, and Ashish Sabharwal.
\newblock The illusion of state in state-space models.
\newblock In \emph{Proceedings of the 41st International Conference on Machine
  Learning}, volume 235 of \emph{Proceedings of Machine Learning Research},
  pp.\  35492--35506, 2024.
\newblock URL \url{https://proceedings.mlr.press/v235/merrill24a.html}.

\bibitem[Munkhdalai \& Yu(2017)Munkhdalai and Yu]{munkhdalai2017meta}
Tsendsuren Munkhdalai and Hong Yu.
\newblock Meta networks.
\newblock In \emph{Proceedings of the 34th International Conference on Machine
  Learning}, volume~70 of \emph{Proceedings of Machine Learning Research}, pp.\
   2554--2563, 2017.
\newblock URL \url{https://proceedings.mlr.press/v70/munkhdalai17a.html}.

\bibitem[Munkhdalai et~al.(2019)Munkhdalai, Sordoni, Wang, and
  Trischler]{munkhdalai2019memory}
Tsendsuren Munkhdalai, Alessandro Sordoni, Tong Wang, and Adam Trischler.
\newblock Metalearned neural memory.
\newblock In \emph{Advances in Neural Information Processing Systems},
  volume~32, 2019.
\newblock URL
  \url{https://proceedings.neurips.cc/paper/2019/hash/182bd81ea25270b7d1c2fe8353d17fe6-Abstract.html}.

\bibitem[Murua \& Sanz-Serna(2017)Murua and Sanz-Serna]{murua2017word}
Ander Murua and J.~M. Sanz-Serna.
\newblock Word series for dynamical systems and their numerical integrators.
\newblock \emph{Foundations of Computational Mathematics}, 17\penalty0
  (3):\penalty0 675--712, 2017.
\newblock \doi{10.1007/s10208-015-9295-3}.

\bibitem[Pezeshki et~al.(2022)Pezeshki, Mitra, Bengio, and
  Lajoie]{pezeshki2022multiscale}
Mohammad Pezeshki, Amartya Mitra, Yoshua Bengio, and Guillaume Lajoie.
\newblock Multi-scale feature learning dynamics: Insights for double descent.
\newblock In \emph{Proceedings of the 39th International Conference on Machine
  Learning}, volume 162 of \emph{Proceedings of Machine Learning Research},
  pp.\  17669--17690, 2022.
\newblock URL \url{https://proceedings.mlr.press/v162/pezeshki22a.html}.

\bibitem[Reutenauer(1993)]{reutenauer1993free}
Christophe Reutenauer.
\newblock \emph{Free Lie Algebras}.
\newblock Oxford University Press, 1993.
\newblock \doi{10.1093/oso/9780198536796.001.0001}.

\bibitem[Rukhovich et~al.(2025)Rukhovich, Podolskiy, and
  Piontkovskaya]{rukhovich2025commute}
Alexey Rukhovich, Alexander Podolskiy, and Irina Piontkovskaya.
\newblock Commute your domains: Trajectory optimality criterion for
  multi-domain learning.
\newblock \emph{arXiv preprint arXiv:2501.15556}, 2025.
\newblock URL \url{https://arxiv.org/abs/2501.15556}.

\bibitem[Santoro et~al.(2016)Santoro, Bartunov, Botvinick, Wierstra, and
  Lillicrap]{santoro2016meta}
Adam Santoro, Sergey Bartunov, Matthew Botvinick, Daan Wierstra, and Timothy
  Lillicrap.
\newblock Meta-learning with memory-augmented neural networks.
\newblock In \emph{Proceedings of the 33rd International Conference on Machine
  Learning}, volume~48 of \emph{Proceedings of Machine Learning Research}, pp.\
   1842--1850, 2016.
\newblock URL \url{https://proceedings.mlr.press/v48/santoro16.html}.

\bibitem[Saxe et~al.(2014)Saxe, McClelland, and Ganguli]{saxe2014exact}
Andrew~M. Saxe, James~L. McClelland, and Surya Ganguli.
\newblock Exact solutions to the nonlinear dynamics of learning in deep linear
  neural networks.
\newblock In \emph{International Conference on Learning Representations}, 2014.
\newblock URL \url{https://arxiv.org/abs/1312.6120}.

\bibitem[Schlag et~al.(2021)Schlag, Irie, and Schmidhuber]{schlag2021linear}
Imanol Schlag, Kazuki Irie, and J{\"u}rgen Schmidhuber.
\newblock Linear transformers are secretly fast weight programmers.
\newblock In \emph{Proceedings of the 38th International Conference on Machine
  Learning}, volume 139 of \emph{Proceedings of Machine Learning Research},
  pp.\  9355--9366, 2021.
\newblock URL \url{https://proceedings.mlr.press/v139/schlag21a.html}.

\bibitem[Schmidhuber(1992)]{schmidhuber1992fast}
J{\"u}rgen Schmidhuber.
\newblock Learning to control fast-weight memories: An alternative to dynamic
  recurrent networks.
\newblock \emph{Neural Computation}, 4\penalty0 (1):\penalty0 131--139, 1992.
\newblock \doi{10.1162/neco.1992.4.1.131}.

\bibitem[Siems et~al.(2025)Siems, Carstensen, Zela, Hutter, Pontil, and
  Grazzi]{siems2025deltaproduct}
Julien Siems, Timur Carstensen, Arber Zela, Frank Hutter, Massimiliano Pontil,
  and Riccardo Grazzi.
\newblock {DeltaProduct}: Improving state-tracking in linear {RNN}s via
  {H}ouseholder products.
\newblock In \emph{Advances in Neural Information Processing Systems},
  volume~38, 2025.
\newblock URL \url{https://arxiv.org/abs/2502.10297}.

\bibitem[Sun et~al.(2020)Sun, Wang, Liu, Miller, Efros, and Hardt]{sun2020test}
Yu~Sun, Xiaolong Wang, Zhuang Liu, John Miller, Alexei Efros, and Moritz Hardt.
\newblock Test-time training with self-supervision for generalization under
  distribution shifts.
\newblock In \emph{Proceedings of the 37th International Conference on Machine
  Learning}, volume 119 of \emph{Proceedings of Machine Learning Research},
  pp.\  9229--9248, 2020.
\newblock URL \url{https://proceedings.mlr.press/v119/sun20b.html}.

\bibitem[Sun et~al.(2025)Sun, Li, Dalal, Xu, Vikram, Zhang, Dubois, Chen, Wang,
  Koyejo, Hashimoto, and Guestrin]{sun2025ttt}
Yu~Sun, Xinhao Li, Karan Dalal, Jiarui Xu, Arjun Vikram, Genghan Zhang, Yann
  Dubois, Xinlei Chen, Xiaolong Wang, Sanmi Koyejo, Tatsunori Hashimoto, and
  Carlos Guestrin.
\newblock Learning to ({L}earn at test time): {RNN}s with expressive hidden
  states.
\newblock In \emph{Proceedings of the 42nd International Conference on Machine
  Learning}, volume 267 of \emph{Proceedings of Machine Learning Research},
  pp.\  57503--57522, 2025.
\newblock URL \url{https://proceedings.mlr.press/v267/sun25h.html}.

\bibitem[Sweeney(2026)]{sweeney2026geometry}
John Sweeney.
\newblock The geometry of sequential learning: Lie-bracket prediction of
  transfer order.
\newblock \emph{arXiv preprint arXiv:2606.24993}, 2026.
\newblock URL \url{https://arxiv.org/abs/2606.24993}.
\newblock ICML 2026.

\bibitem[Tang et~al.(2026)Tang, Qin, Pan, Li, Liu, and Zhang]{tang2026modular}
Bohao Tang, Zhen Qin, Yuqi Pan, Zheng Li, Pengfei Liu, and Ya~Zhang.
\newblock Modular {TTT}: Rethinking test-time training as composable modules.
\newblock \emph{arXiv preprint arXiv:2608.07110}, 2026.
\newblock URL \url{https://arxiv.org/abs/2608.07110}.

\bibitem[Wang et~al.(2021)Wang, Shelhamer, Liu, Olshausen, and
  Darrell]{wang2021tent}
Dequan Wang, Evan Shelhamer, Shaoteng Liu, Bruno Olshausen, and Trevor Darrell.
\newblock Tent: Fully test-time adaptation by entropy minimization.
\newblock In \emph{International Conference on Learning Representations}, 2021.
\newblock URL \url{https://openreview.net/forum?id=uXl3bZLkr3c}.

\bibitem[Wang et~al.(2025)Wang, Shi, and Fox]{wang2025ttr}
Ke~Alexander Wang, Jiaxin Shi, and Emily~B. Fox.
\newblock Test-time regression: A unifying framework for designing sequence
  models with associative memory.
\newblock \emph{arXiv preprint arXiv:2501.12352}, 2025.
\newblock URL \url{https://arxiv.org/abs/2501.12352}.

\bibitem[Yang et~al.(2024)Yang, Wang, Zhang, Shen, and Kim]{yang2024delta}
Songlin Yang, Bailin Wang, Yu~Zhang, Yikang Shen, and Yoon Kim.
\newblock Parallelizing linear transformers with the delta rule over sequence
  length.
\newblock In \emph{Advances in Neural Information Processing Systems},
  volume~37, 2024.
\newblock URL \url{https://arxiv.org/abs/2406.06484}.

\bibitem[Zhang et~al.(2025)Zhang, Qin, and Gu]{zhang2025higher}
Yifan Zhang, Zhen Qin, and Quanquan Gu.
\newblock Higher-order linear attention.
\newblock \emph{arXiv preprint arXiv:2510.27258}, 2025.
\newblock URL \url{https://arxiv.org/abs/2510.27258}.

\end{thebibliography}
\endgroup

\clearpage
\appendix
\section*{Appendix roadmap}
Proofs and protocols follow the order of the main text.

\begin{center}
\small
\begin{tabular}{p{.26\linewidth}p{.66\linewidth}}
\toprule
Main text & Appendix material\\
\midrule
Section~\ref{sec:generation}     & Section~\ref{app:terminology} (notation); Sections~\ref{app:support-cancellation}--\ref{app:target-affine-recovery} and~\ref{app:static} \\
Section~\ref{sec:visibility}  & Sections~\ref{app:general-r-validation}--\ref{app:r3-complete} \\
Section~\ref{sec:measuring}      & Sections~\ref{app:gelu-geometry}--\ref{app:real-ttt-updated}; Section~\ref{app:recruitment-alignment} \\
Section~\ref{sec:behavioral}   & Sections~\ref{app:grounding-gap}--\ref{app:ablation-nonspecific}, \ref{app:structured-behavior}, and~\ref{app:acquisition-timescale} \\
Scope and checks             & Sections~\ref{app:no-go}--\ref{app:controls} \\
\bottomrule
\end{tabular}
\end{center}

Table~\ref{tab:predictions} maps each prediction of Sections~\ref{sec:generation}--\ref{sec:visibility} to its test.

\begin{table}[!ht]
\centering
\footnotesize
\caption{\textbf{Predictions of Sections~\ref{sec:generation}--\ref{sec:visibility} and their tests.} All tests hold keys, step sizes, other targets, and query fixed. Target-cube tests vary the selected targets over $\pm$ values for a fixed order (Proposition~\ref{prop:order-word}); fixed-target tests hold the episode's targets and form signed sums over orderings (Theorem~\ref{thm:chronology-v2}). A raw order difference shows only that updates do not commute, and a ratio to a rounding bound shows only that a value is not rounding error.}
\label{tab:predictions}
\setlength{\tabcolsep}{3pt}
\begin{tabular}{@{}p{.29\linewidth}p{.41\linewidth}p{.27\linewidth}@{}}
\toprule
Prediction (source) & Test and outcome & Not established\\
\midrule
An $r$-target interaction appears no earlier than $\eta^r$ (Thm.~\ref{thm:smooth-support-v3}, Prop.~\ref{prop:order-word}) & Small-step slopes of target-cube coefficients: two-factor $2.00/3.00$ ($r=2,3$; Section~\ref{app:original-study}); GELU $2.00/3.00$; checkpoint fast states $1.99/2.87$ (125M) and $1.99/2.91$ (350M) & Behavior at native step sizes (125M original grid: $.49/.40$)\\
Independent updates: state affine in the targets; a curved readout still mixes them; every order difference is exactly zero (Cor.~\ref{cor:order-consequences}) & State coefficient at the floor and output coefficient nonzero (GELU; released layer, where it exceeds the sequential output coefficient); order differences at the floor in all systems & Size of the readout term in the pretrained checkpoints\\
Two writes ($r=2$), leading order: the forward-minus-reversed output coefficient keeps the Lie-bracket component $\nabla h^\top[L_1,L_2]$ of the update interaction (Prop.~\ref{prop:two-target}) & GELU: order-swapped output differences are present at $r=2$, and independent-update differences stay below the floor (Section~\ref{app:nonlinear-bridge}) & The bracket coefficient itself: this finite-step difference does not verify the asymptotic coefficient. Theoretical consequence, not tested empirically: the leading-order swap vanishes when the two write fields commute at $\theta_0$ (Prop.~\ref{prop:two-target})\\
Order sensitivity beyond the two-write formula: under sequential updates the leading coefficient can differ across orderings of $r\ge3$ writes (Prop.~\ref{prop:order-word}) & Order-swapped differences present: GELU at $r=2,3$ (Section~\ref{app:nonlinear-bridge}); released layer at $r=3$, in the state and output (Section~\ref{app:actual-ttt-default}); 125M and 350M checkpoints at $r=3$ and $\eta=.1$, at the fast state, canonical response, and controlled output (Table~\ref{tab:checkpoints}) & A reduction to the two-write bracket formula: at $r\ge3$, readout and write-field derivatives can jointly contribute (Section~\ref{app:two-target}). The order-swapped exponent in the checkpoints (measured only at $\eta=.1$); behavioral use. Theoretical consequence, not tested empirically: every leading order difference vanishes when the selected fields commute throughout a neighborhood of $\theta_0$ (Cor.~\ref{cor:commuting})\\
Nested-commutator sums cancel every term below $\eta^r$ at fixed targets (Thm.~\ref{thm:chronology-v2}, Prop.~\ref{thm:target-affine-v3}) & Two-factor: exact for $r=2$--$5$, slopes $1.99$--$4.90$; GELU: lower-target leakage removed by a local-derivative correction ($r=3,4$) & A target-cube coefficient; correction without known derivatives\\
Exact two-factor coefficients: chain, parity, strength law (Prop.~\ref{thm:filtration-v2}, Thms.~\ref{thm:survival}--\ref{thm:parity}, Prop.~\ref{prop:strength}) & Chain matched by direct extraction; parity coefficients $(B_2,\dots,B_5)=(0,8,0,32)$ matched to $7\times10^{-15}$; strength law prospectively within about $2\%$ (Sections~\ref{app:consistency-checks} and~\ref{app:prospective}) & Other parametrizations; finite-step responses\\
Lower-order responses dominate by a factor $\propto\eta^{-2(r-1)}$ (Cor.~\ref{cor:visibility-hierarchy-v5}) & Not tested asymptotically; one finite-step point outside the assumptions shows the hiding (Figure~\ref{fig:hiding}) & The asymptotic law\\
\bottomrule
\end{tabular}
\end{table}

\paragraph{Protocol terms.}
\emph{Prospective} or \emph{precommitted} denotes a specification recorded before the corresponding result-producing run; \emph{locked} or
\emph{fixed} denotes choices held unchanged for the reported evaluation or replication.  Analyses added afterward are identified as subsequent audits or
robustness analyses.

\section{Terminology and Notation}
\label{app:terminology}

The main text uses plain terms.  The appendix tables, archived data, and code use some older
labels; this table connects them.

\begin{center}
\small
\begin{tabular}{p{.32\linewidth}p{.60\linewidth}}
\toprule
Label in appendix and archive & Meaning\\
\midrule
value, $v_i$; target, $y_i$ & The target written at update $i$\\
$x_i$; $x,x'$ & Keys: selected keys in processing order, or a pair of consecutive keys; these letters never denote targets\\
memory, history & One key--target pair written by an update; when deleted in a behavioral test, a whole operation\\
Dynamic / Stale & Sequential / independent updates (\cref{sec:setup})\\
Frozen & Fast updates disabled\\
two-factor model & $f_k(A,w)=w^\top Ak$ with squared-loss updates of both $A$ and $w$\\
support $r$ (theory) & Number of distinct target sources varied, with keys, step sizes, other targets, and query fixed\\
support $r$ (behavior) & Number of retained operations in a M\"obius term over operation subsets. In ControlledTTT (Section~\ref{app:functional-support-analysis}), omitted operations are masked at their original slots, so positions are preserved and each operation is one write; in the pretrained two-step task (Section~\ref{app:ablation-nonspecific}), instructions are deleted from the prompt, which also changes token positions and chunk boundaries. In both, an operation's key and target are removed together\\
chronology & Processing order; a chronology coefficient difference is the forward-minus-reversed difference of a mixed-target coefficient (the order-swapped difference in Section~\ref{sec:reading-state}).\\
relative order difference & $\|c_{\mathrm f}-c_{\mathrm r}\|$ over a norm of the forward and reversed coefficient vectors: their maximum in the pretrained probes, their mean in the default-initialization localization; for the scalar output coefficient of the nonlinear bridge, $|c_{\mathrm f}-c_{\mathrm r}|/\max\{(|c_{\mathrm f}|+|c_{\mathrm r}|)/2,\ \text{output floor}\}$ (Table~\ref{tab:nonlinear-bridge})\\
Walsh or Boolean-cube coefficient & Average over $\pm$ target values weighted by the product of the signs\\
\bottomrule
\end{tabular}
\end{center}
Theory support and behavioral support are different quantities, as are $\eta$-order, Walsh degree, and task depth; they
coincide only in specific constructions.

\section{General support generation and complete cancellation}
\label{app:support-cancellation}

\subsection{Proof of the smooth support filtration}

Write the trajectory as a composition of the maps in
\cref{thm:smooth-support-v3}.  Differentiating with respect to a target $y_i$ can
first introduce that source only at update $i$, where
\[
D_{y_i}\Phi_i^\eta=\eta D_{y_i}G_i^\eta.
\]
Before and after this injection, state Jacobians and the higher state derivatives
appearing in the multivariate chain rule are uniformly $O(1)$ on the common compact
neighborhood.  Every derivative tree contributing to
$D_{y_{i_1}}\cdots D_{y_{i_r}}h(\theta_T)$ contains one such source derivative for
each distinct selected memory.  Hence every tree contains at least $r$ explicit
eta factors.  The number of trees is finite at fixed horizon and derivative order,
which proves the uniform $O(\eta^r)$ bound.  Vector observables follow
componentwise.

If the maps are formal power series, or analytic on a common polydisc, expansion in
target monomials gives
\[
\ordeta(\theta_{T,\alpha})\ge|\supp(\alpha)|.
\]
Analyticity is required for this convergent coefficient interpretation, not for the
smooth mixed-response theorem.  Repeated derivatives of one source do not buy
additional eta powers; support counts distinct source memories.

\subsection{Universal proper-marginal cancellation}

A fixed-target contrast assigns a weight $c_\pi$ to each ordering $\pi\in S_r$ of the $r$ updates.  Let $W_i^\eta=U_i^\eta-I=O(\eta)$.  For a subset
$S=\{s_1<\cdots<s_m\}\subseteq[r]$ and an ordering $\tau\in S_m$ of it, the \emph{deletion marginal} is
\[
m_{S,\tau}(c)=\sum_{\pi}c_\pi,
\]
summed over all orderings $\pi$ that restrict to the order $s_{\tau(1)},\ldots,s_{\tau(m)}$ after every update outside $S$ is deleted.  It is called \emph{proper} when $S\ne[r]$.  Expanding each factor but not its internal eta
series gives the exact identity
\[
\sum_{\pi\in S_r}c_\pi U_{\pi_1}\cdots U_{\pi_r}
=\sum_{S\subseteq[r]}\sum_{\tau\in S_{|S|}}
m_{S,\tau}(c)W_{s_{\tau(1)}}\cdots W_{s_{\tau(m)}}.
\]
If every proper deletion marginal vanishes, only $S=[r]$ remains, and the contrast
is $O(\eta^r)$ for every admissible near-identity family.

For necessity, attach independent formal scales $t_i$ to smooth flows whose
pullbacks begin $I+\eta t_i\mathcal L_{X_i}+O(\eta^2)$.  The coefficient of
$\eta^{|S|}\prod_{i\in S}t_i$ is
\[
\sum_{\tau\in S_m}m_{S,\tau}(c)
\mathcal L_{X_{s_{\tau(1)}}}\cdots\mathcal L_{X_{s_{\tau(m)}}}.
\]
Ordered derivative words can be separated by smooth polynomial vector fields on a
finite word-coordinate space, so universal cancellation forces every coefficient
$m_{S,\tau}(c)$ to vanish.  This proves
the universal-cancellation characterization without assuming arbitrary linear operators
are realizable learner updates.

The \emph{kernel} $\Cr_r=\{c:\ m_{S,\tau}(c)=0\text{ for all }S\subsetneq[r]\text{ and all }\tau\}$, the set of weights whose proper deletion marginals all vanish, is the classical top proper-marginal space in the injective-word
complex, with dimension $!r$ \citep{clemencon2014rankings,hanlon2004hodge}.  The
precise symmetric-group representation label may carry the conventional sign/dual
twist; the kernel and dimension are the only facts used here.

\subsection{Connected sector}

For $c\in\Cr_r$, let
$P_c(A_1,\ldots,A_r)=\sum_\pi c_\pi A_{\pi_1}\cdots A_{\pi_r}$.  Requiring
$P_c$ to be a derivation for arbitrary derivations $A_i$ is equivalent to the
primitive coproduct identity
\[
\Delta P_c=P_c\otimes1+1\otimes P_c.
\]
By the classical Friedrichs characterization, primitive tensor-algebra elements
are exactly free-Lie elements \citep{reutenauer1993free}.  Therefore the
universally derivation-valued subspace of $\Cr_r$ is $\Lie(r)$.  The contrast
$[U_1,U_2][U_3,U_4]$ is the simplest disconnected witness outside that sector.

\section{Update and Readout Interactions: Proofs}
\label{app:two-target}

\begin{proof}[Proof of \cref{prop:two-target}]
Let $\Phi_i^\eta(\theta;y_i)=\theta+\eta(D_i(\theta)+L_i(\theta)y_i)+\eta^2R_i^\eta(\theta;y_i)$, with $D_i,L_i\in C^2$, $h\in C^3$, and
$R_i^\eta$ bounded in $C^2$ on a common compact set for targets in a bounded set.  Put $\theta_1=\Phi_1^\eta(\theta_0;y_1)$ and
$\theta_2=\Phi_2^\eta(\theta_1;y_2)$.  Only $\theta_1$ depends on $y_1$ before the second update, so $\partial_{y_1}\theta_1=\eta L_1(\theta_0)+O(\eta^2)$, and
$\partial_{y_2}\theta_2=\eta L_2(\theta_1)+O(\eta^2)$.  Differentiating again,
\[
\partial_{y_1}\partial_{y_2}\theta_2=\eta\,DL_2(\theta_1)[\partial_{y_1}\theta_1]+O(\eta^3)
=\eta^2DL_2(\theta_0)[L_1(\theta_0)]+O(\eta^3).
\]
Also $\partial_{y_1}\theta_2=\eta L_1(\theta_0)+O(\eta^2)$.  The chain rule for $h(\theta_2)$ gives
\[
\partial_{y_1}\partial_{y_2}h(\theta_2)
=\nabla h(\theta_2)^\top\partial_{y_1}\partial_{y_2}\theta_2
+\nabla^2h(\theta_2)[\partial_{y_1}\theta_2,\partial_{y_2}\theta_2],
\]
and evaluating at $\theta_0$, with $\theta_2-\theta_0=O(\eta)$, gives \cref{eq:two-target}.

For independent updates, $\theta_2^{\mathrm{ind}}=\theta_0+\delta_1(y_1)+\delta_2(y_2)$ with $\delta_i(y_i)=\Phi_i^\eta(\theta_0;y_i)-\theta_0$.  The mixed
state derivative is exactly zero, so only $\nabla^2h[\partial_{y_1}\delta_1,\partial_{y_2}\delta_2]=\eta^2L_1^\top\nabla^2h\,L_2+O(\eta^3)$ remains.  The sum does not
depend on order, so every order difference is exactly zero for every $h$.

Subtracting \cref{eq:two-target} for the reversed order cancels the symmetric readout term and the symmetric part of the update term, and leaves
$\eta^2\nabla h^\top(DL_2L_1-DL_1L_2)+O(\eta^3)=\eta^2\mathcal L_{[L_1,L_2]}h+O(\eta^3)$, using $[X,Y]=DY[X]-DX[Y]$.
\end{proof}

\paragraph{Decomposition of the update term.}
Write $S=\tfrac12\nabla h^\top(DL_2L_1+DL_1L_2)$ and $Q=\nabla h^\top[L_1,L_2]$.  The forward coefficient of $\eta^2$ is
$L_1^\top\nabla^2h\,L_2+S+\tfrac12Q$, and the reversed one is $L_1^\top\nabla^2h\,L_2+S-\tfrac12Q$.  This is a statement about the leading coefficient at two targets.  Higher-order terms of a finite-step response need not split in this way, and the split does not carry over unchanged to $r\ge3$.

\paragraph{Affine dependence on targets.}
With squared loss, if each $L_i=\nabla f_{k_i}$ is constant, then $f_{k_i}$ is affine, $D_i=-f_{k_i}L_i$ is affine, and each update is affine in $(\theta,y_i)$ with a linear part independent of the targets; \cref{app:static} then gives affine dependence of $\theta_T$ on the targets at every $\eta$.
Straight, parallel level sets alone are not sufficient: for $f=g(c^\top\theta)$ with nonlinear $g$, the gradient keeps its direction $c$ and changes length.  For two such outputs $f_{k_i}=g_i(c^\top\theta)$, the update term of Proposition~\ref{prop:two-target} is $g_2''\,g_1'\,\|c\|^2\,\nabla h^\top c$, evaluated at $\theta_0$, which is nonzero whenever $g_2''\neq0$, $g_1'\neq0$, and $\nabla h^\top c\neq0$.

\paragraph{Raw order differences.}
With $X_i=D_i+y_iL_i$, \cref{thm:chronology-v2} gives a raw swap of $\eta^2\mathcal L_{[X_1,X_2]}h+O(\eta^3)$, where
\[
[X_1,X_2]=[D_1,D_2]+y_2[D_1,L_2]+y_1[L_1,D_2]+y_1y_2[L_1,L_2].
\]
Only the last term is an interaction between the two targets.  The first is present even at zero targets.

\paragraph{A finite-step order swap with no update interaction.}
Take $f_{k_i}(\theta)=\phi_i^\top\theta$ with squared loss and the readout $h(\theta)=\tfrac12\theta^\top P\theta$ with $P$ symmetric.  By \cref{prop:linear-additive}, with $M_i=I-\eta\phi_i\phi_i^\top$, the forward order gives $\theta_2=M_2M_1\theta_0+\eta M_2\phi_1y_1+\eta\phi_2y_2$, so the state has no mixed coefficient at any step size, and the constant fields have $[L_1,L_2]=0$.  Since $h$ is quadratic, the mixed output coefficient is exactly
\[
\partial_{y_1}\partial_{y_2}h(\theta_2)=\eta^2\phi_1^\top M_2P\phi_2
=\eta^2\phi_1^\top P\phi_2-\eta^3(\phi_1^\top\phi_2)(\phi_2^\top P\phi_2),
\]
and the reversed order exchanges the indices.  Subtracting,
\[
\partial_{y_1}\partial_{y_2}h\bigl|_{\text{forward}}-\partial_{y_1}\partial_{y_2}h\bigl|_{\text{reversed}}
=\eta^3(\phi_1^\top\phi_2)\bigl(\phi_1^\top P\phi_1-\phi_2^\top P\phi_2\bigr)
\]
at every $\eta$.  The $\eta^2$ term vanishes, as \cref{prop:two-target} requires, but the difference is generally nonzero: for $\phi_1=e_1$, $\phi_2=e_1+e_2$, and $P=\operatorname{diag}(1,2)$ it equals $-2\eta^3$.  A nonzero finite-step output swap therefore does not by itself identify an update interaction.  Independent updates still give exactly zero here, so the comparison with them does not settle the question either.

\begin{proof}[Proof of \cref{prop:order-word}]
Write $U_ih=h\circ\Phi_i^\eta$, so that $U_{\pi(1)}\cdots U_{\pi(r)}h=h\circ\Phi_{\pi(r)}^\eta\circ\cdots\circ\Phi_{\pi(1)}^\eta$: the first operator on the left is the earliest update.  Write $U_i=I+V_i$ and expand the product.  A word omitting $V_i$ does not depend on $s_i$, because
$V_j$ depends on the targets only through $y_j$ and nothing else depends on them.  So $\mathsf M_a$ removes every such word, leaving only
$V_{\pi(1)}\cdots V_{\pi(r)}h$.  Put $A_i=\eta\mathcal L_{X_i}$.  The multilinear telescoping identity
\[
V_{\pi(1)}\cdots V_{\pi(r)}-A_{\pi(1)}\cdots A_{\pi(r)}
=\sum_{j=1}^rA_{\pi(1)}\cdots A_{\pi(j-1)}(V_{\pi(j)}-A_{\pi(j)})V_{\pi(j+1)}\cdots V_{\pi(r)}
\]
and the scale estimates of \cref{app:general-r} bound each summand by $C|\eta|^{r+1}\|h\|_{C^{r+1}}$ in $C^0$, uniformly over the finite cube: each summand has $r-1$ first-order factors and one second-order difference, so it uses $r+1$ derivatives of $h$.
Since $\mathcal L_{X_i}=\mathcal L_{D_i+c_iL_i}+as_i\mathcal L_{L_i}$, the signed average keeps only the term with every $as_i\mathcal L_{L_i}$.
\end{proof}

\paragraph{Longer sequences.}
\Cref{prop:order-word} covers exactly the selected updates.  Suppose the gaps between them contain unselected updates that do not depend on the selected targets and whose composition is $\Psi_j^\eta=\Id+O_{C^r}(\eta)$ on the common neighborhood.  Writing $W_jf=f\circ\Psi_j^\eta$, words omitting a selected $V_i$ are still removed by $\mathsf M_a$.  Replacing one $W_j$ by $I$ costs $O(\eta)$ and one derivative, so the same count gives the same leading coefficient with remainder $O(\eta^{r+1})$.  This argument needs the unselected maps to be near the identity.  It does not apply when an interleaved map is an arbitrary $O(1)$ transformation, which would change the coefficient by pulling back the fields.

\begin{proof}[Proof of \cref{cor:order-consequences}]
The independent state is $\theta_0+\sum_i\delta_i(y_i)$ with $\delta_i=\eta(D_i(\theta_0)+y_iL_i(\theta_0))+O(\eta^2)$, the same for every order, so order differences vanish exactly.  Taylor expansion of $h$ to order $r$ with $C^{r+1}$ remainder, followed by $\mathsf M_a$, removes all terms that do not contain every $as_i\eta L_i(\theta_0)$, leaving $(a\eta)^rD^rh(\theta_0)[L_1,\ldots,L_r]$.
\end{proof}

For $r=2$, \cref{prop:two-target} gives the leading order swap $\eta^2\nabla h^\top[L_1,L_2]$, which vanishes for every smooth $h$ when $[L_1,L_2](\theta_0)=0$.

\begin{corollary}[Commuting write fields]
\label[corollary]{cor:commuting}
Under the assumptions of \cref{prop:order-word}, for $r\ge3$, if the selected fields commute pairwise throughout a neighborhood of $\theta_0$, every leading order difference vanishes for every smooth $h$.
\end{corollary}

\begin{proof}[Proof of \cref{cor:commuting}]
If the fields commute on a neighborhood, then $\mathcal L_{L_i}\mathcal L_{L_j}=\mathcal L_{L_j}\mathcal L_{L_i}$ on $C^2$ functions there, so all words in \cref{eq:order-word} coincide at $\theta_0$.  This uses the fields' smoothness and $h\in C^{r+1}$.
\end{proof}

\paragraph{Vanishing brackets at one point are not enough.}
Take $\theta=(a,b,c)$, $L_1=\partial_a$, $L_2=\partial_b$, $L_3=ab\,\partial_a+\partial_c$, $h(\theta)=a$, and $\theta_0=0$.  Then $[L_1,L_2]=0$, $[L_1,L_3]=b\,\partial_a$, and $[L_2,L_3]=a\,\partial_a$, all vanishing at $\theta_0$.  Yet
$\mathcal L_{L_1}\mathcal L_{L_2}\mathcal L_{L_3}h(\theta_0)=1$ while $\mathcal L_{L_3}\mathcal L_{L_2}\mathcal L_{L_1}h(\theta_0)=0$.  Indeed, $\mathcal L_{L_1}\mathcal L_{L_2}\mathcal L_{L_3}-\mathcal L_{L_1}\mathcal L_{L_3}\mathcal L_{L_2}=\mathcal L_{L_1}\mathcal L_{[L_2,L_3]}$ differentiates the bracket.
These are general target-affine fields and need not be gradients.

Commutation is needed on a neighborhood of $\theta_0$, not only at $\theta_0$, because at $r\ge3$ the coefficient differentiates the brackets; and unlike the two-target case, an order difference at $r\ge3$ can combine derivatives of the write fields with higher derivatives of $h$. These statements concern leading coefficients only.

\paragraph{Commuting and straight level sets are different conditions.}
Constant fields commute.  Commuting fields need not be constant, as with $a\partial_a$ and $b\partial_b$.  Fields can keep one direction and still fail to commute, as with $g_1(a+b)(\partial_a+\partial_b)$ and $g_2(a+b)(\partial_a+\partial_b)$ whose bracket is generically nonzero.  With $g_1=g_2=g$ the two fields coincide, so the bracket vanishes while the update term $g''g'\|c\|^2\nabla h^\top c$ of the outputs $g(c^\top\theta)$ above generally does not.  Vanishing leading coefficients are also different from exact vanishing: higher-order terms from $D_i$, $R_i^\eta$, and repeated applications of the fields may remain at finite $\eta$.

\paragraph{Higher-order readout contributions.}
In a forward/reverse comparison, the fully symmetric derivative $D^rh[L_1,\ldots,L_r]$ cancels; other terms containing second or higher derivatives of $h$ together with derivatives of $L_i$ need not cancel at $r\ge3$.  The order-swapped coefficient is therefore a sequential-update signature, but it is not generally a single vector field applied to $h$, and the two-target reading does not extend to it unchanged.

We spot-checked \cref{prop:two-target}, \cref{prop:order-word}, and \cref{cor:order-consequences} with exact symbolic expansions on arbitrary polynomial models ($r=2,3$); these checks use no model training or data, and they do not replace the proofs.

\section{General-r chronology theorem: conventions and proof}
\label{app:general-r}

This appendix records a classical fixed-target result used by the fixed-target contrasts of Sections~\ref{sec:generation}--\ref{sec:measuring}.  It concerns ordinary trajectories at fixed targets and does not vary the targets.

Let $K\Subset K_+\Subset\Omega\subset\R^n$, where $K_+$ contains every partial
trajectory of length at most $r$ from $K$ for all sufficiently small $|\eta|$.
Assume
\[
\Phi_i^\eta=\Id+\eta X_i+\eta^2R_i^\eta,
\qquad X_i\in C^r,
\qquad \sup_{|\eta|\le\eta_0}\|R_i^\eta\|_{C^r(K_+)}<\infty,
\]
on a neighborhood of $K_+$, and let $h\in C^{r+1}(\Omega;\R^m)$.  Write $U_i^\eta h=h\circ\Phi_i^\eta$; a product of these operators lists updates in temporal order from left to right.  A \emph{multilinear commutator expression} $\ell$ in $r$ letters is a bracket expression using each letter once.

\begin{theorem}[Signed sums of orderings]
\label{thm:chronology-v2}
Under these conditions, with $[X,Y]$ the vector-field commutator, every multilinear commutator expression $\ell$ satisfies
\[
\ell(U_1^\eta-I,\ldots,U_r^\eta-I)h
=\eta^r\mathcal L_{\ell(X_1,\ldots,X_r)}h+O(\eta^{r+1}).
\label{eq:chronology-leading-v4}
\]
\end{theorem}

Because the identity is central, $\ell(U_1,\ldots,U_r)=\ell(U_1-I,\ldots,U_r-I)$, so the left side is a fixed signed sum of ordinary orderings.  The signed sum cancels every order below $r$.  Specializing the learner, state, and readout may still make the $\eta^r$ coefficient vanish.

On nested compact domains, Taylor's theorem and the chain rule give the scale
estimates
\[
\|(U_i-I)f\|_{C^{k-1}}\le C|\eta|\|f\|_{C^k},
\quad
\|(U_i-I-\eta L_{X_i})f\|_{C^{k-2}}
\le C\eta^2\|f\|_{C^k}.
\]
The common trajectory neighborhood makes the constants uniform through the fixed
number of compositions.

Set $V_i=U_i-I$.  A multilinear Lie polynomial vanishes when any leaf is replaced
by the central identity.  Expanding $U_i=I+V_i$ therefore gives the exact identity
$\ell(U_1,\ldots,U_r)=\ell(V_1,\ldots,V_r)$.  Put $A_i=\eta L_{X_i}$ and use the
multilinear telescoping identity
\[
\ell(V_1,\ldots,V_r)-\ell(A_1,\ldots,A_r)
=\sum_{j=1}^r\ell(A_1,\ldots,A_{j-1},V_j-A_j,V_{j+1},\ldots,V_r).
\]
Each summand has exactly one second-order difference $V_j-A_j$ and $r-1$
first-order factors.  The scale estimates above therefore lose at most $r+1$
derivatives and, for $h\in C^{r+1}$, give a uniform $C^0(K)$ remainder
$O(\eta^{r+1})$.  Finally,
$[L_X,L_Y]=L_{[X,Y]}$ for the convention
$[X,Y]f=X(Yf)-Y(Xf)$, and induction over the bracket tree completes
the proof of \cref{thm:chronology-v2}.

The theorem needs neither invertibility nor exact flow maps.  For vector-valued
$h$, it applies componentwise.  It guarantees order at least $r$; the leading
coefficient may vanish after field specialization or readout.

The coefficient space is the classical multilinear component of the free Lie
algebra.  A basis is
\[
[x_{\sigma(1)},[x_{\sigma(2)},\ldots,
[x_{\sigma(r-1)},x_r]\ldots]],\qquad \sigma\in S_{r-1},
\]
so its dimension is $(r-1)!$ \citep{reutenauer1993free}.  For $r\ge4$ this
$S_r$ module is generally reducible.

\section{Target-affine decontamination and normalized recovery}
\label{app:target-affine-recovery}

\begin{proposition}[Isolating the all-target term]
\label[proposition]{thm:target-affine-v3}
Under \cref{thm:chronology-v2}, let the scalar-target fields be target-affine, $X_i=D_i+y_iL_i$.  Removing from the leading polynomial of \cref{eq:chronology-leading-v4} every term that omits a selected target leaves
\[
\Delta_{\ell,\mathrm{corr}}^\eta
=\eta^r\Bigl(\prod_{i=1}^r y_i\Bigr)\mathcal L_{\ell(L_1,\ldots,L_r)}h+O(\eta^{r+1}).
\label{eq:decontamination-v4}
\]
The vector-target result is the corresponding $r$-multilinear tensor.
\end{proposition}

\paragraph{What ``removing'' means.}
Here removal is an \emph{algebraic projection of the leading polynomial}: $\mathcal L_{\ell(X_1,\ldots,X_r)}h$ is a polynomial in the targets, and we keep its part multilinear in all of them.  This differs from two other operations in this paper.  \emph{Analytic subtraction} computes specific lower-target terms from known derivatives and subtracts them from a measured output (\cref{app:gelu-geometry}); it can remove only the terms it computes.  \emph{Cube evaluation} applies $\mathsf M_a$ to finite-step runs (\cref{prop:order-word}); it removes every part that omits a selected target, at every order in $\eta$, but it requires runs at all sign patterns.

Let each target space $Y_i$ be finite dimensional and write the first-order field
as $X_i=D_i+L_i[y_i]$, where $L_i(\theta):Y_i\to T_\theta\Theta$ is linear.  By
multilinearity of a Lie word $\ell$,
\[
\Delta_\ell^\eta(y)
=\eta^r\sum_{S\subseteq[r]}
\mathcal L_{\ell(Z_1^S,\ldots,Z_r^S)}h+O(\eta^{r+1}),
\]
where $Z_i^S=L_i[y_i]$ for $i\in S$ and $Z_i^S=D_i$ otherwise.  Each summand is
multilinear in exactly the selected target sources.  Subtracting every term with
$S\subsetneq[r]$ leaves
\[
\Delta_{\ell,\mathrm{corr}}^\eta
=\eta^rT_r(y_1,\ldots,y_r)+O(\eta^{r+1}),
\quad
T_r=\mathcal L_{\ell(L_1[y_1],\ldots,L_r[y_r])}h.
\]
This proves \cref{thm:target-affine-v3}, with $y_i$ scalar; a basis expands $T_r$ into coordinates but
is not required by the tensor statement.  The same leading subset expansion holds
for a general $c\in\Cr_r$, although outside $\Lie(r)$ the leading operator need
not be a single vector field.

For a canonical loss
\[
\mathcal L(z,y)=A(z)-\langle y,z\rangle+c(y),\qquad z=f_\theta(k),
\]
the negative-gradient field is
\[
X(\theta;y)=-J_f^\top\nabla A(f_\theta(k))+J_f^\top y,
\]
which is target-affine.  This includes scalar/vector squared loss, canonical
softmax cross-entropy in logit coordinates, Bernoulli cross-entropy in canonical
logit coordinates, and fixed label smoothing.  Target-dependent weights,
temperature, clipping, or nonlinear optimizer preprocessing require a separate
audit.

If $\|R_\eta\|\le C|\eta|^{r+1}$ uniformly in
$\Delta_{\mathrm{corr}}^\eta=\eta^rT_r+R_\eta$, then
\[
\|\eta^{-r}\Delta_{\mathrm{corr}}^\eta-T_r\|\le C|\eta|,
\]
which gives normalized recovery. For random episodes, relative
mean-square convergence requires an $L^2$ remainder and finite nonzero
$\E\|T_r\|^2$; scalar correlation additionally requires positive finite variance.
Sign recovery follows from convergence in probability plus $\Pr(T_r=0)=0$, while
a rate needs a margin assumption.  None of these statements ensures native
finite-step SNR or downstream utility.

\section{General-$r$ constructions and validation}
\label{app:general-r-validation}

\subsection{Explicit recursive contrasts}
With $[A,B]=AB-BA$ and printed words denoting chronological execution, the fixed
$r=4$ contrast is
\[
4321-4312-4213+4123-3214+3124+2134-1234,
\]
and the $r=5$ contrast is
\begin{align*}
&54321-54312-54213+54123-53214+53124+52134-51234\\
&\quad-43215+43125+42135-41235+32145-31245-21345+12345.
\end{align*}
All words are distinct. If $N_r$ is the number of words in this right-nested
family, prefixing and suffixing the new letter produce disjoint sets, so
$N_r=2N_{r-1}=2^{r-1}$. No global minimality follows.

\subsection{two-factor coefficient and slope checks}
The result-producing protocol was locked before evaluation. Exact rational jets
give coefficients of $\eta^0,\ldots,\eta^{r-1}$ equal to zero and a nonzero
$\eta^r$ coefficient for $r=2,3,4,5$. Float64 rollouts use the same eta grid for
all orders and give:
\begin{center}
\small
\begin{tabular}{crrrr}
\toprule
$r$ & paths & $\dim\Lie(r)$ & fitted slope & RMS at $\eta=.004$\\
\midrule
2 & 2  & 1  & 1.9906 & $3.52\times10^{-5}$\\
3 & 4  & 2  & 2.9712 & $2.37\times10^{-7}$\\
4 & 8  & 6  & 3.9340 & $2.30\times10^{-9}$\\
5 & 16 & 24 & 4.8983 & $2.79\times10^{-11}$\\
\bottomrule
\end{tabular}
\end{center}
\begin{figure}[t]
\centering
\includegraphics[width=.5\linewidth]{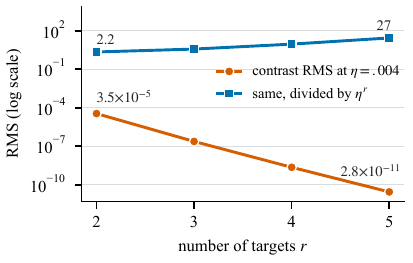}
\caption{\textbf{Size of fixed-target nested-commutator contrasts in the two-factor model.} RMS at $\eta=.004$ for $r=2$--$5$, and the same divided by $\eta^r$. The fall comes from the step size. The contrast sums $2^{r-1}$ orderings, so it is neither $B_r$ nor a test of $\lambda_d$.}
\label{fig:app-contrast-size}
\end{figure}

Matched stale contrasts are below $10^{-3}$ conservative floor units and are
mathematically null because the stale state is permutation invariant.

\subsection{Full $\Lie(4)$ and nonlinear order four}
The classical six-dimensional $\Lie(4)$ projector in the 24-word permutation
space is approximately $6.39\times10^4$ cleaner than fixed random six-dimensional
zero-sum subspaces for the prespecified operator-order signal. This does not imply value
purity: under generic initialization, full value-degree-four energy is only
$0.0129\%$ in the corresponding two-factor diagnostic.

The canonical controlled GELU learner was reused without tuning. Its fixed quartic
contrast has slope $3.9953$, RMS $1.656\times10^{-10}$ at $\eta=.008$, signal
$497$--$945$ floor units, and stale magnitude $4.88\times10^{-4}$ floor units.
The value spectrum is dominated by degree three ($61.16\%$), while degree four is
$0.598\%$. At the fixed $\eta=.008$ audit point, the median raw
lower-support/degree-four energy is $111.103$, the median corrected energy is
$0.01726$, and the median of the five per-seed reduction ratios is
$6996.59\times$, with median degree-four retention $1.0$ and median
corrected/true degree-four correlation $0.9914847$. Thus the operator-order theorem passes in a nonlinear learner precisely
where a value-purity interpretation fails.

\section{General iid key-geometry propagation}
\label{app:key-geometry}

For independent iid keys $x,x'$ with raw second moment
$\Sigma=\E[xx^\top]$, set
\[
M_{x,x'}=(x^\top x')I+xx'^\top+2x'x^\top,
\qquad
\mathcal T_\Sigma(Q)=\E[M_{x,x'}QM_{x,x'}^\top].
\]
Direct expansion and independence give
\[
\mathcal T_\Sigma(Q)=
\mu Q+3(Q\Sigma^2+\Sigma^2Q)+4\Sigma Q\Sigma
+5\operatorname{tr}(Q\Sigma)\Sigma,
\qquad \mu=\operatorname{tr}(\Sigma^2).
\]
Only the raw second moment is required in this iid-pair calculation.  Dependence
within a pair introduces joint fourth moments.

For disjoint independent chronological pairs,
\[
Q_{m+1}=\mathcal T_\Sigma(Q_m),
\quad Q_0^{\mathrm{even}}=\beta_0\beta_0^\top,
\quad Q_0^{\mathrm{odd}}=H_0\Sigma H_0^\top.
\]
Then $\E\|B\|^2=\operatorname{tr}Q_m$, and an independent query with raw second
moment $\Gamma$ has scalar energy $\operatorname{tr}(\Gamma Q_m)$.  In the
spherical case $\Sigma=I/d$,
\[
\operatorname{tr}\mathcal T_{I/d}(Q)
=\left(\frac6d+\frac{10}{d^2}\right)\operatorname{tr}Q.
\]
This trace identity does not make the full operator scalar on every matrix.
Anisotropic eigendirections can contract or grow; correlated keys generally
require conditional or multi-time propagation rather than powers of one fixed map.

\section{Full Notation and Coefficient Definitions}
\label{app:notation}

\paragraph{Model.}
The factor state is \(\theta_t=(A_t,w_t)\in\R^{h\times d}\times\R^h\), the effective predictor is \(\beta_t=A_t^\top w_t\), and both factors in a simultaneous update are evaluated at \(\theta_{t-1}\). Initialization and keys are independent of the formal values and eta variable.

\paragraph{Polynomial expansion.}
For finite \(T\), the two-factor recurrence is polynomial, so
\[
 \theta_T(\eta,v_1,\ldots,v_T)
 =\sum_{\alpha\in\mathbb N_0^T}
   \theta_{T,\alpha}(\eta)v^\alpha
\]
has finitely many nonzero terms. Each \(\theta_{T,\alpha}\) is a polynomial in \(\eta\). Vector and matrix eta valuation is the least degree at which any component is nonzero.

\paragraph{Square-free coefficients.}
For \(S=\{i_1<\cdots<i_r\}\), write \(v_S=\prod_{i\in S}v_i\) and
\[
 C_S=\coef{\eta^rv_S}{\theta_T}
 =(C_S^A,C_S^w).
\]
Operator composition is right-to-left: \(L_{k_{i_1}}\) acts first. The predictor and query coefficients are
\[
 B_S=\coef{\eta^rv_S}{\beta_T},
 \qquad
 Y_S(q)=q^\top B_S.
\]
The corresponding leading contribution to the actual predictor is \(\eta^rB_Sv_S\), and to the squared predictor norm is proportional to \(\eta^{2r}\).

\paragraph{Norms.}
We use absolute value for scalars, \(\norm{\cdot}_2\) for vectors, \(\norm{\cdot}_F\) for matrices, and
\[
 \norm{(A,w)}_\Theta^2=\norm{A}_F^2+\norm{w}_2^2
\]
only for fixed-coordinate factor-state comparisons.

\paragraph{Assumption boundaries.}
The leading-chain theorem is for a memoryless causal update with first jet \(I+\eta(D_k+vL_k)\), value-independent eta-regular initialization, linear \(L_k\), and distinct square-free targets. Persistent unscaled optimizer state, such as a momentum buffer that receives a gradient without eta scaling, requires a separate filtration and can invalidate the later-carry argument for the augmented state. Repeated numerical keys or values do not alter formal identities, but setting two formal values equal changes the meaning of target support.

\subsection{Static affine closure proof}
\label{app:static}

This section proves \cref{prop:linear-additive}. In its notation, \(u_t=\theta_t\), \(h_t=\phi_t\), and \(v_t=y_t\).

Let \(M_t=I-\eta h_th_t^\top\). The fixed-feature update is
\[
 u_t=M_tu_{t-1}+\eta h_tv_t.
\]
All \(M_t\) are independent of target values. Therefore
\[
 u_T=M_T\cdots M_1u_0
 +\eta\sum_{i=1}^T M_T\cdots M_{i+1}h_iv_i.
\]
This is affine in \((v_1,\ldots,v_T)\), proving the static baseline. The argument also allows value-independent, time-varying step sizes.

\paragraph{What the same argument covers.}
\Cref{prop:linear-additive} is stated for scalar outputs and a fixed step size, and its statement is not changed here. Its proof uses only that each update has the form \(u_t=M_tu_{t-1}+B_tv_t+b_t\) with \(M_t\), \(B_t\), and \(b_t\) independent of all target values, since then
\[
 u_T=M_T\cdots M_1u_0+\sum_{i=1}^T M_T\cdots M_{i+1}(B_iv_i+b_i),
\]
which is affine in the targets. With keys held fixed, the following cases have this form.
\begin{itemize}
\item \emph{Target-independent gates and step sizes.} For \(u_t=G_t\bigl(u_{t-1}+\eta_t(v_t-h_t^\top u_{t-1})h_t\bigr)\) with a fixed matrix \(G_t\) and a fixed step size \(\eta_t\), \(M_t=G_t(I-\eta_th_th_t^\top)\) and \(B_t=\eta_tG_th_t\).
\item \emph{Affine outputs.} A fixed offset in \(f_{k_t}(u)=h_t^\top u+c_t\) contributes only \(b_t=-\eta c_th_t\).
\item \emph{Vector outputs.} For \(f_{k_t}(u)=H_tu\) with vector targets, \(M_t=I-\eta H_t^\top H_t\) and \(B_t=\eta H_t^\top\). The state is affine jointly in the target coordinates, so it has no mixed coefficient across distinct targets.
\item \emph{Linear and feature-map attention.} For a memory matrix \(A\) and \(f_k(A)=A\phi(k)\) with a fixed feature map \(\phi\) (\(\phi(k)=k\) for linear attention), the Delta rule \(A_t=A_{t-1}+\eta(y_t-A_{t-1}\phi_t)\phi_t^\top=A_{t-1}(I-\eta\phi_t\phi_t^\top)+\eta y_t\phi_t^\top\) is the vector-output case after vectorization, with \(H_t=\phi_t^\top\otimes I\). The write \(A_t=A_{t-1}+y_t\phi_t^\top\), which uses no prediction error, has \(M_t=I\).
\end{itemize}
The argument does not cover a nonlinear map between writes, or a gate or normalization computed from the current state, which depends on earlier targets through \(u_{t-1}\). A state-dependent gate can create mixed coefficients even in a model linear in its parameters.

\section{Proof of the Eta-Support Filtration}
\label{app:filtration}

We prove the factor-state statement; the predictor and query statements follow by polynomial convolution.

\begin{proof}[Proof of \cref{thm:filtration-v2}]
At \(t=0\), only the zero multi-index occurs, so the claim holds. Assume it holds at time \(t-1\). Expand
\[
 A=\sum_\alpha A_\alpha v^\alpha,
 \qquad
 w=\sum_\alpha w_\alpha v^\alpha .
\]
For the two-factor drift, coefficient extraction gives finite cubic convolutions
\begin{align}
 \coef{v^\alpha}{D_k^A}
 &=-\sum_{b+c+d=\alpha}
   (w_b^\top A_ck)w_dk^\top,\\
 \coef{v^\alpha}{D_k^w}
 &=-\sum_{b+c+d=\alpha}
   (w_b^\top A_ck)A_dk .
\end{align}

\emph{Carry.} Copying a coefficient from \(\theta_{t-1}\) preserves both support and eta valuation.

\emph{Drift.} For a nonzero convolution term \(b+c+d=\alpha\), the induction hypothesis lower-bounds its internal eta valuation by
\[
 |\supp(b)|+|\supp(c)|+|\supp(d)|
 \geq|\supp(\alpha)|,
\]
because \(\supp(\alpha)\) is the union of the three supports. The external drift factor \(\eta\) raises the lower bound to \(|\supp(\alpha)|+1\). Summation and cancellation cannot lower valuation.

\emph{Value injection.} Before update \(t\), no coefficient contains the new formal variable \(v_t\). An injection coefficient therefore has \(\alpha_t=1\) and equals
\[
 \eta L_{k_t}\bigl(\theta_{t-1,\bar\alpha}\bigr),
\]
where \(\bar\alpha\) removes coordinate \(t\). Its eta valuation is at least
\[
 1+|\supp(\bar\alpha)|=|\supp(\alpha)|.
\]
These are all contributions, completing the induction.

For \(\beta=A^\top w\), any coefficient convolution has two supports whose union is \(\supp(\alpha)\). The sum of their eta lower bounds is at least the union size. A fixed query is linear and preserves the valuation.
\end{proof}

\paragraph{Repeated powers.}
If drift later creates \(v_i^2\) or \(v_i^3\), multiple convolution factors can share index \(i\). The sum of support sizes is still at least the size of their union. No square-free assumption is used in this proof.

\paragraph{Counterexample boundaries.}
Value-dependent initialization such as \(\theta_0=v_1v_2\) violates the result at eta order zero. Negative eta powers likewise violate regularity. A nonsmooth normalized-gradient map may not possess the coefficient expansion at singular states.

\subsection{Proof of the Leading Ordered Chain}
\label{app:ordered-chain}

\begin{proof}[Leading-chain clause of \cref{thm:filtration-v2}]
For \(S\subseteq\{1,\ldots,t\}\), define
\[
 C_t(S)=\coef{\eta^{|S|}v_S}{\theta_t}.
\]
For the empty set, the eta-zero state is always \(\theta_0\), since every non-carry update contains an external eta.

Fix nonempty square-free \(S\) and inspect update \(t\).

If \(t\notin S\), carry contributes \(C_{t-1}(S)\), injection contains \(v_t\) and cannot contribute, and every drift product producing \(v_S\) partitions \(S\) among its factors. By \cref{thm:filtration-v2}, the internal eta degree is at least \(|S|\); the external drift eta raises it to \(|S|+1\). Hence
\[
 C_t(S)=C_{t-1}(S).
\]

If \(t\in S\), the formal variable \(v_t\) is new. Neither carry nor drift can contain it before update \(t\). Only injection contributes, and linearity of \(L_{k_t}\) gives
\[
 C_t(S)=L_{k_t}C_{t-1}(S\setminus\{t\}).
\]
Applying the second recurrence at selected times and the first at every gap and later time yields
\[
 C_T(S)=L_{k_{i_r}}\cdots L_{k_{i_1}}\theta_0 .
\]
\end{proof}

\paragraph{Why drift never supplies a same-order counterterm.}
An \(r\)-support square-free term at eta degree \(r\) has exactly enough eta budget for the first entry of each selected target variable. Any drift, selected-time correction, or unselected update consumes another eta and therefore occurs at degree at least \(r+1\).

\paragraph{Optimizer caveat.}
The proof assumes a memoryless state or, more generally, no persistent unscaled auxiliary variable that can replay a selected gradient at later times. Coordinate-wise schemes sharing the same first-order jet preserve the displayed leading coefficient; momentum-augmented dynamics need their own statement.

\section{Proof and Consequences of the Alternating Pairing Formula}
\label{app:alternating}

\begin{theorem}[Alternating Pairing Formula]
\label{thm:alternating}
Let \(C_S=(C_S^A,C_S^w)=L_{x_r}\cdots L_{x_1}(A_0,w_0)\). For \(r=2m\), \(m\ge1\),
\begin{align*}
 C_S^A&=(A_0x_1)\left[\prod_{j=1}^{m-1}(x_{2j}^\top x_{2j+1})\right]x_{2m}^\top,\\
 C_S^w&=w_0\prod_{j=1}^{m}(x_{2j-1}^\top x_{2j}).
\end{align*}
For \(r=2m+1\), \(m\ge0\),
\begin{align*}
 C_S^A&=w_0\left[\prod_{j=1}^{m}(x_{2j-1}^\top x_{2j})\right]x_{2m+1}^\top,\\
 C_S^w&=(A_0x_1)\prod_{j=1}^{m}(x_{2j}^\top x_{2j+1}).
\end{align*}
Empty products equal one.
\end{theorem}

\begin{proof}[Proof of \cref{thm:alternating}]
Write
\[
 (A_{r+1},w_{r+1})=L_{x_{r+1}}(A_r,w_r)
 =(w_rx_{r+1}^\top,A_rx_{r+1}).
\]
The formulas hold at \(r=1\):
\[
 A_1=w_0x_1^\top,\qquad w_1=A_0x_1.
\]
Assume the odd formulas hold at \(r=2m+1\). One more injection gives
\begin{align*}
 A_{2m+2}
 &=w_{2m+1}x_{2m+2}^\top\\
 &=(A_0x_1)
   \left[\prod_{j=1}^{m}(x_{2j}^\top x_{2j+1})\right]
   x_{2m+2}^\top,\\
 w_{2m+2}
 &=A_{2m+1}x_{2m+2}\\
 &=w_0
   \left[\prod_{j=1}^{m}(x_{2j-1}^\top x_{2j})\right]
   (x_{2m+1}^\top x_{2m+2}),
\end{align*}
which are the even formulas. Applying \(L_{x_{2m+3}}\) to those even formulas yields the next odd formulas. Induction completes the proof.
\end{proof}

\subsection{Cuts and write order}

The displayed inner products are literal blockwise cut edges. The endpoint \(A_0x_1=0\) kills every block that inherits it; \(w_0=0\) kills the complementary provenance. The full state coefficient vanishes only when both blocks vanish.

At order two, forward and reverse coefficients are
\[
 \begin{aligned}
 C_{\mathrm f}&=\bigl((A_0x_1)x_2^\top,w_0s\bigr),\\
 C_{\mathrm r}&=\bigl((A_0x_2)x_1^\top,w_0s\bigr),
 \end{aligned}
 \quad s=x_1^\top x_2.
\]
For iid spherical keys, with \(a=\norm{A_0}_F^2\) and \(s_0=\norm{w_0}_2^2\),
\[
 \E\ip{C_{\mathrm f}}{C_{\mathrm r}}
 =\frac{a}{d^2}+\frac{s_0}{d},
 \qquad
 \E\norm{C_{\mathrm f}}_\Theta^2
 =\frac{a+s_0}{d}.
\]
The normalized second-moment alignment is \((a/d+s_0)/(a+s_0)\). Thus an \(A\)-dominated initialization can exhibit strong directional rotation under reversal even though exchangeability preserves the complete marginal norm distribution.

\subsection{Factor-Space Random-Key Law}
\label{app:factor-moments}

\begin{proof}[Proof of the factor-state moment equations]
For independent spherical \(x,y\),
\[
 \E(x^\top y)^2=\frac1d,
 \qquad
 \E\norm{A_0x}_2^2
 =\operatorname{tr}\!\left(A_0^\top A_0\E[xx^\top]\right)
 =\frac{\norm{A_0}_F^2}{d}.
\]
Every scalar contraction in \cref{thm:alternating} uses a disjoint pair of keys. It is independent of every other displayed contraction and, where present, of the endpoint \(A_0x_1\). Unit endpoint keys contribute no norm factor.

For \(r=2m\),
\begin{align*}
 \E\norm{C_{2m}^A}_F^2&=\frac{a}{d^m},\quad
 \E\norm{C_{2m}^w}_2^2=\frac{s_0}{d^m}.
\end{align*}
For \(r=2m+1\),
\begin{align*}
 \E\norm{C_{2m+1}^A}_F^2&=\frac{s_0}{d^m},\quad
 \E\norm{C_{2m+1}^w}_2^2=\frac{a}{d^{m+1}}.
\end{align*}
Adding block energies completes the factor-state moment calculation.
\end{proof}

\subsubsection{Raw-second-moment extension}

The sphere is not necessary for a factor-state identity. Let iid keys have finite raw second moment \(M=\E[kk^\top]\), and define
\[
 \nu=\operatorname{tr}M,\qquad
 \mu=\operatorname{tr}(M^2),\qquad
 \gamma_A=\operatorname{tr}(A_0^\top A_0M).
\]
Independence gives \(\E(k_i^\top k_j)^2=\mu\), \(\E\norm{k}^2=\nu\), and \(\E\norm{A_0k}^2=\gamma_A\). Hence
\begin{align*}
 \E\norm{C_{2m}^A}_F^2&=\gamma_A\mu^{m-1}\nu,\quad
 \E\norm{C_{2m}^w}_2^2=s_0\mu^m,\\
 \E\norm{C_{2m+1}^A}_F^2&=s_0\mu^m\nu,\quad
 \E\norm{C_{2m+1}^w}_2^2=\gamma_A\mu^m.
\end{align*}
Correlated keys break this product factorization; anisotropic iid keys do not.

\subsubsection{Multiplicative skew}

For independent sphere keys, \(X=(x^\top y)^2\) satisfies
\[
 \E X=\frac1d,\qquad
 \E X^2=\frac{3}{d(d+2)}.
\]
For \(p\) independent contraction squares,
\[
 \mathrm{CV}^2\!\left(\prod_{j=1}^pX_j\right)
 =\left(\frac{3d}{d+2}\right)^p-1.
\]
The support remains bounded. The formula explains slow empirical convergence of high-order RMS without invoking a heavy-tailed distribution.

\section{Effective-Predictor Dynamics and All-Order Pairing}
\label{app:beta-pairing}

\subsection{Exact finite-eta recurrence}
\label{app:beta-dynamics}

Let \(p=\beta^\top k\), \(e=v-p\), \(G=A^\top A\), and \(s=\norm{w}_2^2\). Simultaneous GD gives
\[
 A^+=A+\eta ewk^\top,\quad w^+=w+\eta eAk.
\]
Direct multiplication yields the closed predictor-side recurrence
\begin{align}
 \beta^+
 &=\beta+\eta e(G+sI)k+\eta^2e^2p\,k,
 \label{eq:app-beta}\\
 G^+
 &=G+\eta e(\beta k^\top+k\beta^\top)
   +\eta^2e^2s\,kk^\top,
 \label{eq:app-G}\\
 s^+
 &=s+2\eta ep+\eta^2e^2k^\top Gk.
 \label{eq:app-s}
\end{align}
In particular, \(H_0k\) is only the coefficient of \(\eta v\) in \(\beta^+-\beta\) at the initial state: the complete first step also contains the current-output term \(-\eta p(G+sI)k\) and the \(\eta^2\) term in \cref{eq:app-beta}.  Thus \((\beta,G,s)\) is closed and hidden-coordinate free, while \(\beta\) alone is not. The combination \(H=G+sI\) is convenient but is not closed without separate \(G,s\), because the eta-squared terms distinguish \(s\,kk^\top\) and \((k^\top Gk)I\).

\subsection{Leading partition formula}

For \(R\subseteq S\), let \(C_R=(C_R^A,C_R^w)\) be the ordered factor chain, with \(C_\varnothing=(A_0,w_0)\). Polynomial convolution gives
\begin{equation}
 B_S
 =\sum_{R\subseteq S}(C_R^A)^\top C_{S\setminus R}^w .
 \label{eq:partition}
\end{equation}
At eta degree \(|S|\), the two factor supports must form a disjoint partition; otherwise the value monomial has a repeated exponent or different support. This identity explains why projecting only \(C_S\) is insufficient: products of lower-order factor coefficients contribute at the same eta order.

\subsection{Pair extraction}

Introduce formal amplitudes \(u,v\) for two injections at keys \(x,x'\):
\begin{align*}
 A_1&=A+uwx^\top,\quad w_1=w+uAx,\\
 A_2&=A_1+vw_1x'^\top,\quad w_2=w_1+vA_1x'.
\end{align*}
The coefficient linear in the first injection is
\begin{align}
 \coef{u}{A_1^\top w_1}
 &=A^\top Ax+\norm{w}_2^2x=(G+sI)x.
 \label{eq:first-injection}
\end{align}
Extracting the bilinear term after two injections gives
\begin{align}
 \coef{uv}{A_2^\top w_2}
 &=(x^\top x')\beta+x(\beta^\top x')+2x'(\beta^\top x)\nonumber\\
 &=\Ms{x}{x'}\beta.
 \label{eq:pair-extraction}
\end{align}

\begin{proof}[Proof of \cref{thm:parity} (pair recurrence)]
At eta order \(r\), selected targets contribute only their value injections, by the same eta-budget argument as \cref{thm:filtration-v2}. Pair chronological injections as \((x_1,x_2),(x_3,x_4),\ldots\). Repeated use of \cref{eq:pair-extraction} propagates the effective coefficient through one \(\mathcal M\) per pair. At even order the initial seed is \(\beta_0\). At odd order, leave \(x_1\) unpaired; \cref{eq:first-injection} supplies \(H_0x_1\), and later pairs propagate it. Unselected and later writes carry the leading coefficient unchanged.
\end{proof}

The pair recurrence collapses the \(2^r\)-term partition identity \cref{eq:partition} to \(O(r)\) matrix-free operations. It is an exact coefficient identity, not an approximation to the factor expansion.

\subsection{Low-order cancellation}

At order two, write
\[
 B_{12}=M_{12}\beta_0,\qquad
 M_{12}=(x_1^\top x_2)I+x_1x_2^\top+2x_2x_1^\top.
\]
Thus \(\beta_0=0\) is sufficient for cancellation, while special key/\(\beta_0\) nullspaces can also cancel. For unit keys with \(\rho=x_1^\top x_2\neq0\),
\[
 \det M_{12}=2\rho^{d-2}(3\rho^2-1),
\]
with the zero-correlation case treated directly. At order three, the odd-order recurrence depends on \(H_0\), so \(\beta_0=0\) is neither sufficient nor necessary for cancellation. For example, at \(d=1,h=2\), \(A_0=(1,0)^\top\), \(w_0=(0,1)^\top\), and unit keys, \(\beta_0=0\), \(H_0=2\), and \(B_3=8\).

\section{Proof of the Functional Random-Key Law}
\label{app:functional-moments}

Let \(x,x'\) be independent uniform unit vectors and let \(z\) be fixed or independent of them. Decompose
\[
 \Ms{x}{x'}z=a+b+c,
\quad
 a=(x^\top x')z,\quad
 b=x(x'^\top z),\quad
 c=2x'(x^\top z).
\]
Isotropy gives
\[
 \E\norm{a}^2=\frac{\norm{z}^2}{d},\quad
 \E\norm{b}^2=\frac{\norm{z}^2}{d},\quad
 \E\norm{c}^2=\frac{4\norm{z}^2}{d}.
\]
Each scalar cross expectation reduces to
\[
 \E[(x^\top x')(z^\top x)(z^\top x')]
 =\frac{\norm{z}^2}{d^2}.
\]
The coefficients of the three doubled cross terms are \(2,4,4\), summing to ten. Therefore
\begin{equation}
 \E\norm{\Ms{x}{x'}z}^2
 =\left(\frac6d+\frac{10}{d^2}\right)\norm{z}^2
 =\lambda_d\norm{z}^2.
 \label{eq:pair-moment-proof}
\end{equation}

\begin{proof}[Proof of \cref{prop:strength}]
For even order, the pair operators use disjoint independent key pairs. Iterating \cref{eq:pair-moment-proof} from \(z=\beta_0\) gives
\[
 \E\norm{B_{2m}}^2=\norm{\beta_0}^2\lambda_d^m.
\]
For odd order, \(x_1\) is independent of all later pairs and
\[
 \E\norm{H_0x_1}^2
 =\operatorname{tr}\!\left(H_0^2\E[x_1x_1^\top]\right)
 =\frac{\operatorname{tr}(H_0^2)}{d}.
\]
Iterating \(m\) later pair moments proves the odd-order formula in \cref{prop:strength}. Finally, for an independent spherical query,
\[
 \E_q(q^\top B)^2
 =B^\top\E[qq^\top]B
 =\frac{\norm{B}^2}{d},
\]
which proves the queried-output laws.
\end{proof}

\paragraph{Gauge interpretation.}
The even law depends only on \(\norm{\beta_0}\) and is unchanged by every refactorization with the same initial predictor. The odd law depends on \(H_0\), which is invariant under hidden orthogonal changes but not general \(GL(h)\) refactorizations. Both moments concern a vector coefficient in input/predictor space.

\section{Generic Survival, Parity, and Gauge}
\label{app:survival}

\begin{proof}[Proof of \cref{thm:survival}]
Every coordinate of \(B_S\) is polynomial in the selected keys by the pair recurrence in \cref{thm:parity}.

For even \(r=2m\) and \(\beta_0\neq0\), take every selected key equal to \(u=\beta_0/\norm{\beta_0}\). Since
\[
 \Ms{u}{u}z=z+u(u^\top z)+2u(u^\top z),
\]
and the iterate remains parallel to \(u\), every pair multiplies it by four. Thus \(B_S=4^m\beta_0\neq0\) at this witness.

For odd \(r=2m+1\) and nonzero \(H_0\succeq0\), choose a unit \(u\) with \(u^\top H_0u>0\). Taking all keys equal to \(u\) gives a vector whose component along \(u\) is \(4^m u^\top H_0u>0\). Hence the coordinate polynomials are not all identically zero in either case. Their common zero set is a proper algebraic set and has measure zero under any law absolutely continuous with respect to Lebesgue or sphere surface measure.

If \(\beta_0=0\), the even-order formula is structurally zero. Since
\[
 H_0=A_0^\top A_0+\norm{w_0}^2I,
\]
\(H_0=0\) if and only if \(A_0=0\) and \(w_0=0\), which is the trapped odd-order initialization.
\end{proof}

\begin{proof}[Proof of \cref{thm:parity} (parity)]
By the pair recurrence, for fixed keys, $B_{2m}=M_{x_{2m-1},x_{2m}}\cdots M_{x_1,x_2}\beta_0$ and $B_{2m+1}=M_{x_{2m},x_{2m+1}}\cdots M_{x_2,x_3}H_0x_1$, and the matrices $M$ depend only on keys.  Thus the even coefficient depends on the initial factors only through $\beta_0$, and the odd one only through $H_0$.  The scalar witness below shows that $H_0$ is not determined by $\beta_0$.
\end{proof}

\paragraph{Scope of the parity statement.}
It concerns the leading square-free coefficients only.  Complete finite-step responses contain lower-support and higher-$\eta$ terms that depend on the factors in other ways.  Other parametrizations are not covered.  Also, $H_0$ is a matrix; the initial tangent kernel is the function $K_0(q,k)=\nabla f_q(\theta_0)^\top\nabla f_k(\theta_0)=q^\top H_0k$.

\subsection{Gauge audit}

The standard hidden-basis action \((A,w)\mapsto(RA,R^{-\top}w)\), \(R\in GL(h)\), preserves \(\beta\) at a fixed state. It transforms
\[
 G\mapsto A^\top R^\top RA,
 \qquad
 s\mapsto w^\top R^{-1}R^{-\top}w.
\]
The Euclidean gradient step commutes with this action only when \(R^{-\top}=R\), i.e., \(R\in O(h)\). Therefore:
\begin{itemize}
 \item factor-state norms and directions are coordinate dependent;
 \item every \(B_S\) and \(q^\top B_S\) is a functional coefficient for the specified run;
 \item even \(B_{2m}\) is identical across all initial factorizations sharing \(\beta_0\);
 \item odd \(B_{2m+1}\) generally changes under nonorthogonal refactorization through \(H_0\).
\end{itemize}
In overcomplete or degenerate factorizations, the fiber representing one \(\beta\) may contain configurations outside a single regular \(GL(h)\) orbit. Stating the central result directly in \(\beta\) avoids assuming otherwise.

\subsection{Scalar parity witness}

For \(d=h=1\), all keys one, and scalar factors \(a_0,w_0\),
\[
 B_r=
 \begin{cases}
 2^r a_0w_0,&r\ \text{even},\\
 2^{r-1}(a_0^2+w_0^2),&r\ \text{odd}.
 \end{cases}
\]
This witness makes the structural even cancellation at \(\beta_0=0\) and generic odd survival transparent.

\section{Arbitrary-support visibility and the complete $r=3$ construction}
\label{app:r3-complete}

\subsection{Walsh visibility hierarchy}
Fix exactly $r\ge2$ targets under the simultaneous two-factor update, with iid
unit-spherical keys, an independent unit-spherical query, iid Rademacher values,
and fixed finite $\eta$-independent initialization.  Write
\[
\beta_0=A_0^\top w_0,\qquad
H_0=A_0^\top A_0+\|w_0\|^2I,\qquad
f_r^\eta(q;v)=\sum_{S\subseteq[r]}\widehat f_S^\eta v_S.
\]
The Walsh characters are orthonormal under the value-sign average, so the
coefficients are unique and
\[
E_s^\eta=\sum_{|S|=s}|\widehat f_S^\eta|^2,\qquad
N_{<r}^\eta=\sum_{s=1}^{r-1}E_s^\eta
\]
is the exact conditional energy of all nonempty proper-support components, with
no cross terms.  The visibility corollary concerns
$\E_{k,q}N_{<r}^\eta/\E_{k,q}E_r^\eta$, not an expectation of episode-wise
ratios.

For a fixed $|S|=s$, the support filtration and predictor recurrence give
\[
\widehat f_S^\eta=\eta^s q^\top B_s(k_S)+O_{L^2}(\eta^{s+1}).
\]
Set
\[
a=\frac{\operatorname{tr}(H_0^2)}{d^2},\qquad
b=\frac{\|\beta_0\|^2}{d}.
\]
Spherical key/query moments and the $\binom rs$ equal-law supports yield
\[
\E E_s^\eta=\binom rs\eta^{2s}
\begin{cases}
b\lambda_d^{s/2},&s\ \text{even},\\
a\lambda_d^{(s-1)/2},&s\ \text{odd},
\end{cases}
+O(\eta^{2s+1}).
\]
Hence, for fixed finite $r$ and $H_0\ne0$,
\[
\E N_{<r}^\eta=ra\eta^2+O(\eta^3),
\]
because every other nonempty proper support contributes $O(\eta^4)$ or smaller.
Dividing by the parity-specific full-support energy proves
\cref{cor:visibility-hierarchy-v5}.  For odd $r=2m+1$ the factor $a$ cancels,
giving $(2m+1)\lambda_d^{-m}$; for even $r=2m$, $a/b$ gives
\[
\frac{2m\operatorname{tr}(H_0^2)}
{d\|\beta_0\|^2\lambda_d^m}.
\]
Thus
\begin{equation}
\label{eq:hiding-constants}
C_{2m+1}=\frac{2m+1}{\lambda_d^{m}},\qquad C_{2m}=\frac{2m\,\operatorname{tr}(H_0^2)}{d\,\|\beta_0\|^2\,\lambda_d^{m}}.
\end{equation}
The independent query factor $1/d$ appears in both numerator and denominator;
the remaining $d$ in the even constant comes from
$\E\|H_0k_1\|^2=\operatorname{tr}(H_0^2)/d$.

The statement is pointwise as $\eta\to0$ for fixed finite $r,d,h$ and fixed
initialization.  Uniformity over an initialization family additionally requires
bounded factor norms and a leading denominator bounded away from zero.  If
$\beta_0=0$, the leading even full-support coefficient vanishes and the displayed
leading-order law is undefined; the exact finite-$\eta$ energy may start later.
If $H_0=0$, then $A_0=w_0=0$ and the update is trapped.  Finally,
$\lambda_d$ is a strength factor: it attenuates paired coefficients only when
$\lambda_d<1$ and amplifies them in sufficiently small dimension.

\subsection{$r=3$ specialization}
For $r=3$, the preceding expansion gives
\[
\E E_1^\eta=3\eta^2\frac{\operatorname{tr}(H_0^2)}{d^2}+O(\eta^3),\qquad
\E E_3^\eta=\eta^6\lambda_d\frac{\operatorname{tr}(H_0^2)}{d^2}+O(\eta^7).
\]
Moreover $\E E_2=O(\eta^4)$, so total proper-support nuisance and singleton
energy have the same leading term.  This recovers the $r=3$ specialization of
\cref{cor:visibility-hierarchy-v5} exactly, including its constant.

\subsection{Permutation kernel and cubic image}
In this subsection, $\rho_{ij}=k_i^\top k_j$ is the inner product of two write keys and $u_i=q^\top k_i$ is the inner product of write key $i$ with the query; this $u_i$ is unrelated to the target direction $u$ of \cref{app:actual-ttt-pretrained}.  A contrast is a vector of six weights on the orderings $(123,132,213,231,312,321)$.  The normalized leading singleton map sends such a vector to the leading coefficients of the one-target response of the weighted sum, and its \emph{kernel} is the set of weights it sends to zero.  This kernel is
\[
\operatorname{span}\{(0,-1,1,-1,1,0),(1,-1,0,-1,0,1)\}.
\]
Every vector in this kernel is zero sum. In the formal cubic basis
$(\rho_{23}u_1,\rho_{13}u_2,\rho_{12}u_3)$, the two displayed basis vectors map to
$(-1,0,1)$ and $(0,-1,1)$, respectively, proving injectivity of the leading cubic
map on the kernel. The finite-setting audit below uses
$A_0=\sqrt{\alpha}I_d$ and $w_0=0$, hence $H_0=\alpha I_d$, with
$\alpha=\eta^p$ and fixed $p>1$. This eta-dependent initialization is a separate family, specific
to this joint construction.  \Cref{cor:visibility-hierarchy-v5} assumes an initialization fixed independently of $\eta$ and does not supply an asymptotic statement along this family; the values below are finite-step audits at one point of it. For $w_A$, the
leading term is
\[
\alpha\eta^3 q^\top\{\rho_{12}k_3-\rho_{23}k_1\}v_1v_2v_3
=\alpha\eta^3q^\top\mathcal A_{k_1,k_3}k_2\,v_1v_2v_3,
\]
where $\mathcal A_{x,y}z=y(x^\top z)-x(y^\top z)$. 

At $d=8,\eta=.1,p=2$ (so $\alpha=.01$), held-out Walsh audits give $E_1/E_3=33320.6$ for raw
output, $8.0478$ for a simple swap, and $2.122\times10^{-4}$ for $w_A$.
The fixed analytic readout gives NMSE $2.18\times10^{-4}$, $R^2=.999782$,
correlation $.999893$, and sign accuracy $.9964$ on unseen episodes. No contrast
weights or decoder were fit to those episodes.

\subsection{Exact $r=3$ Lie-coordinate recovery}
\label{app:r3-lie}

Use word order $(123,132,213,231,312,321)$ and commutator
$[A,B]=AB-BA$.  Direct expansion gives
\[
[1,[2,3]]=123-132-231+321=(1,-1,0,-1,0,1)=w_B,
\]
and
\[
[2,[1,3]]=213-231-132+312=(0,-1,1,-1,1,0)=w_A.
\]
The vectors are independent and $\dim\Lie(3)=2$, proving
$\operatorname{span}\{w_A,w_B\}=\Lie(3)$ exactly under the manuscript's
trajectory convention.  Thus the standard-$S_3$ description remains correct,
while its representation-theoretic identification is classical.

For the recursive family $C_2=[2,1]$, $C_r=[r,C_{r-1}]$, prefixing and suffixing
the new letter produce disjoint word sets, hence $N_r=2N_{r-1}$ and
$N_r=2^{r-1}$.  This does not establish global minimality.

\section{GELU order-dependent terms and leakage correction}
\label{app:gelu-geometry}

For $f_x(A,w)=w^\top\phi(Ax)$ and squared-loss field
$X_i(v_i)=(v_i-f_i)g_i$, $g_i=\nabla f_i$, exact permutation algebra cancels
update words of length at most two in $w_A$. With
$[X,Y]=DY[X]-DX[Y]$,
\[
\Delta_A=\eta^3\nabla f_q^\top[X_2,[X_1,X_3]]+O(\eta^4).
\]
Trilinearity in the episode-constant values splits this leading polynomial into
Walsh supports. The cubic is
\[
\eta^3v_1v_2v_3\nabla f_q^\top[g_2,[g_1,g_3]],
\]
and the fixed analytic correction subtracts the complementary support-$<3$ part. It is an
explicit ordinary-episode function of the initial state, keys, values, query,
known GELU derivatives, and local fields; it uses no counterfactual value cube,
target, fitted coefficient, or learned decoder.

For exact GELU, $\phi'(z)=\Phi(z)+z\varphi(z)$,
$\phi''(z)=(2-z^2)\varphi(z)$, and
$\phi'''(z)=(z^3-4z)\varphi(z)$. The nested correction levels successively retain the
Jacobian geometry, add $\phi''$, and add $\phi'''$. Median five-seed results are:
\begin{center}
\small
\begin{tabular}{lrrrr}
\toprule
readout & corr. to DL target & sign & $R^2$ & low/cubic\\
\midrule
ordinary $w_A$ & .5079 & .7253 & .2576 & 2.1346\\
Jacobian correction & .8889 & .8754 & .7902 & ---\\
second derivative & .8981 & .8789 & .8066 & ---\\
full local correction & .8981 & .8789 & .8066 & $3.209\times10^{-4}$\\
\bottomrule
\end{tabular}
\end{center}
The full correction retains measured cubic energy to reported precision and has
correlation $.99984$ with the post-hoc true GELU cubic; the table instead reports
correlation to the fixed two-factor target. The true cubic itself has
about $.90$ correlation with the fixed two-factor target; thus decontamination
exposes the available nonlinear order-dependent term rather than forcing an exact
two-factor identity.

\begin{figure}[h]
  \centering
  \includegraphics[width=.88\textwidth]{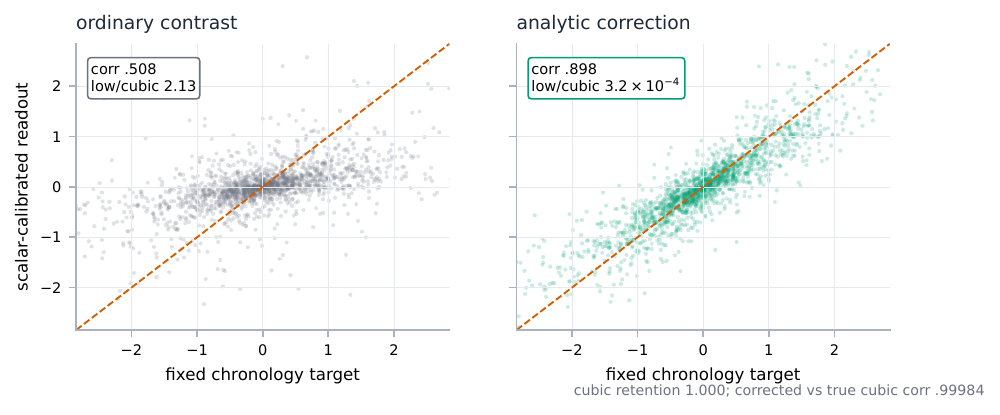}
  \caption{\textbf{Order-dependent term under a nonlinear readout.}  In the controlled GELU
  setting, the ordinary contrast mixes the $r=3$ target with lower-target leakage (left).  An analytic
  correction removes this leakage (right), without fitting a decoder or amplifying the signal.}
  \label{fig:gelu-decontamination}
\end{figure}

\section{Controlled Nonlinear Mechanism Bridge}
\label{app:nonlinear-bridge}

\paragraph{Learner and extraction.}
The learner is \(f(k;A,w)=w^\top\operatorname{GELU}(Ak)\), with both factors updated by one simultaneous squared-loss SGD step per memory. For selected targets \(S\), \(|S|=r\), values are \(v_i=a s_i\) with \(s_i\in\{-1,+1\}\). For a fresh-query output \(F\), the extracted full-support mixed difference is
\[
 c_r(a)=2^{-r}\sum_{s\in\{-1,+1\}^r}\left(\prod_{i=1}^r s_i\right)F(as).
\]
The same transform is applied to the flattened fast state. This finite-amplitude transform cancels any response omitting a selected target; it is not a claim that the nonlinear response is polynomial in the values.

\paragraph{Dynamic and stale controls.}
Dynamic writes evaluate gradient \(t\) at the state produced by pairs \(1,\ldots,t-1\). The stale control evaluates every memory gradient at the common initial state and sums those updates. Pairs, initialization, query, loss, learning rate, amplitude, and number of writes are otherwise identical. The stale state is affine in the values and therefore has zero support-\(r\) coefficient for \(r\ge2\), although the terminal GELU predictor can mix that affine state at output.

\begin{table}[t]
\centering
\caption{\textbf{Controlled nonlinear bridge.} Slopes use two fixed small-step
windows; values shown are medians over independent seeds.  The relative difference of the scalar output coefficient $c$ under forward and reversed orders is $|c_{\mathrm f}-c_{\mathrm r}|/\max\{(|c_{\mathrm f}|+|c_{\mathrm r}|)/2,\ \text{output floor}\}$, reported as the median over seeds; the floor did not activate in the $20$ reported rows.  This scalar absolute-value normalization differs from the max-norm normalization of Table~\ref{tab:checkpoints}.}
\label{tab:nonlinear-bridge}
\small
\begin{tabular}{lcc}
\toprule
Probe & Expected qualitative signature & Observed result\\
\midrule
\(r=2\) small-\(\eta\) scaling & \(\eta^2\) & slope \(2.00\)\\
\(r=3\) small-\(\eta\) scaling & \(\eta^3\) & slope \(3.00\)\\
\(r=3\) dynamic/stale output & dynamic larger in aggregate & median \(16.2\times\)\\
\(r=2\) chronology & nonzero order effect & relative difference \(0.33\)\\
\(r=3\) chronology & nonzero order effect & relative difference \(0.74\)\\
\bottomrule
\end{tabular}
\end{table}

\paragraph{Replication and robustness.}
Ten freshly executed replication seeds give lower-window median slopes \(1.99998\) and \(2.99966\) for support two and support three; a second fixed window gives \(1.99994\) and \(2.99892\). At support three, the paired dynamic/stale output ratio has median \(16.24\) and IQR \(6.58\)--\(55.83\); dynamic exceeds stale for nine of ten primary seeds and 29 of 30 total condition-seed pairs. The maximum stale-state support-three coefficient is \(0.0054\) conservative floor units. Four small perturbations of dimension and initialization scale preserve the fixed signal, slope, separation, chronology, amplitude, and null-control gates.

\paragraph{Numerical and chronology controls.}
Eta-zero and static-feature interactions are at the empirical floor. Normalized
coefficients at amplitudes \(a=0.5\) and \(a=1\) agree to median relative
discrepancy \(4.83\times10^{-7}\). Stale forward/reverse discrepancies remain
below \(2.44\times10^{-4}\) floor units, while every dynamic seed changes above
floor. All 1,080 float64 cube runs are finite. The initial protocol was fixed
before evaluation; subsequent replication seeds and robustness perturbations
were added without changing the original success criteria.

\paragraph{Scope.}
This controlled nonlinear bridge is scoped to the predicted $r=2,3$ small-step
scaling, sequential-recomputation dependence, and chronology. Exact two-factor
pairing recurrences, the \(\lambda_d\) law, pretrained-language-model behavior,
and performance claims lie outside this bridge.

\FloatBarrier
\section{TTT-MLP Architecture and Pretrained Evidence}
\label{app:actual-ttt}

\subsection{Released/default-initialization localization}
\label{app:actual-ttt-default}
\FloatBarrier

We instrumented the official PyTorch implementation of TTT-MLP from \citet{sun2025ttt}, repository \url{https://github.com/test-time-training/ttt-lm-pytorch}, pinned at commit \texttt{cd831db10c8c9a0f6340f02da5613316a8a92b67}. The evidence level is published-architecture layer-level TTT: the released layer was instantiated in float64 at its default initialization, without a pretrained checkpoint or language-model evaluation. Dynamic and stale updates use the same pairs, initialization, step scale, and Walsh mixed-difference probe; stale writes evaluate all updates at the common initial fast state.

For a fresh query \(q\), the official TTT-MLP response follows
\[
 Z_1=qW_1+b_1,\quad X_2=\operatorname{GELU}(Z_1),\quad
 Z_2=X_2W_2+b_2,\quad R=\operatorname{TTT\text{-}LN}(Z_2),
\]
followed by the residual canonical response \(XQW=q+R\), post-normalization, and output projection. We tapped the complete vector coefficient at every listed stage rather than selecting a scalar direction after observing the result.

\begin{figure}[t]
  \centering
  \includegraphics[width=\linewidth]{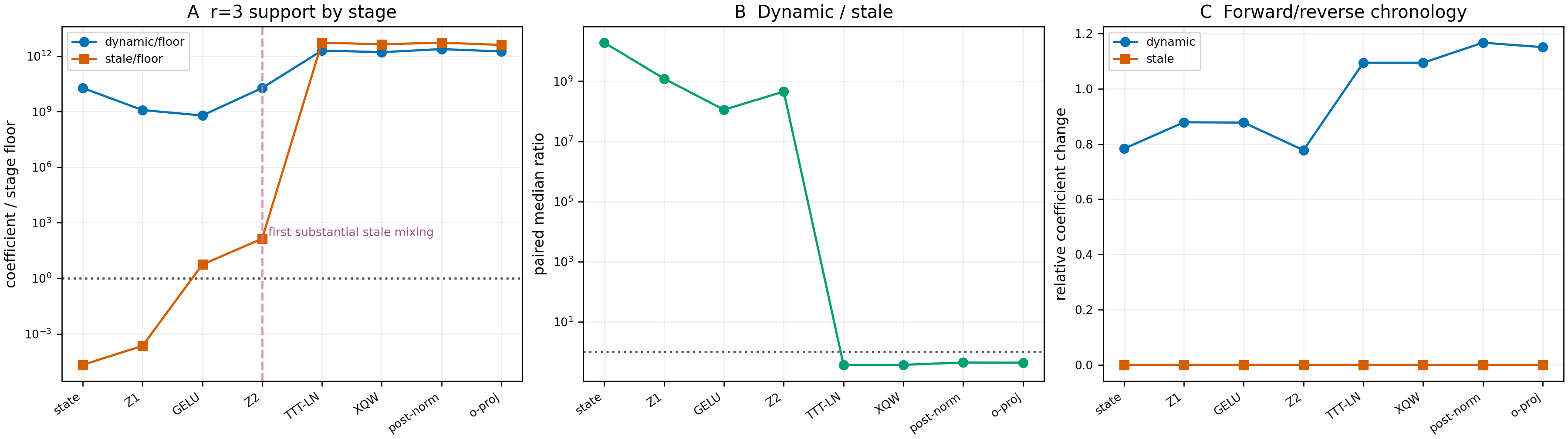}
  \caption{\textbf{Where update and readout interactions separate in released TTT-MLP.}
  Independent-update (Stale) three-target interaction is at floor in the fast state and first affine query, first becomes detectable at the post-GELU activation, and grows through the nonlinear response and TTT LayerNorm. The stage-wise dynamic/stale amplitude comparison is not a retention fraction: the order-swapped difference remains visible through canonical response and final projection even where stale mixing is larger. This probe uses released initialization, not a pretrained checkpoint.}
  \label{fig:actual-ttt-localization}
\end{figure}

\begin{table}[t]
\centering
\caption{\textbf{Support-three readout localization at the fixed largest step.} Values are medians over five locked seeds. The Dyn./stale column compares coefficient magnitudes produced by two protocols at the same tap; it is not the fraction of a dynamic interaction retained through the network.}
\label{tab:actual-ttt-localization}
\scriptsize
\begin{tabular}{lrrrrl}
\toprule
Stage & Dynamic & Stale & Dyn./stale amplitude & Dyn. slope & Interpretation\\
\midrule
fast state & \(5.40{\times}10^{-4}\) & \(6.00{\times}10^{-19}\) & \(1.90{\times}10^{10}\) & \(2.61\) & clean state\\
\(Z_1\), pre-GELU & \(3.44{\times}10^{-5}\) & \(6.38{\times}10^{-18}\) & \(1.21{\times}10^{9}\) & \(2.66\) & clean affine query\\
\(\operatorname{GELU}(Z_1)\) & \(1.76{\times}10^{-5}\) & \(1.57{\times}10^{-13}\) & \(1.12{\times}10^{8}\) & \(2.66\) & stale term detectable\\
\(Z_2\), pre-TTT-LN & \(5.40{\times}10^{-4}\) & \(3.92{\times}10^{-12}\) & \(4.51{\times}10^{8}\) & \(2.61\) & stale mixing grows\\
canonical \(XQW\) & \(2.25{\times}10^{-1}\) & \(5.99{\times}10^{-1}\) & \(0.38\) & \(2.47\) & separation obscured\\
final projection & \(1.60{\times}10^{-1}\) & \(3.60{\times}10^{-1}\) & \(0.44\) & \(2.28\) & non-clean output\\
\bottomrule
\end{tabular}
\end{table}

Figure~\ref{fig:actual-ttt-localization} and
Table~\ref{tab:actual-ttt-localization} localize the same fixed probe at the
response and coefficient levels, respectively.

The exact stale null first becomes detectable after GELU, grows after the second factorized response, and becomes large enough to obscure clean dynamic-over-stale amplitude separation at TTT LayerNorm and the canonical response. In particular, the ratios \(0.38\) and \(0.44\) do \emph{not} mean that 38 percent or 44 percent of the dynamic interaction survives. They mean that, at those taps, downstream nonlinear processing has produced a larger stale full-support coefficient, so amplitude separation is no longer a clean recomputation diagnostic. Dynamic order dependence has not disappeared: median forward/reverse relative differences for \(r=3\) (difference norm over the mean of the two coefficient norms) are \(0.78\) in the fast state, \(1.09\) at canonical \(XQW\), and \(1.15\) after the final projection, while stale chronology remains at floor.

At default initialization, the canonical response does not retain a clean dynamic/stale amplitude diagnostic, yet chronology remains exposed. This localizes a distinction between interaction generation in the fast state and its exposure through nonlinear readout. The probe characterizes one released layer; exact two-factor scaling, training effects, and language-model behavior are addressed separately or remain outside this experiment.

\FloatBarrier
\subsection{Locked pretrained-checkpoint bridge}
\label{app:actual-ttt-pretrained}

We next probed one official pretrained checkpoint. Its locked identity is:
\begin{center}
\small\ttfamily
Test-Time-Training/ttt-mlp-125m-books-2k\\
revision 254be4aaff95c3421d7207540b9eb50b468bc0ef\\
state SHA-256 bbbd3be437bb71047f839e16c658ecaf\\
\hphantom{state SHA-256 }23e948d3461ff6fcf2d8e8df49ff1980
\end{center}
The official JAX implementation from
\url{https://github.com/test-time-training/ttt-lm-jax} was pinned at commit
\texttt{6f529b124c7fb5879b33c06926408b15add1d82f}. Before observing interaction
results, the 12-layer architecture and predeclared midpoint rule selected
zero-based layer \(\lfloor 12/2\rfloor=6\). We used fixed seeds 700--704, with
no checkpoint, layer, seed, probe, or eta-window search; there was no training or
language-model evaluation.

The controlled interface sets $XQ_i=XK_i=k_i$ and
$XV_i-XK_i=v_i u$. For each selected target set, the full-support vector
coefficient is extracted by the same Boolean-cube/Walsh mixed difference.
Dynamic writes apply the official sequential one-token update. The stale
control sums the corresponding one-token deltas after evaluating each at the
common initial fast state; pairs, initialization, step scale, amplitudes,
and query are otherwise shared. The conservative numerical floor is the
maximum of the eta-zero coefficient, amplitude-zero coefficient, and
$128\epsilon_{64}\max(1,\text{maximum raw tap norm})$.

\begin{table}[t]
\centering
\caption{\textbf{Locked pretrained TTT-MLP probe at zero-based layer 6.}
Values are medians over five locked seeds. ``Floor ratio'' is magnitude divided
by the conservative numerical floor. Order-swap rows report the norm of the
forward/reverse mixed-target coefficient difference at $\eta=.1$. The controlled layer-interface output
uses trained gating, post-normalization, and output projection, but is not a
full-model natural-text output.}
\label{tab:actual-ttt-pretrained}
\scriptsize
\begin{tabular}{llrrl}
\toprule
Probe & Support & Dynamic & Stale & Relative-to-floor / interpretation\\
\midrule
Fast-state interaction & 2 & $0.407$ & $6.89{\times}10^{-16}$ & dynamic $2.98{\times}10^{11}$; stale $4.75{\times}10^{-4}$\\
Fast-state interaction & 3 & $0.0537$ & $6.51{\times}10^{-16}$ & dynamic $3.94{\times}10^{10}$; stale $4.04{\times}10^{-4}$\\
Fast-state order swap & 3 & $0.0449$ & $5.66{\times}10^{-16}$ & dynamic $3.30{\times}10^{10}$; stale $3.49{\times}10^{-4}$\\
Canonical-response order swap & 3 & $0.0650$ & $7.91{\times}10^{-16}$ & dynamic $1.38{\times}10^{11}$; stale $1.32{\times}10^{-3}$\\
Controlled-output order swap & 3 & $0.0173$ & $2.66{\times}10^{-16}$ & dynamic $1.70{\times}10^{11}$; stale $2.88{\times}10^{-3}$\\
Original fixed-grid eta slope & 2 & $0.49$ & --- & finite-grid, non-asymptotic\\
Original fixed-grid eta slope & 3 & $0.40$ & --- & finite-grid, non-asymptotic\\
Small-step audit slope & 2 & $1.99$ & --- & fixed float64 window\\
Small-step audit slope & 3 & $2.87$ & --- & fixed float64 window\\
\bottomrule
\end{tabular}
\end{table}

Table~\ref{tab:actual-ttt-pretrained} reports all predeclared taps, controls,
and fixed-window slopes for the 125M checkpoint.

The locked recomputation and chronology signatures therefore persist after
pretraining in this probe. Dynamic support-two and support-three fast-state
interactions are far above floor, while both stale fast-state coefficients are
below it. At support three, dynamic chronology is also far above floor in the
fast state, canonical TTT response, and controlled layer-interface output,
whereas stale chronology is below $0.003$ times floor. Eta-zero,
amplitude-zero, and secondary-amplitude controls pass, and all probe runs are
finite.

The original $0.0125$--$0.1$ grid probes a finite-step regime and gives slopes
$0.49/0.40$.  An implementation audit verified that the swept scalar directly multiplies
every official fast-parameter update in this controlled one-token map.  On a
separately fixed float64 small-step grid, fixed-window median slopes are $1.99$
for support two and $2.87$ for support three, with $5/5$ and $4/5$ geometry seeds within $\pm.2$ of the
predicted value; the weakest fitted signal is $341$ times its numerical floor.  Seeds 700--704 draw keys,
target direction, and query; they are not separate checkpoints.  The earlier discrepancy is therefore finite-grid behavior,
not a contradiction of the support theorem.  This exponent audit applies to the
controlled layer map, while the broader positive result is that target
interaction and chronology survive at one predeclared layer of one official
checkpoint; ordinary end-to-end inference retains learned token-dependent
modulation and composite mini-batches.

\paragraph{Relative order difference at the checkpoints.}
For each tap, Table~\ref{tab:checkpoints} reports the median over seeds 700--704 of $\|c_{\mathrm f}-c_{\mathrm r}\|/\max\{\|c_{\mathrm f}\|,\|c_{\mathrm r}\|\}$, where $c_{\mathrm f}$ and $c_{\mathrm r}$ are the forward and reversed three-target coefficient vectors at $\eta=.1$ from the same Boolean-cube extraction as the order-swap rows of Table~\ref{tab:actual-ttt-pretrained}; the median numerators are the Dynamic order-swap entries there. The medians are $.755$, $.648$, and $.481$ at the fast state, canonical response, and controlled output for 125M, and $.715$, $.545$, and $.409$ for 350M (\cref{app:actual-ttt-350m}). This normalization differs from the mean-of-norms denominator in \cref{app:actual-ttt-default}.

\paragraph{What was not measured.}
The raw records for both checkpoints save reversed orders only at $\eta=.1$; the forward sweep used $0,.0125,.025,.05,.1$, and the separate small-step grid
($10^{-6}$--$.01$) is forward only.  They therefore support forward mixed-target scaling and fixed-step order swaps separately, not an exponent for the
order-swapped difference.  The native step size is a base rate multiplied by clamped learned token and gate terms and divided by head width, so native base $.1$
is not the scalar $.1$ swept here.  No archived per-token distribution of native step sizes was found, and we make no claim about where native inference lies relative to these grids.

\FloatBarrier
\par\vskip 0pt plus 10\baselineskip\penalty-250\vskip 0pt plus -10\baselineskip
\subsection{Locked 350M cross-size replication}
\label{app:actual-ttt-350m}

We independently replicated the same controlled probe on a second official
pretrained checkpoint:
\begin{center}
\begin{minipage}{\linewidth}
\centering
\small\ttfamily
Test-Time-Training/ttt-mlp-350m-books-2k\\
revision 0c76ef3883a038c45360737ab8cb0d9e17907c85\\
state SHA-256 3c077f537a088edbb2e58ebf618b3810\\
\hphantom{state SHA-256 }1279437d5b3c7cc0eac25cc25a36440a
\end{minipage}
\end{center}
The 24-layer architecture and the same
architecture-only rule selected zero-based layer $\lfloor24/2\rfloor=12$.
The official JAX implementation from
\url{https://github.com/test-time-training/ttt-lm-jax} was pinned at commit
\texttt{6f529b124c7fb5879b33c06926408b15add1d82f}.  Seeds
700--704 and all probe definitions were fixed before outcomes; there was no
checkpoint, layer, seed, probe, or eta-window search.

\begin{center}
\begin{minipage}{.98\textwidth}
\centering
\makeatletter
\def\@captype{table}
\makeatother
\caption{\textbf{Locked 350M pretrained TTT-MLP replication at zero-based
layer 12.} Interaction and chronology entries are median Dynamic/Stale
floor ratios over five fixed seeds.  Every required Dynamic/Stale separation
and both slope criteria pass in 5/5 seeds.}
\label{tab:actual-ttt-350m}
\scriptsize
\begin{tabular}{lrrl}
\toprule
Probe & Dynamic / fitted result & Stale / control & Replication\\
\midrule
Fast-state interaction, $r=2$ & $3.066{\times}10^{11}$ & $4.74{\times}10^{-4}$ & 5/5 seeds\\
Fast-state interaction, $r=3$ & $4.572{\times}10^{10}$ & $3.90{\times}10^{-4}$ & 5/5 seeds\\
Fast-state order swap, $r=3$ & $3.457{\times}10^{10}$ & $3.38{\times}10^{-4}$ & 5/5 seeds\\
Canonical-response order swap, $r=3$ & $1.356{\times}10^{11}$ & $1.30{\times}10^{-3}$ & 5/5 seeds\\
Controlled-output order swap, $r=3$ & $1.429{\times}10^{11}$ & $2.78{\times}10^{-3}$ & 5/5 seeds\\
Small-step slopes, $r=2/3$ & $1.9884/2.9062$ & --- & 5/5 seeds\\
Adaptive 2D low/cubic & $165.05$ & random median $52{,}709.32$ & $319.36\times$; 32/32\\
\bottomrule
\end{tabular}
\end{minipage}
\end{center}

Table~\ref{tab:actual-ttt-350m} gives the complete locked 350M replication
summary under the mechanically generalized middle-layer rule.

Dynamic support-two and support-three interactions are far above the numerical
floor in every seed, while the corresponding Stale interactions remain near
floor.  Support-three chronology likewise survives at the fast state, canonical
response, and controlled output in 5/5 seeds.  The optional mechanism-calibrated,
downstream-label-free adaptive subspace uses no downstream examples; its maximum Stale response is
$1.203\times10^{-4}$ floor units. Independent recomputation agreed at stored
precision, and all predeclared integrity, finiteness, slope, and subspace checks
passed.

We treat this experiment strictly as a cross-size replication; model-size
scaling lies outside its scope. Its evidential scope is pretrained mechanistic
replication, while spontaneous natural-language use and support-three causal use are separate questions.

\FloatBarrier
\section{Fixed-Coordinate Scope and Adaptive-Subspace Recovery in Pretrained TTT}
\label{app:real-ttt-updated}

The later fixed-channel audit supplies an important coordinate-specific scope
boundary. In official
default-init TTT-MLP, fast-state low/cubic ratios are $2.186$ for a simple swap,
$317.10$ for $w_A$, and $148.60$ for $w_B$. The two-factor scalar directions
therefore fall outside the predefined clean regime under this criterion. Their fixed two-dimensional theory subspace
is enriched for cubic signal at default initialization. In the separate
fixed-coordinate audit, its low/cubic ratio in the locked pretrained model is
$51751$, versus $44446$ for the median of 64 fixed random two-dimensional
subspaces. Signal survival is supported, while
specificity of these fixed coordinates is not established.

The mechanism-calibrated, downstream-label-free adaptive extension reuses the
125M checkpoint from
Appendix~\ref{app:actual-ttt-pretrained} at
zero-based layer 6. A calibration stream estimates $\Sigma_{\mathrm{low}}$ from value degrees zero to
two and $\Sigma_3$ from degree three in the fixed five-dimensional zero-sum
permutation basis. The fixed top-two generalized eigenvectors maximize the
calibration chronology/low-order quotient; no downstream labels enter.

On 1,024 disjoint held-out geometries, the adaptive subspace has low/cubic
$3494.09$, cubic fraction $7.945\%$, low fraction $0.0442\%$, enrichment $179.83$,
and cubic magnitude $7.18\times10^9$ floor units. It is $13.10\times$ cleaner than
the matched-random low/cubic median $45784.03$ over 128 fixed random
two-dimensional subspaces, ranks above all of them,
beats the random median in 32/32 batches, and has stale magnitude
$1.21\times10^{-4}$ floor units. This is architecture-derived
chronology-signal recovery in learned coordinates, not transfer of the exact
two-factor coordinates.

\section{Pretrained TTT: Downstream Scope and Two-Step Fine-Tuning}
\label{app:mixed-downstream}

\subsection{Controlled-language downstream scope}

Each episode contains one agent, object, and two rooms. The same actions---go to
the object, pick it up if co-located, and return home---appear in all six orders;
only go--pick--return succeeds. Semantic actions are independently bijected to
abstract event identities, making the successful abstract permutation exactly
balanced. A deterministic simulator supplies labels independently of the model.
Train/dev/test sizes are $480/120/240$, with a second 240-episode held-out-template
test; all label counts are uniform.

The official pretrained model produces six Yes--No score differences from
independently cloned trajectories. On held-out entities with familiar wording,
raw argmax accuracy is $.171$; a fixed adaptive two-dimensional linear readout is
$.254$ (95\% bootstrap CI $[.204,.308]$), below the random-two-dimensional median
$.296$. The full five-dimensional zero-sum readout reaches $.433$ (CI
$[.371,.492]$). On the held-out paraphrase, the adaptive readout is $.0625$,
whereas the full representation reaches $.225$. Shuffled-label training gives
$.150$ on the ID test, near six-way chance $1/6$.

These outcomes define a scope boundary.  Under familiar wording, task information
remains distributed across the full permutation representation rather than being
consistently concentrated in the clean mechanism subspace; the held-out
paraphrase shows substantial wording sensitivity.  The in-distribution
full-representation result motivates the hypothesis that behavior may depend on
mixtures of target supports; that hypothesis remains open here.

\label{app:recruitment-alignment}

The following subsections record the evidence behind the pretrained-model part of Section~\ref{sec:behavioral}.  The model is the official pretrained TTT-MLP 125M at
revision \texttt{254be4aaff95c3421d7207540b9eb50b468bc0ef}.  All fine-tuning
runs start from the same grounded step-650 checkpoint (SHA-256 prefix
\texttt{9B2E3741}); optimizer state is reinitialized.  Training changes model
weights. Our reset and transplant interventions are methodologically related to causal tracing and
interchange interventions \citep{meng2022locating,geiger2021causal,geiger2022causal}; each is applied to a fixed checkpoint.

\paragraph{Training and execution specification.}
Grounding and D2 fine-tuning update all model parameters in float32 with
target-only causal cross-entropy and reinitialized AdamW
($\beta_1=.9$, $\beta_2=.999$, $\epsilon=10^{-8}$, weight decay $.01$).
Both use exact-length batches of at most 16, no padding, packing, or gradient
accumulation, global gradient clipping at 1, and a 50-update linear warmup to
$10^{-5}$ followed by a constant learning rate.  Grounding uses seed 2026082802;
each D2 seed sees every row of the fixed 8,192-example pool once.  The official
checkpoint config uses gated shared-Q/K TTT-MLP writes with base inner learning
rate $.1$, 16-token write mini-batches, convolution width 4, and sequential
Dynamic state carry.  Evaluations and interventions are gradient-free with
\texttt{use\_cache=False}; Stale evaluates every write at the common anchor and
Frozen sets both fast-update multipliers to zero.

\subsection{Grounding and composition gap}
\label{app:grounding-gap}

Examples permute three held-out diverse symbols.  For example, a D2 prompt reads ``The current order is village comb museum. Reorder the current sequence using positions 3 2 1. Reorder the current sequence using positions \ldots{} The resulting order is''.  A depth-one prompt supplies an initial ordering and one permutation; depth two supplies a second permutation but
does not expose the intermediate ordering $s_1$.  The grounded R0 checkpoint
reaches $98.2\%$ D1 accuracy on the fixed matched test set, while D2 and D3 are
$22.2\%$ and $20.8\%$ (six-way chance $16.667\%$).  Supplying the correct $s_1$
as a new one-step input recovers local competence, localizing the gap to producing
and reusing a latent intermediate state rather than applying the operator itself.

\subsection{D2-only fine-tuning}
\label{app:d2-finetuning}

Training examples contain $(s_0,a_1,a_2)$ and only the final $s_2$ target.  They
never show $s_1$ and contain no D1, D3, D4, auxiliary, probe, or representation
loss.  All seeds use the same fixed training pool and held-out symbol pools.  The
maximum budget is 8,192 D2 examples; no seed outside the predeclared gate is replaced
or extended.

For each seed, $R^*$ is the earliest saved checkpoint satisfying D1 $\ge90\%$,
D2 $\ge80\%$, and nontrivial D2 $\ge75\%$.  Here nontrivial D2 is accuracy on the subset where both composed operations are nonidentity.  \textbf{The selection uses the test sets test\_d1 and test\_d2, not independent development data}, so accuracies at $R^*$ are conditioned on selection.  The code also requires at least 4/5 D2 strata at $75\%$; the three headline thresholds picked the same checkpoints in all eight inspected curves.  Checkpoints target exposures $128,256,\ldots,8192$ and are saved after a whole batch crosses the target, hence values such as 4102.  The fixed-budget results in \cref{app:fixed-budget} avoid this selection.  Results are:

\begin{table}[h]
\centering
\scriptsize
\caption{Eight-run D2-only fine-tuning.  Seven runs meet the predeclared criterion;
one run remains outside it.  D3 is never trained.  Reset damage and donor-follow
change are percentage points at $R^*$.}
\label{tab:recruitment-seeds-app}
\setlength{\tabcolsep}{2pt}
\begin{tabular}{lrrrrrrr}
\toprule
Seed & D2 examples at $R^*$ & D1 & D2 & $R^*$ D3 & Final D3 & Reset & Donor follow\\
\midrule
2026082909 & 4096 & 90.4 & 80.4 & 30.6 & 40.0 & 56.8 & 67.0\\
2026082921 & 4102 & 93.4 & 84.4 & 26.6 & 45.2 & 61.2 & 75.0\\
2026082922 & 4096 & 93.4 & 85.0 & 31.0 & 42.2 & 61.8 & 74.6\\
2026082923 & 8192 & 98.4 & 98.4 & 43.0 & 43.0 & 79.4 & 96.2\\
2026082924 & 4106 & 95.2 & 87.4 & 33.6 & 39.4 & 67.0 & 81.2\\
2026082925 & 4096 & 93.6 & 85.0 & 32.6 & 41.2 & 62.4 & 78.4\\
2026082926 & 8192 & 98.4 & 98.0 & 37.6 & 37.6 & 81.0 & 98.6\\
2026082927 & ---  & ---  & ---  & ---  & 37.4 & ---  & ---\\
\midrule
Gated mean $\pm$ SD & --- & $94.7\pm2.9$ & $88.4\pm7.0$ & $33.6\pm5.3$
& $41.2\pm2.5$ & $67.1\pm9.4$ & $81.6\pm11.7$\\
\bottomrule
\end{tabular}
\end{table}
\FloatBarrier

Table~\ref{tab:recruitment-seeds-app} reports both the auditable $R^*$ D3 values and final-checkpoint D3.  Seed
2026082927 remains outside the predeclared gate: at its final 8,192-example checkpoint,
D1 is $87.6\%$ and D2 is $97.6\%$ (nontrivial D2 $97.71\%$), so it narrowly
misses only the predeclared D1-retention threshold and is neither replaced nor
extended.  Across all eight final checkpoints, D3 is
$40.8\pm2.7\%$.  The reset intervention processes $(s_0,a_1)$ normally, restores the fast parameters and pending gradient accumulators to their anchor, and then processes $a_2$.  Every seed has a
reset-damage paired-bootstrap interval above zero among the seven gated models.  The transplant uses
same-symbol donor/recipient prompts with nonidentity first actions and distinct
$s_1$ states; donor $s_1$ is never printed.  Donor-directed score shift is positive
with confidence interval above zero in all seven.  A separate control uses
different nonidentity operation pairs that produce the same $s_1$; these donor states
are more behaviorally interchangeable than different-$s_1$ donors in all seven.

The fixed linear probe predicts $s_1$ at $15.8$--$21.7\%$, while action identity
is decoded at $99.2$--$100\%$.  Fixed global geometry likewise does not form a
clean six-state cluster.  These representational diagnostics delimit the claim:
the conclusion concerns dependence on a rich fast state, not a globally linear state code.

\subsection{Fixed-budget interventions at the final checkpoint}
\label{app:fixed-budget}

To avoid conditioning on a selected checkpoint, we evaluate all eight runs at their final 8,192-example checkpoint, including the run outside the gate, with no substitution.  Each seed uses 500 paired rows.
\emph{Reset} and \emph{transplant} replace the all-layer TTT fast parameters and pending gradient accumulators, preserving the recipient's convolution caches, sequence offset, and slow weights.  Pairing data differ from the ordinary D2 test set, so
these costs should not be subtracted from a shared baseline.

\begin{table}[h]
\centering
\scriptsize
\setlength{\tabcolsep}{1.4pt}
\caption{Fixed-budget interventions at the final checkpoint (accuracy or answer rate, \%; changes in percentage points).  ``Donor'' is the rate of donor-implied answers.  ``Same $s_1$'' and ``Diff.\ $s_1$'' are recipient accuracy after transplanting a state whose intermediate ordering is equal or different.}
\label{tab:fixed-budget}
\begin{tabular}{lrrrrrrrr}
\toprule
Seed & Normal & Reset & Reset cost & Donor before & Donor after & Donor change & Same $s_1$ & Diff.\ $s_1$\\
\midrule
2026082909 & 95.0 & 18.0 & 77.0 & 0.8 & 96.0 & 95.2 & 94.0 & 1.0\\
2026082921 & 93.0 & 17.0 & 76.0 & 1.8 & 94.0 & 92.2 & 93.2 & 1.8\\
2026082922 & 97.4 & 18.6 & 78.8 & 0.8 & 97.4 & 96.6 & 97.0 & 0.2\\
2026082923 & 96.8 & 17.4 & 79.4 & 0.8 & 97.0 & 96.2 & 94.2 & 0.8\\
2026082924 & 97.4 & 16.8 & 80.6 & 0.2 & 97.8 & 97.6 & 94.6 & 0.4\\
2026082925 & 93.8 & 17.8 & 76.0 & 1.2 & 94.0 & 92.8 & 94.8 & 1.2\\
2026082926 & 99.4 & 18.4 & 81.0 & 0.2 & 98.8 & 98.6 & 98.0 & 0.4\\
2026082927 & 97.2 & 18.4 & 78.8 & 1.0 & 97.4 & 96.4 & 95.0 & 0.8\\
\midrule
Mean $\pm$ SD & $96.25\pm2.13$ & $17.80\pm0.68$ & $78.45\pm1.94$ & $0.85\pm0.52$ & $96.55\pm1.76$ & $95.70\pm2.22$ & $95.10\pm1.60$ & $0.83\pm0.52$\\
\bottomrule
\end{tabular}
\end{table}
\FloatBarrier

\paragraph{What these interventions identify.}
They replace a rich state carrying the initial ordering, action, and context, not a selectively identified $s_1$ slot.  Same-$s_1$ donors establish relative functional compatibility, not equality of
representation or where composition is computed; any correct model must give the same answer for prompts with equal $s_1$.  A failed linear probe does not show that only raw history is stored.

\paragraph{Direct D3 training.}
A separate prospectively frozen pilot trained the same grounded checkpoint on 16,384 D3 final-answer examples for three seeds.  None reached the D3 gate; the maximum held-out D3 accuracy was $22.4\%$ and the final means for D1/D2/D3 were
$27.3/15.8/15.9\%$.  No intervention was run.  This does not show lack of capacity; it shows that this training route failed.

\subsection{Sequential versus independent evaluation at $R^*$}
\label{app:historical-alignment-results}

The prespecified extension compares Dynamic and Stale evaluation on every gated
model, with no substitution.  Dynamic, Stale, and Frozen use the audited execution
modes; Stale evaluates every write from the common initial fast state.  The same
500 D1 and 500 D2 examples are paired within each seed, with 10,000 fixed-seed
bootstrap resamples.

\begin{table}[h]
\centering
\small
\caption{Dynamic and Stale evaluation at the earliest gated checkpoint (percentage
points).  DiD is $(\mathrm{Dynamic}-\mathrm{Stale})_{D2}$ minus the corresponding
D1 gap.}
\label{tab:historical-alignment-app}
\begin{tabular}{lrrrr}
\toprule
Seed & D1 D--S & D2 D--S & DiD & Support-2 ablation cost\\
\midrule
2026082909 & 10.4 & 56.8 & 46.4 & 61.6\\
2026082921 & 15.0 & 61.8 & 46.8 & 70.0\\
2026082922 & 16.4 & 62.8 & 46.4 & 69.6\\
2026082923 & 9.6 & 74.6 & 65.0 & 80.4\\
2026082924 & 19.0 & 64.6 & 45.6 & 75.6\\
2026082925 & 17.6 & 60.4 & 42.8 & 70.0\\
2026082926 & 8.0 & 71.2 & 63.2 & 78.8\\
\midrule
Mean $\pm$ SD & $13.7\pm4.3$ & $64.6\pm6.2$ & $50.9\pm9.1$
& $72.3\pm6.5$\\
\bottomrule
\end{tabular}
\end{table}
\FloatBarrier

Table~\ref{tab:historical-alignment-app} gives the seed-level Dynamic--Stale,
DiD, and support-two ablation results.  Support two uses the pre-existing functional definition
$I_2=f_{12}-f_1-f_2+f_\emptyset$, with prompts constructed by deleting action
instructions while preserving relative order.  Removing $I_2$ from the native
candidate-score vector gives the ablated decision.  Across the seven models, the
mean gated-model Dynamic ablation cost is $72.3\pm6.5$ points.  Relative to
the R0 Dynamic ablation cost, its mean increase is $63.89\pm6.47$ points; relative
to the Stale ablation cost at the same gated checkpoint, its mean advantage is
$58.23\pm7.32$ points.  All seven pass the combined predeclared criterion and all prospective intervals exclude zero; \cref{app:ablation-nonspecific} explains why this does not identify the mechanism.

D2 prompts are longer and usually contain one additional TTT mini-batch, so D1/D2
DiD is not treated as a complete adjustment for chunk count.  This appendix reports
the predeclared protocol and seed-level summaries; corresponding arrays and
per-example margins are included in the supplementary data.
On the frozen matched same-chunk subset (20 D2 prompts, each 48 tokens and hence
three 16-token TTT mini-batches), Dynamic--Stale accuracy gaps were
$50/45/70/80/50/55/80$ points across seeds (mean $61.4\pm14.9$ points).  This is
a small conditional diagnostic without a matched D1 control.  Stale is an evaluation mode on weights trained under Dynamic updates, not a separately optimized model.

\subsection{The two-operation measure is not specific}
\label{app:ablation-nonspecific}

The measure uses full six-candidate log-probability vectors, with $I_2=f_{12}-f_1-f_2+f_\emptyset$, ablated score $f_{12}-I_2$, and a recomputed argmax.  Deleting instructions also changes tokens, positions, and chunk boundaries.
Consider a perfect solver with no fast state whose score vector is the indicator of the right answer.  Its ablated score for operations $p_1,p_2$ on $s_0$ is $e_{p_1s_0}+e_{p_2s_0}-e_{s_0}$.  If $p_1$ or $p_2$ is the identity, this is the right answer's indicator ($11$ of $36$ pairs).  If both are
nonidentity, the correct answer $p_2p_1s_0$ differs from $p_1s_0$ and $p_2s_0$ and so scores at most $0$, while some wrong candidate scores at least $1$; the argmax is wrong.  The solver therefore loses $25/36\approx69.44$ points under uniform operations, and $69.8$ on the actual test set, where $349$ of $500$ prompts have two nonidentity operations.  This is an analytic counterexample, not an
experimental baseline.  The observed $72.3$ points cannot, by itself, identify update-internal computation.

\section{ControlledTTT Behavioral Use and Acquisition}
\label{app:structured-behavior}

This appendix records the protocol and seed-level results behind Section~\ref{sec:behavioral} and Appendix~\ref{app:acquisition-timescale}. The purpose of the experiment is behavioral usability,
not identification of perturbative coefficients inside the trained network.

\subsection{Task calibration and clean interface}

The latent state is $(x,y)\in\mathbb Z_5^2$. Each episode supplies an initial
state, one to four operations drawn from the fixed affine vocabulary, and a
query for one final coordinate. Train, development, and test sets contain
disjoint operation strings at depths two through four, connecting the task to
compositional-generalization tests
\citep{lake2018generalization,keysers2020measuring,hupkes2020compositionality}. A standard GRU trained
on the identical interface achieved test accuracies
$100.00,100.00,98.64,94.26\%$ at depths one through four, respectively. Thus
the deeper test cases are learnable without memorizing the held-out strings.

The ControlledTTT WRITE call processes the initial state and operations. At
READ, those tokens, hidden activations, convolutional halos, and caches are
absent; only the explicitly defined fast parameters survive. Dynamic evaluation
recomputes each update at the current fast state. Stale evaluation computes all
write directions at the episode's initial fast state and then accumulates them.
Frozen evaluation disables the writes. These definitions and the checkpoint
selection rule were fixed before replication.

\begin{table}[h]
\centering
\scriptsize
\caption{ControlledTTT architecture and optimization specification.}
\label{tab:controlled-ttt-spec}
\begin{tabular}{p{.22\linewidth}p{.72\linewidth}}
\toprule
Component & Fixed specification\\
\midrule
Outer backbone & 8 blocks, width 256, 4 heads of width 64, gated FFN width 1024;
9,486,381 trainable parameters\\
Discrete interface & 25 state, 6 operation, one padding, and 2 query embeddings;
5 output classes\\
Fast state & Per block and head, $W_1\in\mathbb R^{64\times256}$,
$W_2\in\mathbb R^{256\times64}$, and biases; GELU fast MLP; shared Q/K
projection with width-1 depthwise Q/K scaling\\
Inner write & Squared error between layer-normalized fast output and $v-k$;
$\eta=.1\max(1+\iota,0)\sigma(a)/64$, with learned token scalar $\iota$ and
gate $a$; one sequential write per valid initial-state or operation token\\
Outer training & Final-coordinate cross-entropy; batches of 32 with 8 examples
per depth; AdamW ($\beta_1=.9$, $\beta_2=.999$, $\epsilon=10^{-8}$, weight
decay $.01$), global clip 1\\
Schedules & Behavioral runs: 1,200 steps, 50-step warmup to $3\times10^{-4}$,
then cosine decay to $3\times10^{-5}$. Dense acquisition: 6,000 steps, the same
schedule through step 3,000, then constant $3\times10^{-5}$\\
\bottomrule
\end{tabular}
\end{table}
\FloatBarrier

\subsection{Prospective three-seed replication}

The replication used seeds 2026082552--2026082554 without replacement or
performance-based extension. Test accuracy for each valid seed was:

\begin{table}[h]
\centering
\small
\caption{Dynamic test accuracy (\%) for every replication seed.}
\label{tab:behavior-seeds}
\begin{tabular}{lrrrrr}
\toprule
Seed & Depth 1 & Depth 2 & Depth 3 & Depth 4 & Macro\\
\midrule
2026082552 & 100.00 & 77.38 & 67.05 & 48.53 & 73.24\\
2026082553 & 100.00 & 77.10 & 67.15 & 49.03 & 73.32\\
2026082554 & 100.00 & 65.03 & 66.88 & 45.25 & 69.29\\
\midrule
Mean & 100.00 & 73.17 & 67.03 & 47.60 & 71.95\\
SD   &   0.00 &  7.05 &  0.14 &  2.05 &  2.30\\
\bottomrule
\end{tabular}
\end{table}
\FloatBarrier

Table~\ref{tab:behavior-seeds} reports every run in the original prospective
three-seed cohort.

Frozen macro accuracy was $20.00\%$, exactly chance. Stale macro accuracy was
$54.57\%$, while Dynamic reached $71.95\%$. On the prospectively specified
chronology-sensitive subsets, the mean Dynamic-minus-Stale gaps were
$25.34$, $25.24$, and $13.21$ percentage points at depths two, three, and four.
The ordering Dynamic $>$ Stale $>$ Frozen therefore holds both as a storage
control and, on order-sensitive cases, as a recomputation control.

\subsection{Deletion-based contribution analysis}
\label{app:functional-support-analysis}

For each episode we evaluate the model on every retained subset of operations.  Retained operations keep their original slots and the initial-state write is kept; omitted
writes are masked, without compacting the sequence.  For a response $m$, M\"obius inversion \citep{harsanyi1963bargaining,kang2024mobius} gives
\[
 I_S=\sum_{R\subseteq S}(-1)^{|S|-|R|}m(R),
 \qquad
 m(H)=\sum_{S\subseteq H} I_S.
\]
\textbf{Accuracy is always recomputed from logits:} the decomposition is applied to the full vector of centered five-class logits, terms with $|S|=k$ are removed, and the
argmax is recomputed.  A scalar correct-minus-mean-incorrect margin is reported only descriptively, because a positive margin against the mean incorrect logit does not imply a correct
prediction.  This is an exact decomposition of a finite input--output map; it does not lesion an internal state, and it is not an $\eta$-order measurement.

\begin{table}[h]
\centering
\small
\setlength{\tabcolsep}{4pt}
\caption{Prospective three-seed replication: accuracy cost of removing all terms of one size (percentage points; seeds 2026082552/53/54), with mean cost under Dynamic and Stale evaluation. Each cost is the drop in argmax accuracy, recomputed from the centered logits, on the same 512 fixed episodes per depth; Difference is computed from unrounded means.}
\label{tab:support-ablation}
\begin{tabular}{lrrrrrr}
\toprule
Depth / size & Seed 52 & Seed 53 & Seed 54 & Dynamic mean$\pm$SD & Stale mean & Difference\\
\midrule
2 / 2 & 18.36 & 20.31 & 5.47 & $14.71\pm8.07$ & 0.72 & 14.00\\
3 / 2 & 18.16 & 18.55 & 20.31 & $19.01\pm1.14$ & 1.69 & 17.32\\
3 / 3 & 8.20 & 5.86 & 9.57 & $7.88\pm1.88$ & 1.30 & 6.58\\
4 / 2 & 18.95 & 17.38 & 19.92 & $18.75\pm1.28$ & 3.32 & 15.43\\
4 / 3 & 8.79 & 8.20 & 9.57 & $8.85\pm0.69$ & 1.11 & 7.75\\
4 / 4 & 1.17 & 6.45 & 5.47 & $4.36\pm2.81$ & 0.91 & 3.45\\
\bottomrule
\end{tabular}
\end{table}

\begin{table}[h]
\centering
\small
\caption{Mean accuracy (\%) after keeping only terms up to the given size, on the fixed analysis subset.}
\label{tab:support-ladder}
\begin{tabular}{lrrrrr}
\toprule
Condition / depth & $\le0$ & $\le1$ & $\le2$ & $\le3$ & $\le4$\\
\midrule
Dynamic, 2 & 48.57 & 59.24 & 73.96 & --- & ---\\
Stale, 2 & 48.57 & 53.97 & 54.69 & --- & ---\\
Dynamic, 3 & 25.07 & 50.98 & 61.72 & 69.60 & ---\\
Stale, 3 & 25.07 & 44.86 & 45.05 & 46.35 & ---\\
Dynamic, 4 & 22.59 & 29.49 & 37.50 & 41.15 & 45.51\\
Stale, 4 & 22.59 & 27.47 & 29.88 & 29.56 & 30.47\\
\bottomrule
\end{tabular}
\end{table}
\FloatBarrier

The depth-three and depth-four costs at their own size are positive in all three seeds, but the depth-four cost is smaller and more variable than the size-two costs.
Stale evaluation retains nonlinear higher-size terms, but they contribute little to accuracy.  The Stale final state is order-blind for a fixed multiset of operations, so its failure on
order-dependent cases is expected and is not uniquely diagnostic.  Stale was not trained separately.  These results show that a task-trained sequential model uses non-additive contributions through depth
four; like the size-two measure in \cref{app:ablation-nonspecific}, they do not identify where composition is computed.

\subsection{Fixed eight-run behavioral summary}

A later fixed behavioral aggregate contains eight independent ControlledTTT runs
with seeds 2026082552--2026082559 under the
same task and evaluation definitions.  Mean Dynamic accuracy at depths one
through four was respectively $99.91\%$, $70.84\%$, $66.29\%$, and $47.03\%$.
Macro accuracy was $71.02\%$ for Dynamic, $52.64\%$ for Stale, and $20.00\%$ for
Frozen, with Dynamic $>$ Stale $>$ Frozen in all eight runs.  Seed-level contribution values with dispersion are reported only for the three-seed subset above.  This behavioral cohort is distinct from the dense acquisition cohort
in \cref{app:acquisition-timescale}, whose seeds are 2026082561--2026082563 and
2026082569--2026082573.  The preceding three-seed table is the locked detailed replication
subset for which the full per-depth standard deviations and ablation values are
reported here; no unarchived dispersion estimates are inferred for the later
aggregate.

\section{When Deeper Contributions Become Useful}
\label{app:acquisition-timescale}
\label{sec:acquisition}

This section is separate from the main argument.  The final ControlledTTT models use contributions of several sizes, but do not show when those contributions become useful in training.  We track
the same deletion-based decomposition through a separate cohort of eight runs, each evaluated at 18 checkpoints over 6,000 steps.  Let $A_r(t)$ be the accuracy contribution of size $r$ at step $t$, measured at
depth $r$, with $N_r(t)=A_r(t)/A_r(6000)$.  The stable time $t_q(r)$ is the earliest crossing of fraction $q$ that stays above threshold at the next saved checkpoint.

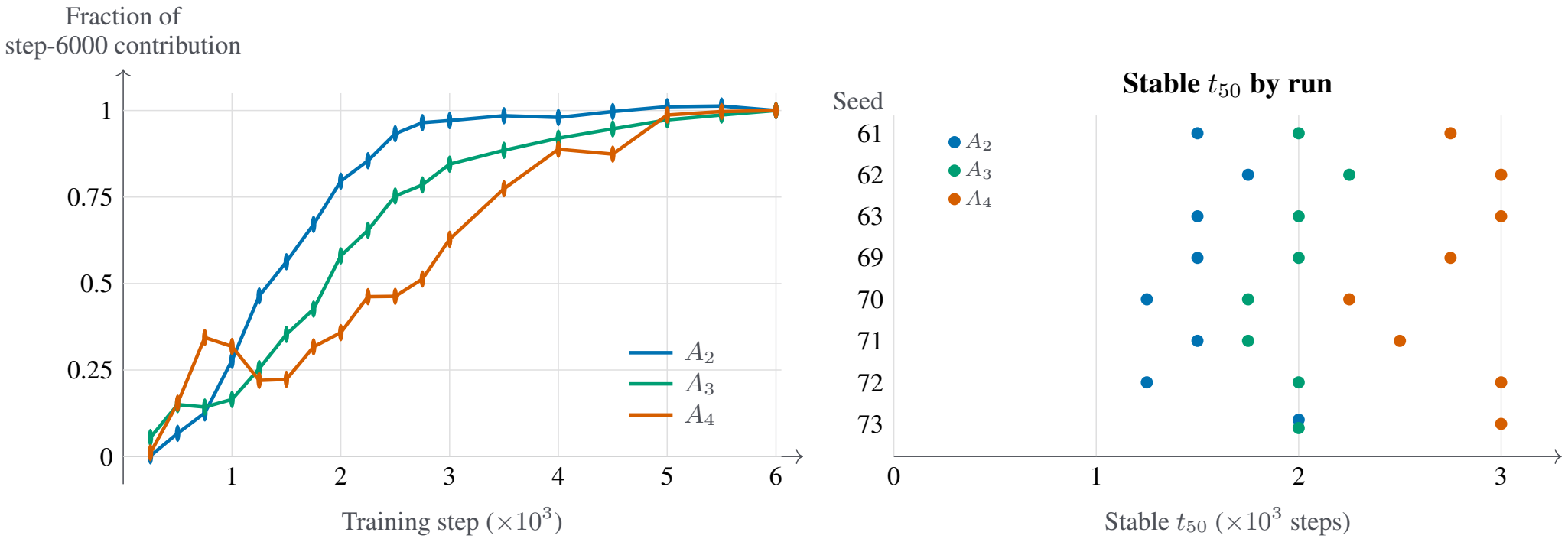
\begin{figure}[h]
  \centering
  \resizebox{.97\textwidth}{!}{%
\begin{tikzpicture}[font=\small]
  \begin{scope}[x=1.32cm,y=4.2cm]
    \draw[->,deepgray] (0,0) -- (6.25,0);
    \draw[->,deepgray] (0,-.08) -- (0,1.12) node[above,align=center] {Fraction of\\step-6000 contribution};
    \foreach \x in {1,...,6} {
      \draw[deepgray!18] (\x,0) -- (\x,1.05);
      \node[below] at (\x,0) {\x};
    }
    \node[below=14pt,deepgray] at (3.025,0) {Training step ($\times10^3$)};
    \foreach \y/\lab in {0/0,.25/0.25,.5/0.5,.75/0.75,1/1} {
      \draw[deepgray!18] (0,\y) -- (6.05,\y);
      \node[left] at (0,\y) {\lab};
    }
    \draw[very thick,staticblue]
      plot coordinates {(.25,.002)(.5,.067)(.75,.126)(1,.278)(1.25,.464)(1.5,.563)(1.75,.671)(2,.796)(2.25,.855)(2.5,.933)(2.75,.965)(3,.971)(3.5,.985)(4,.980)(4.5,.997)(5,1.011)(5.5,1.013)(6,1)};
    \draw[very thick,functionalgreen]
      plot coordinates {(.25,.055)(.5,.150)(.75,.143)(1,.165)(1.25,.254)(1.5,.353)(1.75,.426)(2,.580)(2.25,.654)(2.5,.753)(2.75,.785)(3,.845)(3.5,.885)(4,.920)(4.5,.947)(5,.973)(5.5,.987)(6,1)};
    \draw[very thick,dynamicred]
      plot coordinates {(.25,.011)(.5,.154)(.75,.344)(1,.318)(1.25,.220)(1.5,.223)(1.75,.317)(2,.358)(2.25,.462)(2.5,.463)(2.75,.513)(3,.628)(3.5,.774)(4,.888)(4.5,.874)(5,.987)(5.5,.997)(6,1)};
    \foreach \x/\y in {.25/.002,.5/.067,.75/.126,1/.278,1.25/.464,1.5/.563,1.75/.671,2/.796,2.25/.855,2.5/.933,2.75/.965,3/.971,3.5/.985,4/.980,4.5/.997,5/1.011,5.5/1.013,6/1}
      \fill[staticblue] (\x,\y) circle (.025);
    \foreach \x/\y in {.25/.055,.5/.150,.75/.143,1/.165,1.25/.254,1.5/.353,1.75/.426,2/.580,2.25/.654,2.5/.753,2.75/.785,3/.845,3.5/.885,4/.920,4.5/.947,5/.973,5.5/.987,6/1}
      \fill[functionalgreen] (\x,\y) circle (.025);
    \foreach \x/\y in {.25/.011,.5/.154,.75/.344,1/.318,1.25/.220,1.5/.223,1.75/.317,2/.358,2.25/.462,2.5/.463,2.75/.513,3/.628,3.5/.774,4/.888,4.5/.874,5/.987,5.5/.997,6/1}
      \fill[dynamicred] (\x,\y) circle (.025);
    \draw[very thick,staticblue] (4.65,.30)--(5.05,.30) node[right,deepgray] {$A_2$};
    \draw[very thick,functionalgreen] (4.65,.21)--(5.05,.21) node[right,deepgray] {$A_3$};
    \draw[very thick,dynamicred] (4.65,.12)--(5.05,.12) node[right,deepgray] {$A_4$};
  \end{scope}

  \begin{scope}[shift={(9.35cm,0cm)},x=.00245cm,y=.72cm]
    \node[font=\bfseries] at (1650,6.25) {Stable $t_{50}$ by run};
    \draw[->,deepgray] (0,0) -- (3300,0);
    \foreach \x/\lab in {0/0,1000/1,2000/2,3000/3} {
      \draw[deepgray!18] (\x,0) -- (\x,5.75);
      \node[below] at (\x,0) {\lab};
    }
    \node[below=14pt,deepgray] at (1650,0) {Stable $t_{50}$ ($\times10^3$ steps)};
    \foreach \y/\lab in {5.45/61,4.75/62,4.05/63,3.35/69,2.65/70,1.95/71,1.25/72,.55/73} {
      \node[left] at (0,\y) {\lab};
    }
    \node[left,deepgray] at (0,6.0) {Seed};
    \foreach \x/\y in {1500/5.45,1750/4.75,1500/4.05,1500/3.35,1250/2.65,1500/1.95,1250/1.25,2000/.62} {
      \fill[staticblue] (\x,\y) circle (2.1pt);
    }
    \foreach \x/\y in {2000/5.45,2250/4.75,2000/4.05,2000/3.35,1750/2.65,1750/1.95,2000/1.25,2000/.48} {
      \fill[functionalgreen] (\x,\y) circle (2.1pt);
    }
    \foreach \x/\y in {2750/5.45,3000/4.75,3000/4.05,2750/3.35,2250/2.65,2500/1.95,3000/1.25,3000/.55} {
      \fill[dynamicred] (\x,\y) circle (2.1pt);
    }
    \fill[staticblue] (300,5.30) circle (2.1pt);
    \node[right,deepgray,font=\scriptsize] at (300,5.30) {$A_2$};
    \fill[functionalgreen] (300,4.82) circle (2.1pt);
    \node[right,deepgray,font=\scriptsize] at (300,4.82) {$A_3$};
    \fill[dynamicred] (300,4.34) circle (2.1pt);
    \node[right,deepgray,font=\scriptsize] at (300,4.34) {$A_4$};
  \end{scope}
\end{tikzpicture}}
  \caption{\textbf{Deeper contributions reach stable usefulness later.}
  \emph{Left:} aggregate contributions normalized at step 6,000, showing all checkpoints.  \emph{Right:} stable halfway times by run.  Trajectories retain local non-monotonicity.}
  \label{fig:acquisition}
\end{figure}
\FloatBarrier

The empirical ordering sits beside an analytic statement for fixed features under squared-loss gradient descent.  The two are not connected by evidence: the theorem is not a model of the end-to-end AdamW trajectories.
If a contribution has amplitude of order $\eta^r$, its covariance has order $\eta^{2r}$, and gradient descent on a frozen feature of that scale needs time of order $\eta^{-2r}$.

\begin{theorem}[Learning time for a frozen feature]
\label{thm:timescale-v4}
Let a frozen scalar mode satisfy $z_r^\eta=\eta^r g_r+O_{L^2}(\eta^{r+1})$, with $c_r=\E[g_r^2]>0$.  For orthogonal retained modes with an aligned noiseless target, population squared-loss GD with
common step $\alpha$ has $1-q$ coefficient-error contraction time
\[
t_q(r,\eta)=\frac{-\log(1-q)}{\alpha c_r}\eta^{-2r}[1+O(\eta)].
\]
For finitely many nondegenerate modes, sufficiently small $\eta$ therefore gives later learning at larger $r$.
\end{theorem}

The result concerns small $\eta$ only.  Feature rescaling can reverse the finite-$\eta$ ordering (\cref{app:acquisition-scope}), so it offers a qualitative parallel, not an explanation of the observed times.
No step-size sweep was run to test it.

\subsection{Dense-cohort analysis}
\label{app:acquisition-dense}

Eight independently initialized 9.486M-parameter models were trained for 6,000
steps. Eighteen checkpoints per seed were fixed at steps
\[
250,500,\ldots,3000,3500,4000,4500,5000,5500,6000.
\]
At each checkpoint, the decomposition from
Section~\ref{app:functional-support-analysis} gives the behavioral contributions $A_2(t)$,
$A_3(t)$, and $A_4(t)$. Within each seed we set
$N_r(t)=A_r(t)/A_r(6000)$ and define $t_q(r)$ as the first stable crossing of
$q$. Stability requires the immediately next saved checkpoint also to remain
above the threshold (with step 6,000 exempt). Positivity times use 10,000 paired bootstrap replicates and the
lower endpoint of a 95\% percentile interval.

The robust result concerns middle/late stable times. Seven of eight runs satisfy
$t_{50}(2)<t_{50}(3)<t_{50}(4)$, while all eight satisfy the same ordering at
$t_{75}$. Aggregate $t_{50}$ values are $1500,2000,2750$ and aggregate $t_{75}$
values are $2000,2500,3500$. Each $A_r$ is measured at its own depth, and ordinary depth-specific accuracy also improves in this order: its halfway times at depths 2/3/4 are $1250/1250/1750$.  Task difficulty is therefore not fully separated from contribution size.  These aggregate times are computed by averaging the eight seed-level normalized trajectories at each checkpoint and applying the
same next-checkpoint crossing rule; they are not medians of the per-seed crossing
times. The median ordinary Dynamic-macro halfway time is
1,000. Six runs meet the predeclared strong-nonmonotonicity criterion, so the result
concerns stable threshold crossings rather than smooth stagewise trajectories.

\begin{table}[h]
\centering
\scriptsize
\caption{Stable times for all eight dense trajectories.  ``NM'' marks
that at least one support trajectory has either an adjacent normalized decline
larger than $0.25$ or at least two total downward recrossings of the predefined
$0.25/0.50/0.75$ thresholds.}
\label{tab:acquisition-eight-app}
\begin{tabular}{lrrrrrrc}
\toprule
Seed & $t_{50}(2)$ & $t_{50}(3)$ & $t_{50}(4)$ & $t_{75}(2)$ & $t_{75}(3)$ & $t_{75}(4)$ & NM\\
\midrule
2026082561 & 1500 & 2000 & 2750 & 2000 & 2500 & 5000 & no\\
2026082562 & 1750 & 2250 & 3000 & 2000 & 3000 & 3500 & yes\\
2026082563 & 1500 & 2000 & 3000 & 2000 & 3000 & 3500 & no\\
2026082569 & 1500 & 2000 & 2750 & 2250 & 2500 & 3500 & yes\\
2026082570 & 1250 & 1750 & 2250 & 1750 & 2500 & 3500 & yes\\
2026082571 & 1500 & 1750 & 2500 & 2000 & 2500 & 4000 & yes\\
2026082572 & 1250 & 2000 & 3000 & 1750 & 2500 & 4000 & yes\\
2026082573 & 2000 & 2000 & 3000 & 2250 & 3500 & 4000 & yes\\
\bottomrule
\end{tabular}
\end{table}
\FloatBarrier

Table~\ref{tab:acquisition-eight-app} lists all eight dense-trajectory seeds and
their predefined stable crossings; these are the acquisition cohort identified at
the end of Appendix~\ref{app:structured-behavior}.

\subsection{Output-level bridge audit}
\label{app:acquisition-bridge}

The same eight runs contain archived per-example support decompositions at all
18 checkpoints.  Two precommitted output-level diagnostics---correct-margin
functional RMS and the leading eigenvalue of centered-logit covariance---satisfy
$r=2>3>4$ in every seed/checkpoint comparison ($144/144$ for each diagnostic).
The hierarchy is widest early and remains strict at step 6,000.  These are
behavioral-output quantities, not the theorem's frozen feature covariance.
These output-level hierarchies use the same 512 depth-four examples.
A third diagnostic restores parameters, optimizer state, and RNG at checkpoints
$250,1500,2000,3000,6000$ and constructs, but does not apply, the exact next
mixed-depth AdamW update $\Delta\theta_t$. For example $x$, let
$m_x(H,t)$ be the correct-class logit minus the mean of the four incorrect logits
under retained-operation subset $H$, let $I_S(x,t)$ be its M\"obius coefficient,
and define the support-$r$ correct-margin contribution
$i_r(x,t)=\sum_{|S|=r}I_S(x,t)$. The next-step gain is the signed directional
derivative $G_r(t)=\operatorname{mean}_x
D_\theta i_r(x,t)[\Delta\theta_t]$ on the first 64 archived depth-four examples.
The audit definition above is the authoritative specification.
Seed-level diagnostics, complete archived arrays, and the 40 fixed
seed/checkpoint records are included in the supplementary data. The local AdamW diagnostic yields no consistent ordering: the forty records show all six rank permutations, with $2>3>4$ in only $5/40$.  There is therefore no optimizer-level hierarchy to report.

\subsection{Exact frozen-mode dynamics}
\label{app:acquisition-exact}

Mode- and scale-dependent learning dynamics provide the broader context
\citep{saxe2014exact,pezeshki2022multiscale}.
Let a centered scalar feature $z_r^\eta$ be frozen during outer
training, and fit its coefficient by population squared loss using a common
gradient-descent step size $\alpha$. If
\[
 z_r^\eta=\eta^r g_r+O_{L^2}(\eta^{r+1}),
 \qquad \E[g_r^2]=c_r>0,
\]
then
\[
 \lambda_r(\eta)=\E[(z_r^\eta)^2]
 =c_r\eta^{2r}+O(\eta^{2r+1}).
\]
For an aligned noiseless target, the coefficient error obeys
$e_{t+1}=(1-\alpha\lambda_r)e_t$. The exact time required to learn fraction
$q\in(0,1)$ of that mode is
\[
 t_q(r,\eta)=
 \left\lceil\frac{\log(1-q)}{\log(1-\alpha\lambda_r(\eta))}\right\rceil
 =\frac{-\log(1-q)}{\alpha c_r}\eta^{-2r}[1+O(\eta)].
\]
The vector/subspace version replaces $c_r$ by the relevant nonzero eigenvalue of
the leading covariance. With a nonorthogonal lower-order block, the same result
holds after residualization when the Schur complement remains nondegenerate.

\subsection{two-factor specialization}
\label{app:acquisition-deeplinear}

The exact two-factor strength formulas supply the leading constants rather than
changing the exponent. With the notation of the two-factor appendices, for
$r=2m$ and $r=2m+1$ the fresh-query mode covariances have leading constants
\[
 c_{2m}=\frac{\norm{\beta_0}^2}{d}\lambda_d^m,
 \qquad
 c_{2m+1}=\frac{\operatorname{tr}(H_0^2)}{d^2}\lambda_d^m.
\]
Consequently, under the same fixed-feature and common-GD assumptions,
\begin{align*}
 t_q(2m,\eta)
 &=\frac{-\log(1-q)d}
 {\alpha\norm{\beta_0}^2\lambda_d^m}\eta^{-4m}[1+O(\eta)],\\
 t_q(2m+1,\eta)
 &=\frac{-\log(1-q)d^2}
 {\alpha\operatorname{tr}(H_0^2)\lambda_d^m}\eta^{-(4m+2)}[1+O(\eta)].
\end{align*}
Thus the known key-geometry factor $\lambda_d$ and fresh-query $1/d$ factors
sharpen the constant while target support fixes the small-$\eta$ exponent.

\subsection{Scope and counterexample}
\label{app:acquisition-scope}

Strict slowing with order follows for any fixed finite set of orders when the
leading constants are bounded and nonzero and $\eta$ is sufficiently small. It
is not an unconditional finite-$\eta$ law. For orthogonal unit-variance $x,y$ at
$\eta=0.1$, the explicit construction
$z_2^\eta=\eta^2x$ and $z_3^\eta=100\eta^3y$ gives covariance scales
$10^{-4}$ and $10^{-2}$; with common outer step one and $q=1/2$, the exact
frozen-mode times are $6932$ and $69$. Thus the higher-support mode
learns roughly one hundred times faster at this finite $\eta$ while retaining
its formal small-$\eta$ scaling. A fixed-kernel linearization inherits the
theorem only when its kernel, residualization, target projection, and spectral
gap remain controlled throughout the stated neighborhood. Those are strong
assumptions, not properties proved for the end-to-end AdamW experiment. The
analytic result therefore supplies a rigorous mechanism qualitatively aligned
with the dense trajectories, not their numerical predictor.

\section{Sign-Symmetry Identifiability Boundary}
\label{app:no-go}

State-only diagnostics can fail for structural reasons even when sequential
computation is present.  The following result identifies a symmetry that makes a
sign-odd target unrecoverable from sign-invariant trajectory statistics, preventing
a null decoder from being read as evidence that no target-dependent structure
exists; \cref{app:sign-symmetry-stress} gives a finite-sample check.

\subsection{Gradient invariance}

If \(f_\theta(-k)=-f_\theta(k)\) for every \(\theta\), differentiation with respect to \(\theta\) gives
\[
 \nabla_\theta f_\theta(-k)=-\nabla_\theta f_\theta(k).
\]
The residual also reverses:
\[
 f_\theta(-k)-(-v)=-(f_\theta(k)-v).
\]
Their product is invariant, so the complete squared-loss gradient is unchanged by
the paired sign flip.

\subsection{Distributional involution}

\begin{proposition}[Scoped sign-symmetry identifiability boundary]
\label[proposition]{prop:sign-no-go}
Under the paired symmetric episode distribution described below, every measurable
function of a sign-invariant trajectory statistic has zero conditional mean for
the sign-odd product target. In particular, its Bayes normalized squared error is
one.
\end{proposition}

\begin{proof}[Proof of \cref{prop:sign-no-go}]
Let an episode be \(E=((k_1,v_1),\ldots,(k_T,v_T))\), and let \(\tau_iE\) flip one selected pair \(i\in S\). By assumption, \(E\) and \(\tau_iE\) have the same distribution.

All states before \(i\) are equal on the two episodes. At update \(i\), gradient invariance makes the new states equal. Every later memory is the same, so deterministic induction yields
\[
 \theta_T(\tau_iE)=\theta_T(E).
\]
The product target is anti-invariant:
\[
 Y(\tau_iE)=-Y(E).
\]
For every bounded measurable test function \(\varphi\),
\begin{align*}
 \E[Y\varphi(\theta_T)]
 &=\E[Y(\tau_iE)\varphi(\theta_T(\tau_iE))]\\
 &=-\E[Y\varphi(\theta_T)].
\end{align*}
Hence this expectation is zero. The same pairing applies to any deterministic trajectory statistic \(Z\) satisfying \(Z(\tau_iE)=Z(E)\). Applying the identity to all events measurable with respect to \(Z\) yields \(\E[Y\mid Z]=0\) almost surely. Under \(0<\E[Y^2]<\infty\) and squared loss, the Bayes predictor from \(Z\) is the conditional mean, so its risk is \(\E[Y^2]\); the zero readout attains normalized MSE one.

If initialization is random and independent of the episode, condition on its random seed and apply the same proof. A learned initialization fixed before the current episode is covered identically. No small-\(\eta\) or polynomial assumption is used.
\end{proof}

\subsection{What is and is not covered}

The proof covers arbitrary fixed/asymmetric initialization, arbitrary finite eta
and sequence length, any width, the full vector state, \(\beta_T\), and every
measurable function of a sign-invariant trajectory statistic. The same
gradient-history argument can cover momentum or weight decay when the optimizer
transition consumes only the invariant gradient sequence and sign-invariant
hyperparameters, but the stated proposition remains scoped to the sequential-GD
setting.

The proof does not cover:
\begin{itemize}
 \item a predictor with a bias or other non-odd component;
 \item a distribution not invariant under the independent paired flip;
 \item initialization coupled to the current episode's sign orientation;
 \item a readout that receives oriented keys, raw values, or other non-invariant information;
 \item a target invariant under the flip;
 \item vector outputs without a specified output-group action.
\end{itemize}
An independent query unchanged by the memory flip does not escape: \((\theta_T,q)\) remains invariant. A nonlinear state-only readout also cannot escape because the paired states are identical.

\section{Extension to General Sequential Learners}
\label{app:general}

Meta-learned memories, fast parameterization, self-modifying weights, and
recurrent linear attention are related fast-state precedents
\citep{santoro2016meta,munkhdalai2017meta,munkhdalai2019memory,
irie2022self,katharopoulos2020rnn}.
Distribution-shift test-time adaptation instead updates predictors from
unlabeled test data \citep{sun2020test,wang2021tent}.
For a scalar differentiable predictor and squared loss,
\[
 \theta^+
 =\theta-\eta(f_\theta(k)-v)\nabla_\theta f_\theta(k)
 =\theta+\eta D_k(\theta)+\eta vL_k(\theta),
\]
where \(D_k=-f_\theta(k)\nabla_\theta f_\theta(k)\) and \(L_k=\nabla_\theta f_\theta(k)\).

\paragraph{Polynomial learners.}
If \(D_k,L_k\) are polynomial in \(\theta\), finite composition gives a finite polynomial in target values and eta. The support-union induction in \cref{app:filtration} applies verbatim, replacing the cubic two-factor convolution by the finite polynomial convolution.

\paragraph{Analytic and formal learners.}
If the fields are analytic near the finite reachable trajectory, analytic composition preserves the filtration locally. Algebraically, the same statement holds in the ring of formal power series without a convergence claim.

\paragraph{Smooth learners.}
For sufficiently \(C^r\) fields and fixed finite horizon, mixed responses involving \(r\) distinct target values are \(O(\eta^r)\) under local derivative bounds. A smooth function need not equal its Taylor series; we therefore avoid eta-valuation language without analyticity or a formal-series interpretation.

\subsection{Why the simple chain is special}
\label{app:simple-chain}

Let \(L_i=L_{k_i}\), and evaluate derivatives at \(\theta_0\). For the first three consecutive square-free targets, the injection-only leading coefficients are
\begin{align}
 c_1&=L_1(\theta_0),\\
 c_{12}&=JL_2(\theta_0)[c_1],\\
 c_{123}
 &=JL_3(\theta_0)[c_{12}]
   +HL_3(\theta_0)[c_1,L_2(\theta_0)].
\end{align}
The Hessian term arises from the cross term in the second-order Taylor expansion of \(L_3\). At higher orders, repeated expansion generates chronological derivative trees. For two-factor, \(L_k\) is linear, so \(JL_k=L_k\) and every higher derivative vanishes; all branching trees collapse to the single chain in \cref{thm:filtration-v2}.

Classical rooted-tree and Volterra expansions provide the background machinery
\citep{magnus1954exponential,butcher1972algebraic,murua2017word,fliess1981causal};
here they are specialized to
target support and contrasted with the collapsed two-factor chain.

\section{Experimental Protocols}
\label{app:protocols}

This section records the float64 theorem-check protocols for the two-factor
validation experiments; pretrained, behavioral, and acquisition protocols are
documented in \cref{app:actual-ttt,app:real-ttt-updated,app:mixed-downstream,app:structured-behavior,app:acquisition-timescale}.

\subsection{Original interaction-order study}
\label{app:original-study}

The locked configuration used key dimension \(d=16\), hidden dimension \(h=32\), bias-free predictors, Xavier-uniform initialization, 100 seeds, and global seed 16180. Learning rates were
\[
 10^{-4},3{\times}10^{-4},10^{-3},3{\times}10^{-3},
 10^{-2},3{\times}10^{-2}.
\]
The main key regimes were independent spherical keys and a \(\rho=0.5\) correlated construction. Coefficients were extracted using value-sign/Walsh combinations on square-free probes; the formal manuscript definition remains the continuous multi-index coefficient.

The fitted above-floor Dynamic-two-factor eta slopes were \(2.0000000000\) for support two and \(3.0000000119\) for support three. Static and stale experimental controls were near numerical floor. The reported digits are the locked full-precision values.

\subsection{Additional consistency checks}
\label{app:consistency-checks}

The all-order factor formula was checked against direct operator recurrence through order eight and dimensions up to 64. Direct trajectory extraction at orders two through four was compared to the leading chain. Additional checks covered permutation geometry, the correlated-key calculation, effective-predictor low orders, and exact paired-sign episodes.

\subsection{Prospective factor test}

The lock fixed \(d=12,h=7\), normalized deterministic factor energies, orders five and six, \(\eta=0.02\), 20,000 independent episodes, seed 20260820, and a five-percent relative-error tolerance for second moments. The implementation computed \(C_r\) by recurrence, not by the alternating closed form. An independent reference reconstruction reproduces every archived aggregate at stored precision.

\subsection{Prospective functional test}

The lock fixed \(d=11\), 50,000 episodes, seed 20260821, independent spherical write keys and queries, and a five-percent tolerance. Support four used \(\norm{\beta_0}=1\); support five used \(h=12\), \(A_0=[I_{11};0]\), \(w_0=e_{12}\), so \(\beta_0=0\) and \(H_0=2I\). Five hundred episodes per parity were cross-checked against the independent factor-partition formula.

\subsection{Distribution summaries}

\begin{table}[h]
\centering
\caption{Selected prospective distribution summaries. Energy CV is the coefficient of variation of the squared norm or squared output.}
\label{tab:prospective-distribution-summaries}
\small
\begin{tabular}{lrrrr}
\toprule
Statistic & factor \(r=5\) & factor \(r=6\) & predictor \(r=4\) & predictor \(r=5\)\\
\midrule
RMS / energy root & 0.08693 & 0.03432 & 0.63049 & 1.24857\\
Median norm & 0.04089 & 0.01419 & 0.38986 & 0.77950\\
10\% quantile & 0.00760 & 0.00233 & 0.14130 & 0.27796\\
90\% quantile & 0.14259 & 0.05335 & 0.99586 & 1.95519\\
Energy CV & 2.25 & 2.80 & 1.88 & 1.86\\
\bottomrule
\end{tabular}
\end{table}

The predictor RMS entries in Table~\ref{tab:prospective-distribution-summaries}
are square roots of the empirical mean-square values \(0.397522\) and
\(1.558925\); query-energy distributions are more skewed.

\subsection{Prospective Prediction Locks and Results}
\label{app:prospective}

\subsubsection{Factor-space predictions locked before execution}

For \(d=12\), \(\norm{A_0}_F^2=\norm{w_0}_2^2=1\),
\begin{align*}
 \E\norm{C_5}_\Theta^2
 &=12^{-2}+12^{-3}
 =0.007523148148148148,\\
 \E\norm{C_6}_\Theta^2
 &=2/12^3
 =0.0011574074074074073.
\end{align*}
The empirical values were \(0.007556304472771784\) and \(0.001177587820535746\), giving relative errors \(0.4407\%\) and \(1.7436\%\). Both passed the locked five-percent criterion.

Structured support-four configurations were also locked. Keys \((e_1,e_2,e_2,e_3)\) force only the predicted \(A\) block to survive with norm \(1.5\); keys \((e_1,e_1,e_2,e_2)\) force only \(w_0\) to survive with norm \(1.445683229480096\). Both had zero recorded entrywise error.

\subsubsection{Functional predictions locked before execution}

At \(d=11\),
\[
 \lambda_{11}=76/121.
\]
The locked and observed mean squares were:
\begin{center}
\small
\begin{tabular}{llrrr}
\toprule
Order & Quantity & Prediction & Observation & Relative error\\
\midrule
4 & \(\norm{B_4}^2\) & 0.394508572 & 0.397522012 & 0.7638\%\\
4 & \((q^\top B_4)^2\) & 0.035864416 & 0.036614802 & 2.0923\%\\
5 & \(\norm{B_5}^2\) & 1.578034287 & 1.558924766 & 1.2110\%\\
5 & \((q^\top B_5)^2\) & 0.143457662 & 0.144168935 & 0.4958\%\\
\bottomrule
\end{tabular}
\end{center}
The maximum pair-recurrence versus factor-partition errors were \(6.32\times10^{-16}\) at even order and \(2.48\times10^{-15}\) at odd order.

\subsubsection{Parity, perturbation, and stale control}

At \(d=1,h=2\), unit write keys/query, \(A_0=(1,0)^\top\), and \(w_0=(0,1)^\top\), the locked dynamic coefficients were
\[
 (B_2,B_3,B_4,B_5)=(0,8,0,32).
\]
Perturbing \(w_0\) to \((0.01,1)^\top\) locked the values
\[
 (0.04,8.0004,0.16,32.0016).
\]
Full simultaneous-GD polynomial extraction matched within \(7.11\times10^{-15}\). Stale coefficients at orders three through five were exactly zero. No seed, initialization, or tolerance was changed after observing results.

\section{Additional Controls and Explanations}
\label{app:controls}

\subsection{Stale-factor support bound}

Each factor in the stale construction of \cref{sec:setup} is affine in all values. Their product is therefore polynomial of total and target support at most two. Direct extraction at \(i<j\) gives
\[
 B_{ij}^{\mathrm{stale}}
 =k_i(\beta_0^\top k_j)+k_j(\beta_0^\top k_i).
\]
Every term with target support at least three is exactly zero. Combining this bound with \cref{thm:survival} proves the dynamic/stale separation used in \cref{sec:visibility}.

\subsection{Why the correlated-key control changed little}

At order two,
\[
 \norm{C_2}_\Theta^2
 =\norm{A_0k_1}_2^2
  +\norm{w_0}_2^2(k_1^\top k_2)^2.
\]
Correlation changes only the \(w\) block directly. The experiment used
\[
 k_i=\rho u+\sqrt{1-\rho^2}\,z_i,\qquad z_i\perp u,
\]
so
\[
 \E(k_1^\top k_2)^2
 =\rho^4+\frac{(1-\rho^2)^2}{d-1}.
\]
At \(\rho=0.5,d=16\), this is \(0.1\), compared with \(1/d=0.0625\). With the recorded Xavier energies
\[
 \E\norm{A_0}_F^2=21.3333,\qquad
 \E\norm{w_0}_2^2=1.93939,
\]
the parameter-free RMS ratio is
\[
 \sqrt{\frac{21.3333/16+1.93939(0.1)}
              {21.3333/16+1.93939/16}}
 =1.02470.
\]
The stored experimental ratio was \(1.0227\). The correlated-key perturbation
produces only a small expected RMS change because the correlation-enhanced block
is a small fraction of total factor energy.

\subsection{Sign-symmetry stress matrix}
\label{app:sign-symmetry-stress}

Paired episodes were evaluated under Xavier, intentionally asymmetric, and arbitrary random-candidate initializations; \(d\in\{2,4,8,16,32\}\); hidden sizes 16 and 32; orders two and three; and \(\eta\in\{10^{-3},3\times10^{-3},10^{-2}\}\). Across the locked matrix:
\[
 \max\text{ paired-state error}=0,\qquad
 \max\text{ centered state-target covariance}=0,
\]
and the certified normalized MSE was one. The paired construction makes this an exact finite-sample sanity check of the symmetry proof, not an asymptotic probe result.

\subsection{Scope of magnitude-based interpretation}

The fixed-scaffold experiments show rapidly falling interaction norms and rapidly
increasing probe gain from supports two to four. The eta/key laws explain signal
scale and required rescaling. Conditioning, nuisance interference,
regularized-probe behavior, and noise thresholds require separate evidence and
remain distinct from interaction existence and magnitude.

\end{document}